\documentclass[11pt]{article}
\usepackage[margin=1in]{geometry}
\usepackage{amsmath,amssymb,amsthm}
\usepackage{enumitem}
\usepackage[authoryear,round]{natbib}
\usepackage[hidelinks]{hyperref}
\usepackage{authblk}
\usepackage{tikz}

\newtheorem{theorem}{Theorem}
\newtheorem{proposition}[theorem]{Proposition}
\newtheorem{lemma}[theorem]{Lemma}
\newtheorem{corollary}[theorem]{Corollary}
\theoremstyle{definition}
\newtheorem{definition}[theorem]{Definition}

\theoremstyle{remark}
\newtheorem{remark}[theorem]{Remark}

\newcommand{\R}{\mathbb{R}}
\newcommand{\E}{\mathbb{E}}
\newcommand{\simplex}{\Delta_m}
\newcommand{\cA}{\mathcal{A}}
\newcommand{\cP}{\mathcal{P}}
\newcommand{\cD}{\mathcal{D}}
\newcommand{\rowspan}{\operatorname{rowspan}}
\newcommand{\interior}{\operatorname{int}}

\title{Minimum Information for Bounded Regret: Greedy Maximum-Likelihood Learning with Deterministic Feedback}

\author[1]{Vaidehi S.\ Karajgikar}
\author[1]{Juan S.\ Borrero}
\author[2]{Chrysafis Vogiatzis}
\affil[1]{Department of Industrial and Management Systems Engineering, University of South Florida, Tampa, FL, 33620, USA}
\affil[2]{Department of Industrial and Enterprise Systems Engineering, University of Illinois Urbana-Champaign, Urbana, IL, 61801, USA}
\date{December 17th, 2026}

\begin{document}
\maketitle

\begin{abstract}
In this paper, we study a finite non-contextual stochastic partial monitoring problem with deterministic feedback. At each round $t$, an outcome is drawn i.i.d. from a fixed distribution unknown to the decision-maker(DM) over a finite outcome set. The DM neither directly observes the realized outcome nor does he need to observe the reward. He receives only a deterministic feedback signal which depends on the chosen action and the outcome. He chooses his actions greedily. This action is optimal under the maximum-likelihood estimate (MLE) of the outcome distribution based on the feedback received so far. We characterize the minimum information needed from this feedback for the greedy algorithm to achieve instance-dependent $O(1)$ expected cumulative regret. We show that this algorithm achieves bounded regret at every distribution with a unique optimal action if and only if every supported action is \emph{self-determinable} meaning its own feedback determines on which side of every facet-determining hyperplane in its optimality region the underlying true distribution lies, otherwise it can remain trapped at a suboptimal action. This condition depends only on the known reward vectors and signal matrices hence it can be verified ex ante without knowledge of the distribution. It fails exactly on `relevant pairs' of outcomes that an action needs to distinguish for optimality but cannot based on available information. We propose an exact cutting-plane algorithm based on a mixed-integer linear separation problem that finds such relevant pairs or certifies that none exist without enumerating supported actions or facets upfront. This motivates an exploration-free feedback design framework to ensure greedy decision-making alone achieves bounded regret.

\end{abstract}

\section{Introduction}\label{sec:introduction}
A standard approach to sequential learning under incomplete information involves exploration. The DM plays
potentially suboptimal actions to acquire information. When exploration is costly or undesirable, he may naturally act greedily. When the distribution of underlying outcomes is unknown, a greedy strategy involves estimating probability from the accumulated feedback and playing an action that is optimal under the current estimate. In cases where the DM observes the outcome at each round, greedy maximum likelihood learning reduces
to `Follow-the-Leader' and achieves bounded expected cumulative regret at
every distribution with a unique optimal decision \citep[see, e.g.,][]{LattimoreSzepesvari2020}. When there is uncertainty about the true outcome, this guarantee need not hold. Based on the available feedback, a suboptimal greedy action may fail to reveal the information necessary to establish its sub-optimality, causing
the DM to remain trapped at that action leading to linear regret
\citep{EasleyKiefer1988,FudenbergLevine1993,SlivkinsEtAl2025,SaravananSalla2026}. To the best of our knowledge, it is unknown so far how to verify ex ante whether a simple greedy algorithm will get trapped at such actions. Sufficient conditions under which greedy succeeds are known for specific structures \citep{MersereauEtAl2009,SaritacTekin2017,BastaniEtAl2021,CivitavecchiaPapini2025}, and \citet{SlivkinsEtAl2025} characterize greedy at a given instance in structured bandits with observed rewards, a setting that excludes partial monitoring. One way of avoiding such linear regret is modifying the learning algorithm to force exploration \citep{BartokEtAl2014,KomiyamaEtAl2015,ChaudhuriTewari2016}. Doing so can be unnecessarily informative when the goal is regret minimization. Identifying the optimal action alone may require less information than identifying the full underlying distribution \citep{ModaresiEtAl2020}.  Along these lines, we further pursue the following question:

\begin{quote}
\emph{What is the minimum additional information that the DM
must observe to guarantee bounded expected cumulative regret under
greedy learning, without explicit exploration?}
\end{quote}

For a fixed underlying distribution with a unique optimal decision, bounded expected cumulative regret is equivalent to the expected total number of suboptimal decisions over an infinite horizon being finite. This regret bound may depend on the underlying distribution. We characterize how the information available from the known reward vectors and signal matrices can tell whether bounded cumulative regret is possible for the given instance.  

\paragraph{Approach:}
Since the set of actions is finite and the reward and feedback signal associated with each action-outcome pair are known, we construct the reward vector $r_a$ and the signal matrix  $M_a$ for each action $a$ ex ante. Let $\Sigma_a$ denote the set of possible feedback signals under action 
$a$, and let $\sigma_a:[m]\rightarrow\Sigma_a$ be the deterministic  feedback map that assigns a unique signal to each outcome. The columns  of $M_a$ correspond to the possible outcomes, while its rows correspond to the distinct feedback signals that the DM may observe upon playing 
action $a$. Each row is an indicator vector of the set of outcomes that generate the corresponding feedback signal, which we refer to as the `consistent set' 
$C_a(y)=\{i\in[m]:\sigma_a(i)=y\}$. Under deterministic feedback,  each column contains exactly one nonzero entry equal to one.\\
\\
If $p$ denotes the underlying outcome distribution, then $M_ap$ gives the distribution of feedback signals under action $a$. At each round, the DM first computes a maximum likelihood estimate of $p$ based on the feedback accumulated thus far \citep{BorreroSaure2025}. He then greedily selects an action that maximizes the 
expected reward under this estimate. We exploit the geometry of this decision problem. Since the
expected reward of each action is linear in $p$, the probability simplex is partitioned into convex polyhedral optimality regions, the cells of \citet{BartokEtAl2011,BartokEtAl2014}. For a supported action $a$, the optimality region $P_a$ is completely characterized by the facet-defining inequalities associated with neighboring actions which share an $(m-2)$ dimensional facet,  along with the simplex constraints. Determining whether an action is globally optimal requires
only comparisons with these `relevant neighbors' \citep[cf.][]{BartokEtAl2014,Ziegler1995}.\\
\\
We introduce the notion of \emph{self-determinability}. A supported
action $a$ is self-determinable if
\[
    r_a-r_b \in \operatorname{rowspan}(M_a)
    \qquad \forall b\in N(a),
\]
where $r_a$ denotes the reward vector of action $a$ and $N(a)$ denotes
the set of its relevant neighbors, $(r_a - r_b)$ is the normal vector of the full-dimensional facet between $P_a$ and $P_b$. Self-determinability is equivalent to knowing if  feedback generated by action $a$ alone determines on which side of each decision-relevant facet of its optimality region the underlying
distribution lies. Unlike local observability
\citep{BartokEtAl2014}, which permits the combination of feedback from multiple actions, self-determinability requires the relevant reward comparisons to be identifiable from the feedback of the action itself. This distinction is important for greedy learning without deliberate exploration.\\
\\
The deterministic nature of the feedback allows failures of self-determinability to be expressed in terms of \textit{`relevant pairs'} of outcomes that are indistinguishable
under an action's existing feedback but must be distinguished to
determine its optimality. This reduction transforms an information requirement defined over a continuous probability simplex into a finite combinatorial information design problem.

\paragraph{Contributions:}
\begin{enumerate}[leftmargin=*]

\item \textbf{Necessary and sufficient characterization of bounded regret:}
We establish that greedy maximum likelihood learning achieves bounded expected cumulative regret at every outcome distribution with a unique optimal action if and only if every supported action is self-determinable (Theorem~\ref{thm:char}). Under this condition, the probability of selecting a suboptimal action decays exponentially. The characterization depends only on the known reward vectors, signal matrices and can  be verified ex ante, without knowledge
of the underlying distribution.

\item \textbf{Relevant pairs and minimum-information design:}
We establish that self-determinability fails exactly when there exist relevant pairs of outcomes that cannot be distinguished under the available feedback. An augmented deterministic feedback structure restores self-determinability if and only if it separates every such pair (Theorem~\ref{thm:lb}). For policy-independent additional feedback, we show that minimizing the cardinality of the additional feedback alphabet is equivalent to a graph-coloring problem on the outcome space. The chromatic number of the resulting relevance graph provides an attainable information lower bound for bounded greedy regret. This characterization also does not require identification of the  outcome distribution.

\item \textbf{Exact minimum-information design algorithm:}
We develop an exact cutting-plane algorithm that combines a restricted master problem with a separation problem
(Theorem~\ref{thm:js}). This includes an implicit representation of the action space which makes constructing the relevance graph or upfront enumeration of facets and supported actions unnecessary. The separation problem searches jointly over actions, outcomes and distributions to identify relevant pairs that are indistinguishable under the current information design. Each identified pair generates additional constraints in the master problem. When no such pair exists, the algorithm certifies the global optimality of the current information design. 
\end{enumerate}

These results establish a framework for information design
for exploration-free learning. The need for exploration
thus depends not merely on uncertainty about the underlying distribution but on the relationship between the available feedback and the geometry of the decision problem.

\section{Literature Review}\label{sec:lit}
\paragraph{Partial monitoring.}
In partial monitoring, the observed feedback may not reveal the realized reward \citep{Rustichini1999,PiccolboniSchindelhauer2001,CesaBianchiEtAl2006}. Learning under random as well as deterministic feedback has been studied by \citet{LugosiEtAl2008}. For finite partial monitoring games, minimax regret rates are characterized through global and local observability \citep{BartokEtAl2011,AntosEtAl2013,BartokEtAl2014,LattimoreSzepesvari2019}. Algorithms for attaining regret guarantees under these observability conditions have been developed by \citet{FosterRakhlin2012}, \citet{BartokEtAl2012}, \citet{LattimoreSzepesvari2020explore} and \citet{KirschnerEtAl2020,KirschnerEtAl2023}. In the stochastic setting, an instance-dependent logarithmic regret lower bound and a matching algorithm have been established by \citet{KomiyamaEtAl2015}. \citet{tsuchiya2020analysis} analyzes Thompson sampling under strong local observability. \citet{LinEtAl2014} and \citet{ChaudhuriTewari2016} study extensions to combinatorial action spaces. The observability conditions considered in this literature allow reward differences between actions to be estimated by combining feedback from multiple actions. 

\paragraph{Instance-dependent lower bounds and bounded regret.}
\citet{LaiRobbins1985} established logarithmic regret lower bounds for consistent learners. These bounds were extended to controlled processes and more general problem structures by \citet{AgrawalEtAl1989}, \citet{BurnetasKatehakis1996}, \citet{GravesLai1997} and \citet{CombesEtAl2017}. Bounded regret has been established under structures in which the logarithmic lower bound vanishes. Examples include problems in which the value of the optimal arm is known \citep{BubeckEtAl2013} and problems in which information about one arm can be obtained by selecting another \citep{LattimoreMunos2014,TirinzoniEtAl2020}. 

\paragraph{Greedy and exploration-free learning.}
Regret guarantees for greedy learning have been established under several problem structures. These include bandits with correlated arms \citep{MersereauEtAl2009}, combinatorial bandits with probabilistically triggered arms \citep{SaritacTekin2017}, contextual bandits with sufficiently diverse or perturbed contexts \citep{KannanEtAl2018,RaghavanEtAl2018,BastaniEtAl2021}, bandits with many arms \citep{BayatiEtAl2020} and reinforcement learning with linear function approximation \citep{CivitavecchiaPapini2025}. An instance-dependent characterization of greedy learning in structured bandits with observed rewards is established through self-identifiability by \citet{SlivkinsEtAl2025}. This characterization is extended to greedy least-squares value iteration by \citet{SaravananSalla2026}. 

\paragraph{Incomplete learning and self-confirming equilibrium.}
The persistent selection of suboptimal actions under myopic learning has been studied extensively. Incomplete learning in pricing and allocation problems is established by \citet{Rothschild1974}, \citet{EasleyKiefer1988} and \citet{BrezziLai2000}. Related phenomena arise under myopic and certainty-equivalence strategies in pricing and control problems \citep{HarrisonEtAl2012,denBoerZwart2014,KeskinZeevi2018}. In game theory, self-confirming equilibria allow beliefs to be consistent with observations generated along the realized path of play without requiring them to be correct elsewhere \citep{FudenbergLevine1993,FudenbergKreps1995,DekelEtAl2004}. This notion is extended to misspecified models through Berk--Nash equilibrium \citep{EspondaPouzo2016}. 

\paragraph{Decision-relevant information.}
The value of an information structure depends on its implications for decision-making \citep{Blackwell1953}. In the information design literature, feedback structures are designed to influence the decisions made by agents \citep{KamenicaGentzkow2011,BergemannMorris2019}.  \citet{ModaresiEtAl2020} establish that exploration can be restricted to a subset of actions and characterize which actions need to be explored. \citet{bennouna2025data} characterize conditions under which linear measurements of an unknown linear programming cost vector suffice to recover an optimal decision and develop methods for constructing minimal sufficient datasets. \citet{ye2026learning} study the computational complexity of the associated problems.

\paragraph{Test covers, identifying codes and sensor placement.}
The minimum-cost information design problem is equivalent to a test-cover problem \citep{MoretShapiro1985,GareyJohnson1979,DeBontridderEtAl2003}. This problem is closely related to the construction of identifying codes \citep{KarpovskyEtAl1998}. The minimum-cost information design problem considered here is equivalent to set cover in the worst case (Theorem~\ref{thm:complexity}). For any fixed $\epsilon>0$, set cover cannot be approximated within a factor of $(1-\epsilon)\ln n$ unless $\mathrm{P}=\mathrm{NP}$ \citep{Feige1998,DinurSteurer2014}, where $n$ denotes the cardinality of the ground set. Applications of test covers to sensor placement for fault localization in water networks are studied by \citet{PerelmanEtAl2016}. Sensor placement for estimation is studied by \citet{KrauseEtAl2008}.

\paragraph{Estimation from coarse observations.}
Under deterministic feedback, each observation identifies a consistent set rather than necessarily identifying the realized outcome. The resulting likelihood corresponds to that of set-valued observations \citep{Turnbull1976}. Maximum likelihood estimates can be obtained using the expectation-maximization (EM) algorithm \citep{DempsterEtAl1977} or the estimation methods developed by \citet{BorreroSaure2025}. Such estimates are used for learning under path-only feedback by \citet{BorreroSaureVidalRomero2026}. Censored demand observations in inventory control provide another example of this observation structure \citep{HuhRusmevichientong2009,HuhEtAl2011}.
\section{Model}

\paragraph{Outcomes and policies.}
Consider a finite set of outcomes indexed by $i\in[m]=\{1,\dots,m\}$. At each round $t$, an outcome $I_t$ is drawn independently from a fixed but unknown distribution $p\in\Delta_m$, where $\Delta_m=\{p\in\mathbb{R}_{\geq 0}^m:\sum_{i=1}^m p_i=1\}$. A policy $a_t$ is selected by the DM from a finite set of policies (actions) $\mathcal{A}$, which may have a combinatorial structure \citep{LinEtAl2014,ChaudhuriTewari2016,ModaresiEtAl2020}. Each policy $a\in\mathcal{A}$ is associated with a known reward vector $r_a\in\mathbb{R}^m$. The expected reward of policy $a$ under distribution $p$ is given by $\mu_a(p)=r_a^\top p$. The cumulative pseudo-regret over $T$ rounds is defined as $R_T=\sum_{t=1}^{T}\big(\max_{b\in\mathcal{A}}\mu_b(p)-\mu_{a_t}(p)\big)$ \citep[Ch.~4]{LattimoreSzepesvari2020}. The objective is to minimize the expected cumulative regret $\mathbb{E}[R_T]$.

\paragraph{Feedback and response vectors.}
The realized outcome is not observed directly by the DM. Instead, a feedback signal $Y\in\Sigma_a$ is observed upon selecting policy $a$ when outcome $i$ occurs. Here $\Sigma_a$ denotes the set of possible feedback signals associated with policy $a$. The conditional distribution of the feedback signal is represented by a signal matrix $M_a$ with entries $M_a(y,i)=\Pr(Y=y\mid a,i)$. Each column of $M_a$ is therefore a probability vector. For an outcome distribution $p$, the \emph{response vector} associated with policy $a$ is defined as $q_a(p)=M_ap\in\Delta(\Sigma_a)$, where $\Delta(\Sigma_a)$ denotes the probability simplex over $\Sigma_a$. The response vector represents the distribution $p$ of feedback signals under policy $a$. Response vectors over time are used by the DM to uncover the underlying distribution. 
\\
Feedback is said to be \emph{deterministic} if a unique feedback signal is generated by each policy-outcome pair with probability one \citep{CesaBianchiEtAl2006,LugosiEtAl2008}. Such feedback is represented by a mapping $\sigma_a:[m]\to\Sigma_a$. Without loss of generality, $\Sigma_a=\sigma_a([m])$ is assumed so that every row of $M_a$ contains at least one nonzero entry. For each signal $y\in\Sigma_a$, the corresponding \emph{consistent set} is defined as $C_a(y)=\{i\in[m]:\sigma_a(i)=y\}$. The probability of observing signal $y$ under policy $a$ is given by $q_a(p)_y=\sum_{i\in C_a(y)}p_i$. Since the outcome space is finite, the partition induced by deterministic feedback is finite even when the feedback signals are real-valued.\\
\\
Two outcome distributions are observationally indistinguishable under policy $a$ if they induce the same response vector \citep[cf.][]{FudenbergLevine1993}. The set of all outcome distributions that cannot be distinguished from $p$ based on the feedback associated with policy $a$ alone is given by
\[
U_a(p)=\{p'\in\Delta_m:M_ap'=M_ap\}
      =(p+\ker M_a)\cap\Delta_m.
\]

\paragraph{Greedy maximum likelihood.}
Let $N_{a,y}(t)$ denote the number of observations of feedback signal $y$ under policy $a$ prior to round $t$, including those from an initial collection of $n_0$ observations. At each round $t$, a maximum likelihood estimate of the unknown outcome distribution is obtained by maximizing the log-likelihood function over the probability simplex \citep{Turnbull1976,DempsterEtAl1977,BorreroSaure2025}:
\[
\hat p_t\in\arg\max_{p'\in\Delta_m}\ell_t(p'),
\qquad
\ell_t(p')=\sum_{a\in\mathcal{A}}\sum_{y\in\Sigma_a}
N_{a,y}(t)\log(M_ap')_y.
\]
Terms corresponding to zero observation counts are defined to be zero. If $N_{a,y}(t)>0$ and $(M_ap')_y=0$, the log-likelihood is assigned the value $-\infty$. Since $\ell_t$ is concave and upper semicontinuous on the compact set $\Delta_m$ and is finite at every distribution with strictly positive coordinates, a maximum is attained. The maximizer need not be unique.\\
\\
Based on the current estimate $\hat p_t$, a policy that maximizes the estimated expected reward is selected according to $a_t\in\arg\max_{a\in\mathcal{A}}r_a^\top\hat p_t$ \citep[cf.\ GreedyMLE in][]{SlivkinsEtAl2025}. The rule for selecting among maximizing policies is specified in Section~\ref{sec:main}. No policy that is suboptimal under the current estimate is deliberately selected for information acquisition.

\section{Geometry of optimality regions}

For each policy $a\in\mathcal{A}$, the \emph{optimality region} is defined as the set of outcome distributions under which policy $a$ is optimal. This region is referred to as the \emph{cell} of policy $a$ by \citet{BartokEtAl2011,BartokEtAl2014} and is represented by the polytope
\[
P_a=\{p\in\Delta_m:(r_a-r_b)^\top p\geq 0
\ \forall b\in\mathcal{A}\}.
\]
Let $\mathcal{P}$ denote the set of \emph{supported Pareto-optimal} policies whose optimality regions have nonempty interior relative to $\Delta_m$. These correspond to the Pareto-optimal actions defined by \citet{BartokEtAl2014}. Among policies with identical reward vectors, only one representative is retained in $\mathcal{P}$ thus $r_a\neq r_b$ for any two distinct policies $a,b\in\mathcal{P}$. The optimality regions associated with policies in $\mathcal{P}$ collectively cover $\Delta_m$ and have pairwise disjoint interiors \citep[][Ch.~37]{BartokEtAl2014,LattimoreSzepesvari2020}.\\
\\
Two policies $a,b\in\mathcal{P}$ are referred to as \emph{neighbors} if $P_a\cap P_b$ is a facet of $P_a$ that intersects the relative interior of $\Delta_m$. The symmetry of this relation is established in Lemma~\ref{lem:geom}(d). The expected rewards of the two policies are equal at every distribution on the shared facet, i.e., $(r_a-r_b)^\top p=0$ for all $p\in P_a\cap P_b$. For each $a\in\mathcal{P}$, the set of facet normals associated with its neighboring policies is defined as $\mathcal{D}(a)=\{r_a-r_b:b\text{ is a neighbor of }a\}$.\\
\\
Since $P_a$ is full-dimensional relative to the affine hull of $\Delta_m$, it can be represented as the intersection of the halfspaces associated with its facets within this affine hull (\citealp[Ch.~2]{Ziegler1995}; \citealp{Schrijver1986}). Every facet of $P_a$ that is not contained in the boundary of $\Delta_m$ is shared with a neighboring policy (Lemma~\ref{lem:facets}). The remaining facets are contained in facets of $\Delta_m$ defined by $p_i=0$ for some $i\in[m]$. Since these boundary constraints are already imposed by the simplex, the optimality region of each policy $a\in\mathcal{P}$ can be equivalently represented as
\[
P_a=\{p\in\Delta_m:d^\top p\geq 0
\ \forall d\in\mathcal{D}(a)\}.
\]
The global optimality of a supported Pareto-optimal policy at any given distribution $p\in\Delta_m$ can thus be established by comparing its expected reward only with those of its neighboring policies.

\section{Self-determinability and relevant pairs}
\label{sec:selfdet}

Let $\interior P_a$ denote the interior of $P_a$ relative to $\Delta_m$ and let $\operatorname{relint}$ denote the relative interior of a set with respect to its affine hull \citep[Sec.~6]{Rockafellar1970}.

\begin{lemma}[Nondegeneracy of optimality regions]
\label{lem:nd}
For any $a\in\mathcal{P}$, every facet $F$ of $P_a$ that is not contained in the boundary of $\Delta_m$ contains a point $p\in\operatorname{relint}(F)$ with $p_i>0$ for all $i\in[m]$.
\end{lemma}

\noindent The proof is provided in Appendix~\ref{app:A}. The existence of such a point is established in Lemma~\ref{lem:nd} without imposing an additional nondegeneracy assumption. In partial monitoring, nondegeneracy refers to the absence of actions with nonempty but lower-dimensional optimality regions \citep[Ch.~37]{LattimoreSzepesvari2020}. Nondegeneracy in this sense is not required here.

\begin{lemma}[Facets and neighbors]
\label{lem:facets}
Let $a\in\mathcal{P}$ and let $F$ be a facet of $P_a$ that is not contained in the boundary of $\Delta_m$. Then $F=P_a\cap P_b$ for some neighbor $b$ of $a$.
\end{lemma}

\noindent This is a standard property of the cell decomposition. A proof is provided in Appendix~\ref{app:A} for completeness.

\begin{lemma}[Local geometry]
\label{lem:geom}
Let $a\in\cP$.
\begin{enumerate}[label=(\alph*),leftmargin=*]

\item The interior of $P_a$ relative to $\simplex$ is characterized by $\interior P_a=\{p\in\simplex:d^\top p>0\ \forall d\in\cD(a)\}$.

\item If $p\in\interior P_a$ and $b\in\cA$ is optimal at $p$, then $(r_a-r_b)^\top v\geq 0$ for every $v\in\simplex$. Thus $P_b\cap\interior P_a=\emptyset$ for every $b\in\cP\setminus\{a\}$. If all coordinates of $p\in\interior P_a$ are positive then $r_b^\top p<r_a^\top p$ for every $b\in\cA$ with $r_b\neq r_a$.

\item For any $p\in\simplex$, policy $a$ is the unique optimal policy among those in $\cP$ if and only if $p\in\interior P_a$.

\item Let $b$ be a neighbor of $a$. Define $d=r_a-r_b$ and $F=P_a\cap P_b$. Let $x\in\operatorname{relint}(F)$ have strictly positive coordinates as established in Lemma~\ref{lem:nd}. Then $a$ is a neighbor of $b$ and there exists $r>0$ such that every $p\in\simplex$ satisfying $\|p-x\|_1<r$ also satisfies
\[
\begin{aligned}
d^\top p>0 &\ \Rightarrow\ p\in\interior P_a,\\
d^\top p<0 &\ \Rightarrow\ p\in\interior P_b,\\
d^\top p=0 &\ \Rightarrow\ p\in F.
\end{aligned}
\]

\end{enumerate}
\end{lemma}

\noindent The proof is in Appendix~\ref{app:A}. These standard properties have been stated here only for the form required for the subsequent analysis.

\begin{definition}[Self-determinability]
A policy $a\in\mathcal{P}$ is said to be \emph{self-determinable} if $\mathcal{D}(a)\subseteq\rowspan(M_a)$.
\end{definition}

\noindent Since the columns of $M_a$ sum to one, $\mathbf{1}$ belongs to $\rowspan(M_a)$. Membership of a vector $d$ in $\rowspan(M_a)$ is therefore invariant under the addition of a scalar multiple of $\mathbf{1}$. On the probability simplex, such an addition changes $d^\top p$ only by a known constant.\\
\\
In the terminology of linear models, self-determinability requires every facet slack $d^\top p$ with $d\in\mathcal{D}(a)$ to be an estimable linear function of $p$ under the design matrix $M_a$ \citep{Scheffe1959,Searle1971}; see Lemma~\ref{lem:equiv}(ii). This condition can be viewed as a single-policy analogue of the row-space conditions used to define observability in partial monitoring; see Remark~\ref{rem:obs}.\\
\\
A related notion is self-observability in online learning with feedback graphs \citep{MannorShamir2011,AlonEtAl2015}, where the loss of an action is observed upon selecting that action. Under self-determinability, the reward differences between a policy and its neighbors must instead be identifiable from its own feedback distribution. The realized reward need not be observed. A related information sufficiency condition is studied by \citet{bennouna2025data}, where the decision-relevant directions of an unknown cost vector must be recoverable from the available measurements. Self-refutation of every suboptimal supported policy at every distribution with a unique optimal policy is equivalent to self-determinability of every supported policy (Theorem~\ref{thm:char}).

\begin{lemma}[Equivalent characterizations of self-determinability]
\label{lem:equiv}
For any $a\in\mathcal{P}$, the following statements are equivalent.

\begin{enumerate}[label=(\roman*),leftmargin=*]

\item Policy $a$ is self-determinable.

\item Every facet slack $d^\top p$ with $d\in\mathcal{D}(a)$ can be represented as a linear function of the response vector. For each $d\in\mathcal{D}(a)$, there exists a vector $\lambda_d$ such that $d^\top p=\lambda_d^\top q_a(p)$ for every $p\in\Delta_m$.

\item Every facet normal $d\in\mathcal{D}(a)$ is orthogonal to $\ker M_a$. Equivalently, the affine fibers $p+\ker M_a$ are parallel to the hyperplanes associated with the facets corresponding to $\mathcal{D}(a)$.

\item For every $p\in\Delta_m$, the indistinguishability set $U_a(p)$ is either entirely contained in $P_a$ or disjoint from $P_a$, i.e., either $U_a(p)\subseteq P_a$ or $U_a(p)\cap P_a=\emptyset$.

\item The vulnerability of policy $a$ is equal to zero, where
\[
V(a)=\max\left\{
(r_b-r_a)^\top p:
\begin{array}{l}
b\in\mathcal{A},\ p,\hat p\in\Delta_m,\\
\hat p\in P_a,\ M_ap=M_a\hat p
\end{array}
\right\}.
\]
The maximum is attained since $\mathcal{A}$ is finite and the feasible set of $(p,\hat p)$ is compact and nonempty.

\end{enumerate}

Under deterministic feedback, these statements are also equivalent to the condition that every facet normal $d\in\mathcal{D}(a)$ is constant on each consistent set $C_a(y)$.
\end{lemma}

\begin{proof}
\emph{(i)$\Leftrightarrow$(ii).}
Suppose $d\in\rowspan(M_a)$. Then there exists a vector $\lambda_d$ satisfying $d=M_a^\top\lambda_d$. It follows that $d^\top p=\lambda_d^\top M_ap=\lambda_d^\top q_a(p)$ for every $p\in\simplex$.\\
\\
Conversely, suppose $d^\top p=\lambda_d^\top M_ap$ for every $p\in\simplex$. This identity holds at each vertex $e_1,\dots,e_m$ of $\simplex$. Since these vertices form a basis of $\R^m$, it follows that $d=M_a^\top\lambda_d\in\rowspan(M_a)$.\\
\\
\emph{(i)$\Leftrightarrow$(iii).}
The equivalence follows from the identity $\rowspan(M_a)=(\ker M_a)^\perp$ \citep{Strang1993}.\\
\\
\emph{(iii)$\Rightarrow$(iv).}
Let $p'\in U_a(p)$. By definition of $U_a(p)$, $p'-p\in\ker M_a$. Under condition~(iii), every $d\in\cD(a)$ is orthogonal to $\ker M_a$ therefore $d^\top p'=d^\top p$ for every $d\in\cD(a)$. Since membership in $P_a$ is characterized by the inequalities $d^\top p\geq 0$ for all $d\in\cD(a)$ (Lemma~\ref{lem:facets}), $p'\in P_a$ if and only if $p\in P_a$. Hence $U_a(p)\subseteq P_a$ whenever $p\in P_a$ and $U_a(p)\cap P_a=\emptyset$ otherwise.\\
\\
\emph{(iv)$\Rightarrow$(v).}
The choice $b=a$ and $p=\hat p\in P_a$ is feasible by definition of vulnerability. This implies $V(a)\geq 0$. Suppose $\hat p\in P_a$ and $M_ap=M_a\hat p$. Then $p\in U_a(\hat p)$. Since $\hat p\in U_a(\hat p)\cap P_a$, condition~(iv) implies $U_a(\hat p)\subseteq P_a$. Policy $a$ is therefore optimal at $p$ and $(r_b-r_a)^\top p\leq 0$ for every $b\in\cA$. Hence $V(a)=0$.\\
\\
\emph{(v)$\Rightarrow$(i).}
Suppose policy $a$ is not self-determinable. Then there exists $d=r_a-r_b\in\cD(a)$ such that $d\notin\rowspan(M_a)$. Since $\rowspan(M_a)=(\ker M_a)^\perp$, there exists $u\in\ker M_a$ satisfying $d^\top u\neq 0$. Without loss of generality, assume $d^\top u<0$. Since the columns of $M_a$ sum to one, $\mathbf{1}^\top M_a=\mathbf{1}^\top$ therefore $\mathbf{1}^\top u=\mathbf{1}^\top M_au=0$.\\
\\
Since $b$ is a neighbor of $a$, the shared facet $P_a\cap P_b$ is not contained in the boundary of $\simplex$. By Lemma~\ref{lem:nd}, there exists $\hat p\in P_a\cap P_b$ with strictly positive coordinates. Both policies are optimal at $\hat p$ hence $d^\top\hat p=0$.\\
\\
For sufficiently small $\epsilon>0$, the distribution $p=\hat p+\epsilon u$ has strictly positive coordinates that sum to one. Thus $p\in\simplex$. Since $u\in\ker M_a$, $M_ap=M_a\hat p$. However,
\[
(r_b-r_a)^\top p
=-d^\top\hat p-\epsilon d^\top u
=-\epsilon d^\top u>0.
\]
A feasible solution with a strictly positive objective value is therefore obtained in the definition of $V(a)$. This contradicts $V(a)=0$ and establishes self-determinability of policy $a$.\\
\\
\emph{Deterministic feedback:}
Under deterministic feedback, the rows of $M_a$ are given by the indicator vectors $\mathbf{1}_{C_a(y)}$ of the consistent sets. Since these sets form a partition of $[m]$, their indicator vectors span exactly the set of vectors that are constant on each consistent set. Thus $\cD(a)\subseteq\rowspan(M_a)$ if and only if every $d\in\cD(a)$ is constant on each consistent set $C_a(y)$.
\end{proof}

\noindent In the terminology of partial identification, $U_a(p)$ is the identified set of outcome distributions given the response vector of policy $a$ \citep{Manski2003}. Under condition~(iv), the optimality of policy $a$ is identified even when the underlying outcome distribution is only partially identified. The indistinguishable distributions play a role analogous to the alternative distributions considered in regret lower bounds. The vulnerability $V(a)$ measures the largest suboptimality gap of policy $a$ at a distribution that cannot be distinguished through its own feedback from a distribution at which it is optimal. This quantity is related to the notion of a decoy in \citet[Definition~2]{SlivkinsEtAl2025}.

\begin{definition}[Decision-relevant pairs]
Under deterministic feedback, a pair of distinct outcomes $\{i,j\}$ is said to be \emph{relevant for} a policy $a\in\cP$ if both outcomes belong to the same consistent set of policy $a$ and $d_i\neq d_j$ for some $d\in\cD(a)$.\\
\\
The set of all relevant pairs associated with policy $a$ is denoted by $R(a)$. For a given facet normal $d\in\cD(a)$, the subset of relevant pairs satisfying $d_i\neq d_j$ is denoted by $R_d(a)$. The union of relevant pairs across all supported Pareto-optimal policies is denoted by $R=\bigcup_{a\in\cP}R(a)$. The graph $G_R=([m],R)$ is referred to as the \emph{relevance graph}.
\end{definition}

\noindent When every pair of outcomes is required to be distinguished, the corresponding separation problem is related to identifying codes and test covers. By considering only relevant pairs, the separation requirements are restricted to outcome distinctions that affect policy optimality. A similar restriction is imposed through equivalence classes and decision regions in Bayesian active learning \citep{golovin2010near,javdani2014near}.\\
\\
Let $\{i,j\}$ be a relevant pair for policy $a$ and let $p$ be a distribution with $p_j>0$. Since both outcomes belong to the same consistent set, probability mass can be redistributed from outcome $j$ to outcome $i$ without changing the response vector of policy $a$. For any $0<t\leq p_j$, this redistribution changes the facet slack $d^\top p$ by $t(d_i-d_j)$. By the definition of a relevant pair, this change is nonzero for at least one $d\in\cD(a)$. The expected reward difference between policy $a$ and at least one of its neighbors therefore changes despite the response vector remaining unchanged. This reward difference cannot be identified from the feedback associated with policy $a$ alone.

\begin{corollary}[Self-determinability and relevant pairs]
\label{cor:bridge}
Under deterministic feedback, a policy $a\in\cP$ is self-determinable if and only if $R(a)=\emptyset$.
\end{corollary}

\begin{proof}
By definition, $R(a)=\emptyset$ if and only if every $d\in\cD(a)$ is constant on each consistent set of policy $a$. Under deterministic feedback, this condition is equivalent to self-determinability by Lemma~\ref{lem:equiv}.
\end{proof}

For $a\in\cP$ and $p\in P_a$, the \emph{confounding alternatives} of policy $a$ at $p$ are defined as the outcome distributions that cannot be distinguished from $p$ through the feedback of policy $a$ but at which $a$ is not optimal (cf.\ the alternative sets of \citealp{GravesLai1997,KomiyamaEtAl2015}). This set is given by
\[
\begin{aligned}
\mathrm{Conf}_a(p)
&=\{p'\in\simplex:M_ap'=M_ap,\ 
\exists b\in\cA:(r_b-r_a)^\top p'>0\}\\
&=U_a(p)\setminus P_a.
\end{aligned}
\]

\begin{proposition}[Confounding alternatives and facet geometry]
\label{prop:confound}
Suppose feedback is deterministic and let $a\in\cP$.
\begin{enumerate}[label=(\alph*),leftmargin=*]

\item For every $p\in P_a$, the set of confounding alternatives is characterized by
\[
\mathrm{Conf}_a(p)=
\bigcup_{d\in\cD(a)}
\{p'\in U_a(p):d^\top p'<0\}.
\]

\item For every $p\in\simplex$, $p'\in U_a(p)$ and $d\in\cD(a)$, the absolute change in the facet slack is bounded by
\[
|d^\top p'-d^\top p|
\leq\frac{1}{2}\|p'-p\|_1
\max_{\{i,j\}\in R_d(a)}|d_i-d_j|,
\]
where the maximum over the empty set is defined to be zero. Compared with the standard bound $|\E_{p'}f-\E_pf|\leq\frac{1}{2}\|p'-p\|_1(\max f-\min f)$ \citep[Ch.~4]{LevinEtAl2009}, the oscillation of $d$ is restricted to relevant pairs.

\item The following conditions are equivalent:
\begin{enumerate}[label=(\roman*)]
\item $\mathrm{Conf}_a(p)=\emptyset$ for every $p\in P_a$.
\item $R(a)=\emptyset$.
\item Policy $a$ is self-determinable.
\end{enumerate}

\end{enumerate}
\end{proposition}

\noindent The proof is provided in Appendix~\ref{app:A}.

\begin{proposition}[Coarsest self-determinable refinement]
\label{prop:coarsest}
Suppose feedback is deterministic and let $a\in\cP$. Define the equivalence relation $i\approx_a j$ if $\sigma_a(i)=\sigma_a(j)$ and $d_i=d_j$ for every $d\in\cD(a)$. Let $\sigma'$ be a deterministic refinement of $\sigma_a$, $\sigma'(i)=\sigma'(j)$ only if $\sigma_a(i)=\sigma_a(j)$.\\
\\
Policy $a$ is self-determinable under $\sigma'$ if and only if every consistent set induced by $\sigma'$ is contained in an equivalence class of $\approx_a$. The partition induced by $\approx_a$ is therefore the coarsest refinement of the feedback partition of policy $a$ under which self-determinability is satisfied. Under this refinement, each consistent set $C$ of policy $a$ is partitioned into a number of equivalence classes equal to the number of distinct vectors $(d_i)_{d\in\cD(a)}$ for $i\in C$.
\end{proposition}

\noindent The proof is provided in Appendix~\ref{app:A}.\\
\\
The partition induced by $\approx_a$ is the coarsest common refinement of the feedback partition $\{C_a(y)\}_{y\in\Sigma_a}$ and the partition of $[m]$ into the level sets of the mapping $i\mapsto(d_i)_{d\in\cD(a)}$. The existence of the coarsest common refinement of two partitions and its representation through the nonempty intersections of their cells are standard results \citep[see, e.g.,][]{davey2002introduction}. In Proposition~\ref{prop:coarsest}, this refinement is characterized as the coarsest refinement sufficient for self-determinability. Since a refinement of a feedback partition is more informative in the sense of \citet{Blackwell1953}, the partition induced by $\approx_a$ is the least informative refinement of the existing feedback that allows every facet slack of policy $a$ to be identified. This characterization is analogous to that of a minimal sufficient partition in statistics \citep{LehmannScheffe1950}.\\
\\
\begin{remark}[Relation to observability]
\label{rem:obs}
In partial monitoring, local observability requires the reward difference $r_a-r_b$ between neighboring actions to be recoverable from the feedback associated with actions in their neighborhood \citep{BartokEtAl2014}, \citep[Ch.~37]{LattimoreSzepesvari2020}. Under the notion of observer sets, feedback from additional actions may also be used \citep{BartokEtAl2012,LinEtAl2014}. Self-determinability imposes a stronger requirement under which the reward difference must be recoverable from the feedback of policy $a$ alone. This distinction is relevant under greedy learning since feedback from neighboring policies may not be collected in the absence of deliberate exploration.\\
\\
Self-determinability of every $a\in\cP$ implies local observability since $r_a-r_b\in\rowspan(M_a)$ for every neighboring pair. The neighbor relation defined here coincides with that of \citet{BartokEtAl2014} for Pareto-optimal actions. To see this, suppose $P_a\cap P_b$ has dimension $m-2$ and is contained in the boundary of $\Delta_m$. Then $P_a\cap P_b$ is contained in a facet of $\Delta_m$ defined by $p_i=0$ for some $i\in[m]$. Since $(r_a-r_b)^\top p=0$ on this shared facet, it follows that $r_a-r_b=\lambda e_i$ for some $\lambda\neq 0$. One of the two policies would therefore have an optimality region contained in the boundary of $\Delta_m$, contradicting $a,b\in\cP$.\\
\\
Self-determinability differs from strong local observability as defined by \citet{tsuchiya2020analysis}, under which $r_a-r_b\in\rowspan(M_a)+\rowspan(M_b)$ is required for all pairs of actions. Strong local observability includes pairs of actions that are not neighbors but permits feedback from both actions to be combined. Self-determinability is restricted to comparisons between neighboring supported policies and requires the corresponding reward differences to be identifiable from the feedback of each policy separately.
\end{remark}

\paragraph{Conditions at a fixed distribution.}
Fix an outcome distribution $p\in\simplex$ with a unique optimal policy $a^*\in\cP$. A suboptimal policy $a\in\cP$ is said to be \emph{self-refuting at} $p$ if $U_a(p)\cap P_a=\emptyset$. Under this condition, policy $a$ is suboptimal at every outcome distribution consistent with its response vector at $p$. The corresponding margin is defined as
\[
\kappa_a(p)=\min_{p'\in P_a}
\|M_ap'-q_a(p)\|_1.
\]
This margin measures the minimum distance between the true response vector of policy $a$ and the set of response vectors associated with distributions at which $a$ is optimal. It is related to the distance to the boundary of an optimality region considered by \citet{KomiyamaEtAl2015}.\\
\\
The optimal policy $a^*$ is said to be \emph{self-confirming at} $p$ if $U_{a^*}(p)\cap P_b=\emptyset$ for every $b\in\cP\setminus\{a^*\}$. Since the optimality regions associated with policies in $\cP$ cover $\simplex$, this condition is equivalent to $U_{a^*}(p)\subseteq\interior P_{a^*}$ by Lemma~\ref{lem:geom}(c). The corresponding margin is defined as
\[
\rho^*(p)=
\min_{b\in\cP\setminus\{a^*\}}
\min_{p'\in P_b}
\|M_{a^*}p'-q_{a^*}(p)\|_1,
\]
with the convention that $\rho^*(p)=+\infty$ if $\cP=\{a^*\}$. Both margins are measured in the space of response vectors and are strictly positive under their respective conditions (Lemma~\ref{lem:margins}).\\
\\
Self-refutation of a suboptimal policy $a$ at $p$ is related to self-identifiability of a suboptimal arm \citep{SlivkinsEtAl2025}. In the present setting, the optimality of policy $a$ is ruled out by fixing its feedback distribution rather than its mean reward. Such a policy cannot be supported in a single-agent self-confirming equilibrium \citep{FudenbergLevine1993} since every belief consistent with its feedback distribution makes it suboptimal.\\
\\
Self-confirmation of the optimal policy $a^*$ imposes a different requirement. Under this condition, every outcome distribution consistent with the response vector of $a^*$ belongs to $\interior P_{a^*}$. The set of alternatives $\mathcal{C}(p)$ defined before Lemma~\ref{lem:gl} is contained in $U_{a^*}(p)\setminus P_{a^*}$ and is therefore empty. The corresponding logarithmic regret lower bound of \citet{GravesLai1997} and \citet{KomiyamaEtAl2015} is zero.

\section{Regret guarantees for greedy learning}\label{sec:main}

\paragraph{Assumptions for the regret analysis.}
The following assumptions are imposed throughout this section.

\begin{enumerate}[label=(C\arabic*),leftmargin=*]

\item \emph{Deterministic feedback:}
Although the equivalences in Lemma~\ref{lem:equiv} hold for general signal matrices, deterministic feedback is assumed in the analysis of Theorems~\ref{thm:bounded}--\ref{thm:trap}.

\item \emph{Selection among optimal policies:}
At each $t$, a policy belonging to $\cP$ is selected from the maximizers of $r_a^\top\hat p_t$. Since the optimality regions associated with policies in $\cP$ cover $\simplex$, at least one such policy exists at every estimate $\hat p_t$. This restriction therefore applies only to the selection among maximizing policies. When several policies are associated with the same reward vector, the representative retained in $\cP$ is selected and the subsequent analysis applies to its signal matrix. A procedure for implementing this selection without explicit enumeration of $\cP$ is provided in Lemma~\ref{lem:tiebreak}. Whenever $a_t=a$, both $a\in\cP$ and $\hat p_t\in P_a$ hold.

\item \emph{Initial observations.}
Before the first decision period, a collection of $n_{0,c}$ observations is available for each policy $c$ belonging to a set $\cA_0\subseteq\cA$. The total number of initial observations is denoted by $n_0=\sum_{c\in\cA_0}n_{0,c}$. For each $c\notin\cA_0$, let $n_{0,c}=0$. Each initial observation is assumed to have positive probability under the true outcome distribution $p$. The availability of initial observations is commonly assumed in the analysis of greedy algorithms \citep{KannanEtAl2018,SlivkinsEtAl2025}. In Theorem~\ref{thm:exp}, the additional assumption is imposed that the initial observations are generated according to the model using policies in $\cP$.

\item \emph{Representation of the observation process.}
Since the outcomes are independent and identically distributed, the conditional distribution of the feedback obtained upon selecting policy $c$ is given by $q_c(p)$ conditional on the preceding observations and policy selections. An equivalent representation of the observation process is obtained by generating a sequence $Y_{c,1},Y_{c,2},\ldots$ for each policy $c$ \citep[Sec.~4.6]{LattimoreSzepesvari2020}. The observations within each sequence are independent and identically distributed according to $q_c(p)$ and the sequences associated with distinct policies are mutually independent. When the initial observations are treated as fixed, the $s$th selection of policy $c$ after initialization reveals $Y_{c,s}$. When the initial observations are generated according to the model, they are represented by the first $n_{0,c}$ entries of the corresponding sequence and the $s$th subsequent selection reveals $Y_{c,n_{0,c}+s}$.

\end{enumerate}

\paragraph{Notation.}
Let $s_c(t)$ denote the number of decision periods prior to $t$ in which policy $c$ has been selected. The total number of observations associated with policy $c$ prior to period $t$ is given by $n_c(t)=n_{0,c}+s_c(t)$. Whenever $n_c(t)>0$, the empirical distribution of these observations is denoted by $\hat q_c(t)\in\Delta(\Sigma_c)$. The expected reward gap associated with policy $c$ is defined as $\Delta_c(p)=\max_{b\in\cA}\mu_b(p)-\mu_c(p)$ and the maximum reward gap is denoted by $\Delta_{\max}=\max_{c\in\cA}\Delta_c(p)$. Let $L=|\cP|$. Among the policies in $\cP\cup\cA_0$, the maximum number of feedback signals with positive probability under $p$ is denoted by $k$ and the minimum positive feedback probability is denoted by $q_{\min}$. Define $\alpha=k/q_{\min}$. Since $\cA$ is finite, bounds on these quantities that are independent of the choice of $\cA_0$ can be obtained by taking the corresponding maximum and minimum over $\cA$. The Kullback--Leibler divergence is denoted by $\mathrm{KL}$ \citep[Ch.~2]{CoverThomas2006}.

\paragraph{Auxiliary results.}
The technical lemmas required for the regret analysis are provided in Appendix~\ref{app:B}.

\begin{theorem}[Bounded regret under self-refutation]
\label{thm:bounded}
Let $p$ be an outcome distribution with a unique optimal policy $a^*\in\cP$. Suppose every suboptimal policy $a\in\cP$ is self-refuting at $p$. Then there exists a finite constant $C(p,n_0)$ such that $\E R_T\leq C(p,n_0)$ for every horizon $T$, every admissible maximum likelihood selection rule and every collection of initial observations of size $n_0$ satisfying (C3). The total number of suboptimal policy selections under greedy learning is almost surely finite.
\end{theorem}

\noindent The proof is provided in Appendix~\ref{app:C}. When $L\geq 2$, the regret bound depends on the underlying distribution through quantities including the minimum self-refutation margin $\kappa=\min_{a\in\cP\setminus\{a^*\}}\kappa_a(p)$. The dependence on the initial observations is restricted to their total number $n_0$ and is independent of their allocation across policies and their realized feedback values. The case $L=1$ is immediate since no suboptimal supported policy can be selected.\\
\\
Unlike the logarithmic regret guarantees established for greedy learning with observed rewards by \citet{SlivkinsEtAl2025}, the bound in Theorem~\ref{thm:bounded} does not grow with the decision horizon. In Theorem~\ref{thm:bounded}, bounded regret is established under partial monitoring without deliberate exploration and without requiring self-confirmation of the optimal policy.

\begin{theorem}[Exponential convergence to the optimal policy]
\label{thm:exp}
Let $p$ be an outcome distribution with a unique optimal policy $a^*\in\cP$. Suppose every suboptimal policy $a\in\cP$ is self-refuting at $p$ and the optimal policy $a^*$ is self-confirming at $p$. Suppose further that the initial observations are generated according to the model using policies in $\cP$ as specified in (C3). Let $L=|\cP|\geq 2$. Then for every $t\geq 4L$ and every admissible maximum likelihood selection rule,
\[
\Pr(a_t\neq a^*)\leq 2Lk(t+n_0)e^{-ct},
\]
where $c=2q_{\min}c_0/(kL)$ and
\[
c_0=\min\left\{
\frac{\kappa_{\min}^2}{32(L-1)},
\frac{(\rho^*)^2}{32}
\right\}.
\]
Here $\kappa_{\min}=\min_{a\in\cP\setminus\{a^*\}}\kappa_a(p)$ and $\rho^*=\rho^*(p)$.
\end{theorem}

\noindent The proof is provided in Appendix~\ref{app:C}. The exponential decay in the probability of selecting a suboptimal policy is analogous to the error rates established for fixed-budget best-arm identification \citep{AudibertEtAl2010,KaufmannEtAl2016}. In the present setting, this rate is obtained without deliberate exploration. Under self-confirmation, the optimality of $a^*$ can be established from its response vector alone. The constants in the exponential bound have not been optimized. Sharper concentration bounds based on the method of types \citep{Csiszar1998} may be used to improve these constants.\\
\\
The almost-sure finiteness of suboptimal policy selections established in Theorem~\ref{thm:bounded} implies that the optimal policy is selected in every decision period after some finite random period. This behavior contrasts with incomplete learning, under which a suboptimal policy may continue to be selected indefinitely. A sufficient condition for such behavior under greedy maximum likelihood learning is established in the following theorem.

\begin{theorem}[Persistent selection of a suboptimal policy]
\label{thm:trap}
Suppose there exists a suboptimal policy $a\in\cP$ such that $U_a(p)\cap\interior P_a\neq\emptyset$. Then for every $\eta>0$, there exist a maximum likelihood selection rule and a collection of initial observations satisfying (C3) under which policy $a$ is selected in every decision period with probability at least $1-\eta$. The expected cumulative regret satisfies $\E R_T\geq(1-\eta)\Delta_a(p)T$ for every horizon $T$.
\end{theorem}

\noindent The proof is provided in Appendix~\ref{app:C}. Under the construction in Theorem~\ref{thm:trap}, the probability of selecting the same suboptimal policy indefinitely can be made arbitrarily close to one through an appropriate choice of the maximum likelihood selection rule and initial observations.\\
\\
The log-likelihood depends on $p'$ only through the response vectors $M_cp'$ associated with policies for which observations are available. The maximum likelihood estimate need not be unique. For any maximum likelihood estimate $\hat p_t$, a perturbation along a direction in $\bigcap_{c:\,n_c(t)>0}\ker M_c$ preserves the likelihood provided that the perturbed estimate remains in $\simplex$. In the construction of Theorem~\ref{thm:trap}, all observations are associated with policy $a$. Under deterministic feedback, the set of maximum likelihood estimates is therefore given by $\{p'\in\simplex:M_ap'=\hat q_a(t)\}$. An estimate from this set is selected according to the maximum likelihood selection rule constructed in the proof. Whether commonly used estimation procedures such as EM initialized at the uniform distribution can also result in persistent selection of a suboptimal policy remains an open question (Section~\ref{sec:scope}).

\begin{theorem}[Characterization of self-determinability]
\label{thm:char}
The following conditions are equivalent:
\begin{enumerate}[label=(\alph*),leftmargin=*]

\item Every policy $a\in\cP$ is self-determinable.

\item At every distribution $p$ belonging to the interior of an optimality region associated with a policy in $\cP$, every suboptimal policy in $\cP$ is self-refuting at $p$.

\item At every such distribution $p$, every suboptimal policy in $\cP$ is self-refuting at $p$ and the optimal policy in $\cP$ is self-confirming at $p$.

\end{enumerate}

Under condition~(a), the conclusions of Theorems~\ref{thm:bounded} and~\ref{thm:exp} hold at every such distribution $p$ under their respective assumptions on the initial observations. If condition~(a) is violated, there exists a distribution $p$ with a unique optimal policy in $\cP$ at which a suboptimal policy can be selected indefinitely under an appropriate maximum likelihood selection rule and collection of initial observations as described in Theorem~\ref{thm:trap}.
\end{theorem}

\begin{proof}
By Lemma~\ref{lem:geom}(c), a distribution $p\in\simplex$ belongs to the interior of an optimality region associated with a policy in $\cP$ if and only if there exists a unique optimal policy $a^*$ among the policies in $\cP$. In this case, $p\in\interior P_{a^*}$.

\medskip
\noindent
\emph{(a)$\Rightarrow$(c).}
Suppose every policy in $\cP$ is self-determinable and let $p\in\interior P_{a^*}$. For any suboptimal policy $a\in\cP$, $p\notin P_a$ by Lemma~\ref{lem:geom}(b). Since $p\in U_a(p)\setminus P_a$, self-determinability of policy $a$ implies $U_a(p)\cap P_a=\emptyset$ by Lemma~\ref{lem:equiv}(iv). Every suboptimal policy in $\cP$ is therefore self-refuting at $p$.\\
\\
For the optimal policy $a^*$, let $p'\in U_{a^*}(p)$. By Lemma~\ref{lem:equiv}(ii), for every $d\in\cD(a^*)$,
\[
d^\top p'
=\lambda_d^\top q_{a^*}(p')
=\lambda_d^\top q_{a^*}(p)
=d^\top p>0,
\]
where the strict inequality follows from Lemma~\ref{lem:geom}(a). By the same lemma, $p'\in\interior P_{a^*}$. It follows from Lemma~\ref{lem:geom}(b) that $p'\notin P_b$ for every $b\in\cP\setminus\{a^*\}$. Since this holds for every $p'\in U_{a^*}(p)$, the optimal policy $a^*$ is self-confirming at $p$.

\medskip
\noindent
\emph{(c)$\Rightarrow$(b).}
This implication follows directly from the statement of condition~(c).

\medskip
\noindent
\emph{(b)$\Rightarrow$(a).}
Suppose there exists a policy $a\in\cP$ that is not self-determinable. By Corollary~\ref{cor:bridge}, there exists a relevant pair $\{i,j\}\in R(a)$ and a facet normal $d=r_a-r_b\in\cD(a)$ satisfying $d_i\neq d_j$. Without loss of generality, assume $d_i>d_j$.\\
\\
Let $x$ and $r$ be as specified in Lemma~\ref{lem:geom}(d). As in the proof of Proposition~\ref{prop:confound}(c), define $p=x-\tau(e_i-e_j)$ and $p'=x+\tau(e_i-e_j)$ for sufficiently small $\tau>0$ such that both distributions have strictly positive coordinates and satisfy $\|p-x\|_1<r$ and $\|p'-x\|_1<r$. Since $d^\top x=0$, the corresponding facet slacks satisfy $d^\top p=-\tau(d_i-d_j)<0$ and $d^\top p'=\tau(d_i-d_j)>0$. By Lemma~\ref{lem:geom}(d), $p\in\interior P_b$ and $p'\in\interior P_a$.\\
\\
Since outcomes $i$ and $j$ belong to the same consistent set of policy $a$, $M_a(e_i-e_j)=0$. Thus $M_ap'=M_ap$ and $p'\in U_a(p)\cap\interior P_a$. By Lemma~\ref{lem:geom}(c), policy $b$ is the unique optimal policy among those in $\cP$ at distribution $p$. Policy $a$ is therefore suboptimal at $p$ but is not self-refuting since $U_a(p)\cap P_a\neq\emptyset$. This contradicts condition~(b) and establishes condition~(a).\\
\\
The same construction satisfies the hypothesis of Theorem~\ref{thm:trap} since $U_a(p)\cap\interior P_a\neq\emptyset$. Failure of self-determinability therefore permits persistent selection of a suboptimal policy at some distribution with a unique optimal policy in $\cP$ under an appropriate maximum likelihood selection rule and collection of initial observations.\\
\\
Under condition~(a), condition~(c) holds at every distribution belonging to the interior of an optimality region associated with a policy in $\cP$. The conclusions of Theorems~\ref{thm:bounded} and~\ref{thm:exp} follow under their respective assumptions on the initial observations.
\end{proof}

\noindent
Under condition~(a), bounded expected cumulative regret can also be established from Theorem~\ref{thm:exp} when the initial observations are generated according to the model using policies in $\cP$. Since $\E R_T\leq\Delta_{\max}\sum_{t=1}^T\Pr(a_t\neq a^*)$ and $\sum_{t=4L}^{\infty}2Lk(t+n_0)e^{-ct}<\infty$, the expected cumulative regret is bounded independently of $T$. Theorem~\ref{thm:bounded} provides a more general guarantee under which neither self-confirmation of the optimal policy nor model-generated initial observations are required.\\
\\
Theorem~\ref{thm:char} provides a structural characterization of greedy learning across distributions, as opposed to the instance-dependent characterization of \citet{SlivkinsEtAl2025}. The condition for bounded regret at every distribution with a unique optimal policy in $\cP$ can be verified without knowledge of the underlying distribution $p$. At a fixed distribution $p$, the boundary case in which $U_a(p)\cap P_a\neq\emptyset$ but $U_a(p)\cap\interior P_a=\emptyset$ for a suboptimal policy $a$ is not resolved by Theorems~\ref{thm:bounded} and~\ref{thm:trap}.\\
\\
\noindent
A learner is said to be \emph{consistent} if $\E_p R_T=o(T^\beta)$ for every $\beta>0$ at every outcome distribution $p\in\simplex$ \citep{LaiRobbins1985,KomiyamaEtAl2015}. For a distribution $p$ with a unique optimal reward vector $r_{a^*}$, let $\mathcal C(p)$ denote the set of outcome distributions that cannot be distinguished from $p$ through observations associated with policies having reward vector $r_{a^*}$ but at which policy $a^*$ is suboptimal. This set is defined as
\[
\mathcal C(p)=
\left\{
\begin{array}{ll}
p'\in\simplex:\!
& q_{a'}(p')=q_{a'}(p)
\quad\forall a'\text{ with }r_{a'}=r_{a^*},\\
& a^*\text{ is not optimal at }p'
\end{array}
\right\}.
\]
The asymptotic regret lower bound coefficient $C(p)$ is defined through the following optimization problem \citep{AgrawalEtAl1989,GravesLai1997,CombesEtAl2017}:
\[
\begin{aligned}
C(p)=\inf_{\eta\geq 0}\quad
&\sum_{c:\,r_c\neq r_{a^*}}\eta_c\Delta_c(p)\\
\text{subject to}\quad
&\sum_{c\in\cA}\eta_c
\mathrm{KL}(q_c(p)\|q_c(p'))\geq 1,
\qquad \forall p'\in\mathcal C(p).
\end{aligned}
\]
If $\mathcal C(p)=\emptyset$, then $C(p)=0$. The following single-alternative inequality forms the basis of the regret lower bounds established by \citet{LaiRobbins1985} and \citet{GravesLai1997} and their extension to partial monitoring by \citet{KomiyamaEtAl2015}.

\begin{lemma}[Single-alternative lower bound]
\label{lem:gl}
Let $p,p'\in\Delta_m$ have strictly positive coordinates and distinct unique optimal reward vectors $r_{a^*}$ and $r_b$, respectively. Suppose $\max_{c\in\cA}\mathrm{KL}(q_c(p)\|q_c(p'))<\infty$. Then every consistent learner satisfies
\[
\liminf_{T\to\infty}
\frac{1}{\log T}
\sum_{c\in\cA}
\E_p[s_c(T)]
\mathrm{KL}(q_c(p)\|q_c(p'))
\geq 1.
\]
\end{lemma}

\noindent The inequality is obtained through the standard change-of-measure argument. The argument is based on the decomposition of the Kullback--Leibler divergence between the distributions of observation histories and the inequality of \citet{BretagnolleHuber1979}; see \citet[Ch.~14--16]{LattimoreSzepesvari2020}, \citet[Lemma~1]{KaufmannEtAl2016} and \citet{GarivierEtAl2019}. The coefficient $C(p)$ represents the minimum asymptotic regret cost of observation allocations satisfying the information constraints associated with the alternative distributions.

\begin{theorem}[Exploration and the information lower bound]
\label{thm:lowerbound}
Let $p$ have a unique optimal reward vector represented by policy $a^*\in\cP$. If $a^*$ is self-determinable, then the asymptotic logarithmic regret lower bound coefficient vanishes at $p$, i.e., $C(p)=0$. Suppose there exists a policy $a\in\cP$ that is not self-determinable and a relevant pair $\{i,j\}\in R(a)$ satisfying $\sigma_{a'}(i)=\sigma_{a'}(j)$ for every policy $a'\in\cA$ with $r_{a'}=r_a$. Then at least one of the following statements holds:
\begin{enumerate}[label=(\roman*),leftmargin=*]

\item There exists an outcome distribution at which every consistent learner incurs $\Omega(\log T)$ expected cumulative regret.

\item There exist two observationally indistinguishable outcome distributions $p$ and $p'$ and a constant $c>0$ such that every learner satisfies $\max\{\E_p R_T,\E_{p'}R_T\}\geq cT$ for every horizon $T$.

\end{enumerate}
\end{theorem}

\noindent The first part complements the bounded regret guarantees established under structures for which the Graves--Lai lower bound coefficient vanishes. The second part establishes that the implications of insufficient feedback are not restricted to greedy learning. When a relevant pair cannot be distinguished by any policy with the same reward vector as the corresponding supported policy, bounded expected cumulative regret cannot be achieved by a consistent learner at every outcome distribution.

\begin{proof}[Proof of Theorem~\ref{thm:lowerbound}]
\emph{First part.}
Suppose the optimal policy $a^*$ is self-determinable. Since $a^*$ is among the policies with reward vector $r_{a^*}$, every distribution in $\mathcal C(p)$ must belong to $U_{a^*}(p)$. Since $p\in U_{a^*}(p)\cap P_{a^*}$, self-determinability of $a^*$ implies $U_{a^*}(p)\subseteq P_{a^*}$ by Lemma~\ref{lem:equiv}(iv). Policy $a^*$ is therefore optimal at every distribution in $U_{a^*}(p)$. No such distribution can belong to $\mathcal C(p)$, which requires $a^*$ to be suboptimal. Thus $\mathcal C(p)=\emptyset$ and $C(p)=0$.

\medskip
\noindent
\emph{Second part.}
Let $\{i,j\}\in R(a)$ be a relevant pair and let $d=r_a-r_b\in\cD(a)$ be a facet normal satisfying $d_i\neq d_j$. Without loss of generality, assume $d_i>d_j$. Suppose $\sigma_{a'}(i)=\sigma_{a'}(j)$ for every policy $a'\in\cA$ satisfying $r_{a'}=r_a$. Let $x$ and $r$ be as specified in Lemma~\ref{lem:geom}(d). Define $p=x+\tau(e_i-e_j)$ and $p'=x-\tau(e_i-e_j)$ for sufficiently small $\tau>0$ such that both distributions have strictly positive coordinates and satisfy $\|p-x\|_1<r$ and $\|p'-x\|_1<r$. Since $d^\top x=0$, the corresponding facet slacks satisfy $d^\top p=\tau(d_i-d_j)>0$ and $d^\top p'=-\tau(d_i-d_j)<0$. By Lemma~\ref{lem:geom}(d), $p\in\interior P_a$ and $p'\in\interior P_b$. It follows from Lemma~\ref{lem:geom}(c) that $a$ and $b$ are the unique optimal policies among those in $\cP$ at $p$ and $p'$, respectively. Since outcomes $i$ and $j$ belong to the same consistent set of every policy $a'$ with $r_{a'}=r_a$, $M_{a'}(e_i-e_j)=0$ for every such policy. Thus $q_{a'}(p')=q_{a'}(p)$ whenever $r_{a'}=r_a$. Since policy $a$ is suboptimal at $p'$, the distribution $p'$ belongs to $\mathcal C(p)$. By Lemma~\ref{lem:geom}(b) and the strict positivity of the coordinates of $p$ and $p'$, the expected reward gaps satisfy $\Delta_c(p)>0$ for every policy $c$ with $r_c\neq r_a$ and $\Delta_c(p')>0$ for every policy $c$ with $r_c\neq r_b$. Define
\[
\Delta_{\min}=\min\left\{
\min_{c:\,r_c\neq r_a}\Delta_c(p),
\min_{c:\,r_c\neq r_b}\Delta_c(p')
\right\}>0.
\]

\medskip
\noindent
\emph{Case 1: Distinguishable distributions.}
Suppose there exists a policy $c\in\cA$ satisfying $q_c(p)\neq q_c(p')$. By construction, every such policy satisfies $r_c\neq r_a$. Since both $p$ and $p'$ have strictly positive coordinates, the response distributions $q_c(p)$ and $q_c(p')$ have identical supports for every policy $c\in\cA$. Thus $K_{\max}=\max_{c\in\cA}\mathrm{KL}(q_c(p)\|q_c(p'))$ is finite and strictly positive. Since $\mathrm{KL}(q_c(p)\|q_c(p'))=0$ whenever $r_c=r_a$, Lemma~\ref{lem:gl} implies that every consistent learner satisfies
\[
\liminf_{T\to\infty}
\frac{1}{\log T}
\sum_{c:\,r_c\neq r_a}
\E_p[s_c(T)]
\mathrm{KL}(q_c(p)\|q_c(p'))
\geq 1.
\]
By the definition of $K_{\max}$,
\[
\sum_{c:\,r_c\neq r_a}\E_p[s_c(T)]
\geq\frac{(1-o(1))\log T}{K_{\max}}.
\]
Since $s_c(T+1)$ denotes the number of selections of policy $c$ over the first $T$ decision periods, the expected cumulative regret is given by $\E_p R_T=\sum_{c\in\cA}\Delta_c(p)\E_p[s_c(T+1)]$. Using $s_c(T+1)\geq s_c(T)$ and the definition of $\Delta_{\min}$ gives
\[
\begin{aligned}
\E_p R_T
&\geq\Delta_{\min}
\sum_{c:\,r_c\neq r_a}\E_p[s_c(T)]\\
&\geq
\left(\frac{\Delta_{\min}}{K_{\max}}-o(1)\right)
\log T.
\end{aligned}
\]
Every consistent learner therefore incurs $\Omega(\log T)$ expected cumulative regret at distribution $p$.

\medskip
\noindent
\emph{Case 2: Observationally indistinguishable distributions.}
Suppose $q_c(p)=q_c(p')$ for every policy $c\in\cA$. The following argument is analogous to that used for partial monitoring games that are not globally observable \citep{BartokEtAl2014}. Consider an arbitrary learner with the same fixed collection of initial observations under both distributions. Randomized policy selection is permitted. Since the response distributions coincide under $p$ and $p'$ for every policy, the conditional distribution of each feedback observation given the preceding history and the selected policy is identical under the two distributions. By induction over the decision periods, the joint distribution of the policy sequence $(a_1,\ldots,a_T)$ is identical under $p$ and $p'$. At distribution $p$, every selection of a policy $c$ satisfying $r_c\neq r_a$ incurs regret of at least $\Delta_{\min}$. At distribution $p'$, every selection of a policy $c$ satisfying $r_c\neq r_b$ incurs regret of at least $\Delta_{\min}$. Since $r_a\neq r_b$, every policy is suboptimal under at least one of the two distributions. Thus $\Delta_c(p)+\Delta_c(p')\geq\Delta_{\min}$ for every policy $c\in\cA$. Using the equality of the distributions of the selected policies under $p$ and $p'$ gives
\[
\begin{aligned}
\E_p R_T+\E_{p'}R_T
&=\sum_{t=1}^T\sum_{c\in\cA}
\Pr_p(a_t=c)
\big(\Delta_c(p)+\Delta_c(p')\big)\\
&\geq\Delta_{\min}T.
\end{aligned}
\]
It follows that
\[
\max\{\E_p R_T,\E_{p'}R_T\}
\geq\frac{\Delta_{\min}}{2}T.
\]
Sublinear expected cumulative regret therefore cannot be achieved simultaneously at both distributions.
\end{proof}

\section{Minimum-information feedback design}

A collection of candidate signals indexed by $k\in[\kappa]$ is considered, as in sensor placement problems \citep{KrauseEtAl2008,PerelmanEtAl2016}. Each candidate signal is associated with a cost $c_k>0$ and a deterministic mapping $\sigma_{k,a}:[m]\to\Sigma'_k$. When policy $a$ is selected, the signals associated with the selected candidates are observed in addition to the original feedback of policy $a$. A candidate signal is said to be \emph{always on} if its mapping is independent of the selected policy, i.e., $\sigma_{k,a}=\sigma_k$ for every $a\in\cA$. An information design is represented by a subset $Y\subseteq[\kappa]$ of candidate signals. Under design $Y$, the joint feedback obtained upon selecting policy $a$ when outcome $i$ occurs is given by $\sigma_a^Y(i)=(\sigma_a(i),(\sigma_{k,a}(i))_{k\in Y})$. The original signal matrix $M_a$ is replaced by the signal matrix $M_a^Y$ associated with this joint feedback. The augmented feedback remains deterministic. Since only the feedback structure is modified and the reward vectors remain unchanged, the set $\cP$, the optimality regions and their facets are independent of $Y$.

\begin{theorem}[Information lower bound]
\label{thm:lb}
Suppose the feedback is deterministic. A design $Y$ makes every policy $a\in\cP$ self-determinable if and only if for every $a\in\cP$ and every $\{i,j\}\in R(a)$ there exists a candidate signal $k\in Y$ satisfying $\sigma_{k,a}(i)\neq\sigma_{k,a}(j)$.\\
\\
The following statements hold:
\begin{enumerate}[label=(\alph*),leftmargin=*]

\item The minimum cost of an information design guaranteeing bounded expected cumulative regret at every distribution with a unique optimal policy in $\cP$, for every admissible maximum likelihood selection rule and every collection of initial observations satisfying (C3), is given by
\[
\begin{aligned}
\mathrm{OPT}=\min_{y\in\{0,1\}^{\kappa}}\quad
&\sum_{k=1}^{\kappa}c_ky_k\\
\text{subject to}\quad
&\sum_{k:\,\sigma_{k,a}(i)\neq\sigma_{k,a}(j)}
y_k\geq 1,\\
&\hspace{10mm}\forall a\in\cP,\ 
\forall\{i,j\}\in R(a).
\end{aligned}
\]
Here $y_k=1$ indicates that candidate signal $k$ is included in the design. If there exists a relevant pair for some policy that cannot be separated by any candidate signal, then $\mathrm{OPT}=+\infty$.

\item No information design with cost strictly below $\mathrm{OPT}$ provides the guarantee stated in part~(a).

\item The minimum cost $\mathrm{OPT}$ does not exceed the minimum cost of full outcome identification under every supported policy. The latter is obtained by imposing a separation constraint for every pair of distinct outcomes belonging to a common consistent set of each policy $a\in\cP$. This formulation corresponds to a test-cover problem \citep{MoretShapiro1985,DeBontridderEtAl2003}. The inequality is strict if and only if the minimum cost of separating the relevant pairs is strictly smaller than the minimum cost of separating all pairs that remain indistinguishable under the original feedback.

\end{enumerate}

For always-on signals, the separation constraints depend only on the outcome pairs and not on the selected policies. The number of distinct constraints is therefore at most $\binom{m}{2}$ regardless of the number of policies. When an always-on single-location signal is available for each outcome, the information design problem reduces to a weighted vertex cover of the relevance graph $G_R$ \citep{Karp1972,GareyJohnson1979}.
\end{theorem}

\noindent The general information design problem is formulated as a weighted set-cover problem for which a logarithmic approximation guarantee is obtained by the greedy set-cover algorithm \citep{Chvatal1979}. By Theorem~\ref{thm:complexity}, an approximation ratio of $(1-\epsilon)\ln m$ cannot be attained in polynomial time unless $\mathrm{P}=\mathrm{NP}$. In the single-location case, a polynomial-time $2$-approximation algorithm is available for weighted vertex cover \citep{BarYehudaEven1981}. The corresponding linear programming relaxation admits half-integral optimal solutions \citep{NemhauserTrotter1975}.

\begin{proof}
Under design $Y$, the feedback associated with policy $a$ is given by $\sigma_a^Y$. Each consistent set induced by the augmented feedback is obtained by intersecting an original consistent set of policy $a$ with the level sets of the selected mappings $\sigma_{k,a}$ for $k\in Y$. By Lemma~\ref{lem:equiv}, policy $a$ is self-determinable under design $Y$ if and only if every facet normal $d\in\cD(a)$ is constant on each refined consistent set. Equivalently, no pair of outcomes satisfying $\sigma_a^Y(i)=\sigma_a^Y(j)$ may satisfy $d_i\neq d_j$ for any $d\in\cD(a)$. Since equality of the augmented feedback implies $\sigma_a(i)=\sigma_a(j)$, any such pair belongs to the original relevance set $R(a)$. A pair $\{i,j\}\in R(a)$ remains indistinguishable under design $Y$ if and only if $\sigma_{k,a}(i)=\sigma_{k,a}(j)$ for every $k\in Y$. Thus policy $a$ is self-determinable under design $Y$ if and only if every pair in $R(a)$ is separated by at least one selected candidate signal. Applying this condition to every policy in $\cP$ establishes the stated equivalence.

\medskip
\noindent
\emph{Parts (a) and (b).}
Since the augmented feedback is deterministic, the results established in Section~\ref{sec:main} remain applicable. If every relevant pair is separated under design $Y$, every policy in $\cP$ is self-determinable under the augmented feedback. By Theorem~\ref{thm:char}, the bounded regret guarantee of Theorem~\ref{thm:bounded} holds at every distribution with a unique optimal policy in $\cP$ for every admissible maximum likelihood selection rule and every collection of initial observations satisfying (C3).\\
\\
Suppose instead that some relevant pair remains indistinguishable under design $Y$. At least one policy in $\cP$ is then not self-determinable under the augmented feedback. By Theorems~\ref{thm:char} and~\ref{thm:trap}, there exist an outcome distribution with a unique optimal policy in $\cP$, a maximum likelihood selection rule and a collection of initial observations satisfying (C3) under which linear expected cumulative regret is incurred.\\
\\
The information designs providing the guarantee in part~(a) are therefore precisely those satisfying all separation constraints in the covering problem. Since the cost of a design is given by $\sum_{k=1}^{\kappa}c_ky_k$, the minimum cost is $\mathrm{OPT}$. No design with a smaller cost can satisfy the required guarantee.

\medskip
\noindent
\emph{Part (c).}
Every relevant pair associated with policy $a$ belongs to a common consistent set of that policy. Each constraint of the relevant-pair covering problem is therefore also imposed in the covering problem for full outcome identification. Every design that achieves full outcome identification under each supported policy is feasible for the relevant-pair covering problem. The minimum cost $\mathrm{OPT}$ cannot exceed the minimum cost of full outcome identification. Strict inequality holds precisely when the relevant-pair separation requirements can be satisfied at a strictly smaller cost.

\medskip
\noindent
\emph{Always-on signals.}
For an always-on candidate signal, $\sigma_{k,a}=\sigma_k$ for every $a\in\cA$. The separation constraint associated with a relevant pair $\{i,j\}\in R(a)$ is therefore given by $\sum_{k:\,\sigma_k(i)\neq\sigma_k(j)}y_k\geq 1$ independently of policy $a$. After duplicate constraints are removed, one constraint remains for each pair in $R=\bigcup_{a\in\cP}R(a)$. Since $R$ consists of unordered pairs of distinct outcomes, the number of constraints is at most $\binom{m}{2}$.

\medskip
\noindent
\emph{Single-location signals.}
An always-on single-location signal associated with outcome $\ell$ is defined by $\sigma_\ell(i)=\mathbf{1}\{i=\ell\}$. Such a signal separates a pair $\{i,j\}$ if and only if $\ell\in\{i,j\}$. When one candidate signal is available for each outcome, the separation constraint associated with $\{i,j\}\in R$ becomes $y_i+y_j\geq 1$. Each selected signal corresponds to a selected vertex of $G_R$ and each separation constraint requires at least one endpoint of the corresponding edge to be selected. The minimum-cost information design problem is therefore equivalent to a weighted vertex-cover problem on $G_R$.
\end{proof}

\begin{proposition}[Minimum number of binary signals]
\label{prop:bits}
Suppose each always-on signal can be freely designed as a binary function of the outcome. The minimum number of additional bits per decision period required to make every policy in $\cP$ self-determinable is $\lceil\log_2\chi(G_R)\rceil$, where $\chi(G_R)$ denotes the chromatic number of the relevance graph. If the binary signals are permitted to depend on the selected policy, the minimum number of additional bits per decision period is $\max_{a\in\cP}\lceil\log_2\gamma_a\rceil$, where $\gamma_a$ denotes the largest number of equivalence classes induced by $\approx_a$ within any consistent set of policy $a$.
\end{proposition}

\begin{proof}
\emph{Always-on signals.}
A collection of $b$ binary always-on signals is represented by a mapping $f:[m]\to\{0,1\}^b$. By definition, every relevant pair $\{i,j\}\in R(a)$ is indistinguishable under the original feedback of policy $a$. By Theorem~\ref{thm:lb}, every policy in $\cP$ is self-determinable under the augmented feedback if and only if $f(i)\neq f(j)$ for every $\{i,j\}\in R$. This condition is equivalent to requiring that $f$ defines a proper coloring of $G_R$ using at most $2^b$ colors. Such a coloring exists if and only if $2^b\geq\chi(G_R)$. Conversely, each color in a proper coloring using $\chi(G_R)$ colors can be represented by a distinct binary vector of length $\lceil\log_2\chi(G_R)\rceil$. The minimum number of additional bits is therefore $\lceil\log_2\chi(G_R)\rceil$.

\medskip
\noindent
\emph{Policy-dependent signals.}
When the binary signals are permitted to depend on the selected policy, a separate mapping $f_a:[m]\to\{0,1\}^b$ is associated with each policy $a\in\cP$. The separation condition $f_a(i)\neq f_a(j)$ for every $\{i,j\}\in R(a)$ is imposed separately for each policy. Since outcomes belonging to different consistent sets of policy $a$ cannot form a relevant pair for that policy, each consistent set can be considered independently. Within a consistent set $C$, a pair $\{i,j\}$ belongs to $R(a)$ if and only if outcomes $i$ and $j$ belong to distinct equivalence classes of $\approx_a$ (Proposition~\ref{prop:coarsest}). The graph induced by the relevant pairs within $C$ is therefore a complete multipartite graph whose parts correspond to these equivalence classes. Its chromatic number is equal to the number of parts. The minimum number of distinct binary vectors required for policy $a$ is thus $\gamma_a$, the maximum number of equivalence classes within any of its consistent sets. Hence $2^b\geq\gamma_a$ is necessary and sufficient for self-determinability of policy $a$. Since the mappings can be designed independently across policies, the minimum number of additional bits required to make every policy in $\cP$ self-determinable is $\max_{a\in\cP}\lceil\log_2\gamma_a\rceil$.
\end{proof}

\noindent Each binary always-on signal separates the edges crossing a cut of $G_R$. The result in Proposition~\ref{prop:bits} is therefore equivalent to the statement that the edges of $G_R$ can be covered by $b$ bipartite subgraphs if and only if $b\geq\lceil\log_2\chi(G_R)\rceil$. This graph-theoretic result is known as the biparticity theorem \citep{HararyEtAl1977}. Computing the chromatic number of a general graph is NP-hard \citep{Karp1972,GareyJohnson1979}. For any fixed $\epsilon>0$, approximation within a factor of $m^{1-\epsilon}$ is also NP-hard for general graphs with $m$ vertices \citep{Zuckerman2007}. These complexity results extend to relevance graphs since every graph arises as the relevance graph of some instance, as we show in Proposition~\ref{prop:universal}. For policy-dependent signals, the minimum number of additional bits associated with a given policy $a$ can be computed in polynomial time once $\cD(a)$ and its original feedback partition are explicitly available. The value of $\gamma_a$ is obtained by counting the distinct vectors $(d_i)_{d\in\cD(a)}$ within each consistent set of policy $a$. The maximum of the resulting counts determines the minimum number of binary signals required for that policy.

\begin{proposition}[Universality of relevance graphs]
\label{prop:universal}
Let $G=([n],E)$ be a graph with $n\geq2$ vertices. An instance with $m=n+1$ outcomes, $|E|+1$ policies with distinct rational reward vectors and deterministic feedback can be constructed in time polynomial in $n$ such that $\cP=\cA$ and the relevance graph $G_R$ consists of $G$ together with the isolated vertex $m$. In particular, $\chi(G_R)=\chi(G)$.
\end{proposition}
\begin{proof}
    Let $m=n+1$, so that outcome $m$ is the additional outcome. The policy set is given by $\cA=\{h\}\cup\{a_{ij}:\{i,j\}\in E,\ i<j\}$ with reward vectors
\[
r_h=\tfrac45\mathbf{1},
\qquad
r_{a_{ij}}=2e_i+e_j.
\]
Policy $h$ observes the realized outcome, i.e., $\sigma_h(\ell)=\ell$ for every $\ell\in[m]$. Policy $a_{ij}$ receives feedback $\sigma_{a_{ij}}(i)=\sigma_{a_{ij}}(j)=\star$ and $\sigma_{a_{ij}}(\ell)=\ell$ for $\ell\notin\{i,j\}$. Its only consistent set with more than one element is therefore $\{i,j\}$. Only $r_h$ has a nonzero coordinate at outcome $m$ and distinct edges induce reward vectors with distinct supports. The reward vectors are therefore pairwise distinct. The instance uses rational data and is constructed in time polynomial in $n$.

\emph{Supported policies.}
Fix $\{i,j\}\in E$ with $i<j$ and let $\nu=1/(20n)$. Define $x\in\simplex$ by $x_i=3/10$, $x_j=1/5$, $x_\ell=\nu$ for $\ell\in[n]\setminus\{i,j\}$ and $x_m=1/2-(n-2)\nu$. All coordinates of $x$ are strictly positive and $r_h^\top x=r_{a_{ij}}^\top x=4/5$. For any other edge $\{k,l\}\in E$ with $k<l$, at least one of $x_k$ and $x_l$ equals $\nu$ and both are at most $3/10$. Thus $r_{a_{kl}}^\top x=2x_k+x_l\leq3/5+\nu\leq13/20$. Every policy other than $h$ and $a_{ij}$ therefore has an expected reward at least $3/20$ below that of $h$ and $a_{ij}$ at $x$. 

\noindent Let $d=r_{a_{ij}}-r_h$. Then $d^\top x=0$ and $d^\top(e_i-e_m)=2$. For sufficiently small $\tau>0$, the distributions $p=x+\tau(e_i-e_m)$ and $p'=x-\tau(e_i-e_m)$ have strictly positive coordinates and satisfy $d^\top p>0>d^\top p'$. By continuity, every policy other than $h$ and $a_{ij}$ remains strictly suboptimal at $p$ and $p'$. Policies $a_{ij}$ and $h$ are therefore strictly optimal at $p$ and $p'$, respectively. Strict optimality persists in a neighborhood relative to $\simplex$, so $P_{a_{ij}}$ and $P_h$ have nonempty interior. Since the edge is arbitrary and the reward vectors are pairwise distinct, $\cP=\cA$.

\emph{Neighbors.}
The distribution $x$ satisfies $d^\top x=0$ and $x\geq\nu\mathbf{1}$. By the preceding bound, $(r_{a_{ij}}-r_c)^\top x\geq3/20\geq\nu$ for every $c\in\cP\setminus\{h,a_{ij}\}$. Thus $x$ attains a positive margin $\varepsilon=\nu$ in the linear program that characterizes neighbors in the proof of Theorem~\ref{thm:complexity}(b) with $a=a_{ij}$ and $b=h$. Policies $a_{ij}$ and $h$ are therefore neighbors and $d\in\cD(a_{ij})$.

\emph{Relevant pairs.}
All consistent sets of policy $h$ are singletons, so $R(h)=\emptyset$. The only consistent set of policy $a_{ij}$ with more than one element is $\{i,j\}$. Since $d\in\cD(a_{ij})$ and $d_i-d_j=1$, it follows that $R(a_{ij})=\{\{i,j\}\}$. Since $\cP=\cA$, the relevance set is $R=\bigcup_{a\in\cP}R(a)=E$. Outcome $m$ belongs to no relevant pair, so $G_R=([m],R)$ consists of $G$ together with the isolated vertex $m$. An isolated vertex does not change the chromatic number. This finally gives that $\chi(G_R)=\chi(G)$.
\end{proof}

\begin{figure}[t]
\centering
\begin{tikzpicture}[
  font=\small,
  outc/.style={circle,draw,inner sep=0pt,minimum size=5pt},
  merged/.style={circle,draw,fill=black,inner sep=0pt,minimum size=5pt},
  vtx/.style={circle,draw,inner sep=0pt,minimum size=17pt},
  col1/.style={vtx,fill=white},
  col2/.style={vtx,fill=black!25},
  col3/.style={vtx,fill=black!55}]
  \node[anchor=west] at (0,1.05) {(a) Policies, reward vectors and consistent sets};
  \node[anchor=west] at (0,0.45) {\emph{policy}};
  \node[anchor=east] at (3.1,0.45) {\emph{reward}};
  \foreach \k in {1,...,6} \node at ({2.9+0.7*\k},0.45) {$\k$};
  \foreach \nm/\rw/\lo/\hi [count=\r from 0] in {
      h/{\tfrac45\mathbf{1}}/-1/-1,
      {a_{12}}/{2e_1+e_2}/1/2,
      {a_{23}}/{2e_2+e_3}/2/3,
      {a_{34}}/{2e_3+e_4}/3/4,
      {a_{45}}/{2e_4+e_5}/4/5,
      {a_{15}}/{2e_1+e_5}/1/5} {
    \pgfmathsetmacro{\y}{-0.62*\r}
    \node[anchor=west] at (0,\y) {$\nm$};
    \node[anchor=east] at (3.1,\y) {$\rw$};
    \foreach \k in {1,...,6} {
      \ifnum\k=\lo
        \node[merged] (n\r-\k) at ({2.9+0.7*\k},\y) {};
      \else\ifnum\k=\hi
        \node[merged] (n\r-\k) at ({2.9+0.7*\k},\y) {};
      \else
        \node[outc] (n\r-\k) at ({2.9+0.7*\k},\y) {};
      \fi\fi
    }
    \ifnum\lo>-1
      \draw[thick] (n\r-\lo.south) -- ++(0,-0.14) -| (n\r-\hi.south);
    \fi
  }
  \node[anchor=west] at (8.3,1.05) {(b) Relevance graph $G_R$ and $2$-bit codes};
  \node[col1,label={90:\scriptsize$00$}]  (v1) at ({10.2+1.25*cos(90)},{-1.45+1.25*sin(90)})  {$1$};
  \node[col2,label={162:\scriptsize$01$}] (v2) at ({10.2+1.25*cos(162)},{-1.45+1.25*sin(162)}) {$2$};
  \node[col1,label={234:\scriptsize$00$}] (v3) at ({10.2+1.25*cos(234)},{-1.45+1.25*sin(234)}) {$3$};
  \node[col2,label={306:\scriptsize$01$}] (v4) at ({10.2+1.25*cos(306)},{-1.45+1.25*sin(306)}) {$4$};
  \node[col3,label={18:\scriptsize$10$}]  (v5) at ({10.2+1.25*cos(18)},{-1.45+1.25*sin(18)})   {$5$};
  \draw[thick] (v1) -- (v2) -- (v3) -- (v4) -- (v5) -- (v1);
  \node[col1,label={0:\scriptsize$00$}] at (12.6,-2.9) {$6$};
\end{tikzpicture}
\caption{An example of the construction of Proposition~\ref{prop:universal} for the $5$-cycle $G=C_5$. (a)~Outcome $6=m$ is the additional outcome. The hub policy $h$ observes the realized outcome, and each edge $\{i,j\}$ of $G$ with $i<j$ defines a policy $a_{ij}$ with reward vector $2e_i+e_j$. Each row shows the consistent sets of one policy: the connected filled circles form the only nontrivial consistent set, and all other outcomes are revealed. (b)~The resulting relevance graph is $C_5$ together with the isolated outcome $6$. Since $C_5$ is not bipartite, one always-on bit does not suffice. Since $\chi(C_5)=3$, the codes shown provide a design with $\lceil\log_2 3\rceil=2$ bits (Proposition~\ref{prop:bits}).}
\label{fig:universal}
\end{figure}
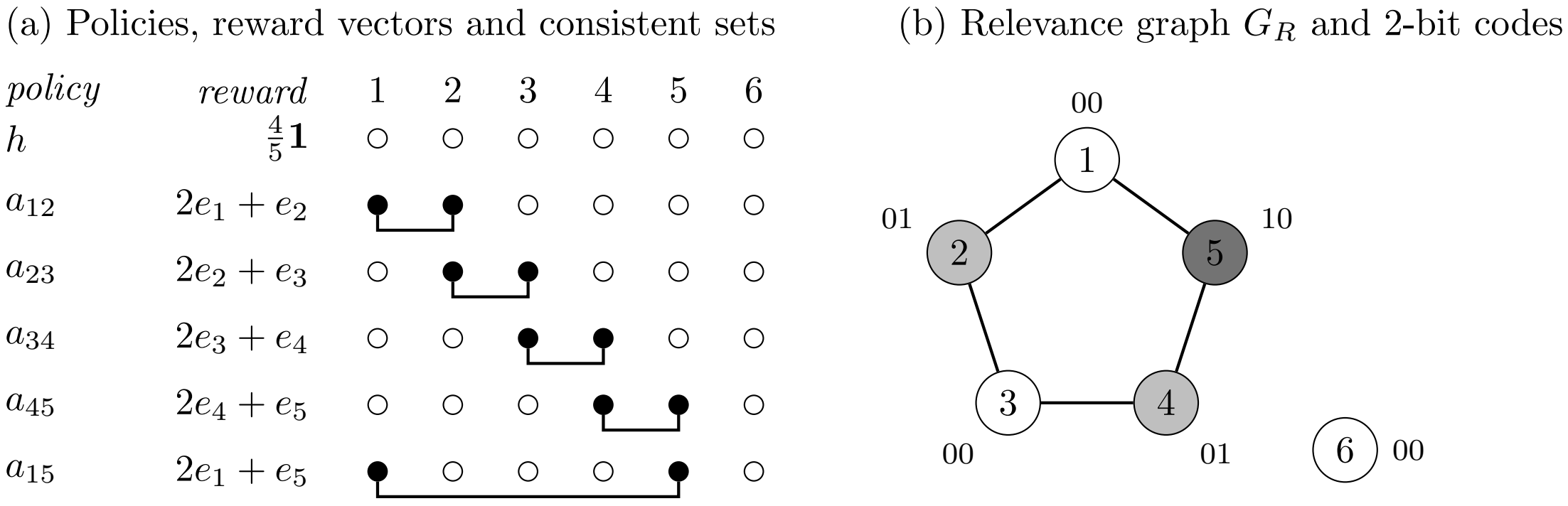

The construction is also illustrated in Figure~\ref{fig:universal}.

\begin{corollary}[Complexity of minimum-bit design]
\label{cor:bits}
Suppose $\cA$ is given explicitly and the always-on binary signals in Proposition~\ref{prop:bits} can be freely designed.
\begin{enumerate}[label=(\alph*),leftmargin=*]
\item Whether a single additional bit suffices to make every policy in $\cP$ self-determinable can be decided in polynomial time.
\item For every fixed integer $b\geq2$, deciding whether $b$ additional bits suffice is $\mathrm{NP}$-complete.
\item For every fixed $\epsilon\in(0,1)$, approximation of $\chi(G_R)$ within a factor of $m^{1-\epsilon}$ is $\mathrm{NP}$-hard.
\end{enumerate}
\end{corollary}

\begin{proof}
    By Theorem~\ref{thm:complexity}(b), the relevance set $R$ and hence the relevance graph $G_R$ can be computed in polynomial time when $\cA$ is given explicitly. By Proposition~\ref{prop:bits}, $b$ additional bits suffice if and only if $\chi(G_R)\leq2^b$.

\noindent (a) A single bit suffices if and only if $\chi(G_R)\leq2$, i.e., if and only if $G_R$ is bipartite. Bipartiteness can be verified by breadth-first search in time linear in the size of $G_R$.

\noindent (b) We first state the decision version of the minimum-bit design problem. For fixed $b\geq 2$, does there exist a mapping $f:[m]\to\{0,1\}^b$ such that $f(i)\neq f(j)$ for every $\{i,j\}\in R$? By Proposition~\ref{prop:bits}, the answer is affirmative if and only if $b$ additional bits suffice.

First of all, we verify that the problem is in NP. Given a mapping $f:[m]\to\{0,1\}^b$, we can compute $R$ and verify that $f(i)\neq f(j)$ for every $\{i,j\}\in R$ in polynomial time.

Now, let $k=2^b\geq4$ and consider an instance $\langle G,k\rangle$ of Graph $k$-Coloring, where $G=([n],E)$. Given a graph $G$, does there exist a mapping $g:[n]\to[k]$ such that $g(i)\neq g(j)$ for every $\{i,j\}\in E$? Such a mapping is referred to as a $k$-coloring of $G$. This problem is NP-complete for every fixed $k\geq3$ \citep{Karp1972,GareyJohnson1979}. If $E=\emptyset$, we apply the construction to a graph with a single edge instead, which is also $k$-colorable. Otherwise, we construct an instance $\langle\cA,b\rangle$ of the minimum-bit design problem as in the proof of Proposition~\ref{prop:universal}. This instance has $m=n+1$ outcomes, $|E|+1$ policies and relevance set $R=E$, and it is constructed in time polynomial in $n$. Furthermore, let $\phi:[k]\to\{0,1\}^b$ be a bijection.

First, let $g$ be a $k$-coloring of $G$. Then, consider the mapping $f$ defined by $f(\ell)=\phi(g(\ell))$ for $\ell\in[n]$ and $f(m)=\phi(1)$. Since $\phi$ is injective and $R=E$, it is straightforward to see that $f(i)\neq f(j)$ for every $\{i,j\}\in R$. Hence $b$ additional bits suffice.

Now, assume that there exists no $k$-coloring of $G$. For a contradiction, we assume that there exists a mapping $f:[m]\to\{0,1\}^b$ such that $f(i)\neq f(j)$ for every $\{i,j\}\in R$. Then, $g(\ell)=\phi^{-1}(f(\ell))$ for $\ell\in[n]$ defines a mapping $g:[n]\to[k]$. Since $R=E$, $g(i)\neq g(j)$ for every $\{i,j\}\in E$, and $g$ is a $k$-coloring of $G$. This contradiction finishes the proof of part (b).

\medskip
\noindent
(c) For every fixed $\epsilon'>0$, approximating the chromatic number of a graph with $n$ vertices within a factor of $n^{1-\epsilon'}$ is NP-hard \citep{Zuckerman2007}. Given $\epsilon\in(0,1)$, we set $\epsilon'=\epsilon/2$. Now, consider a graph $G=([n],E)$ with at least one edge. We construct the instance of Proposition~\ref{prop:universal}, which has $m=n+1$ outcomes and satisfies $\chi(G_R)=\chi(G)$. Since
\[
m^{1-\epsilon}=(n+1)^{1-\epsilon}\leq n^{1-\epsilon/2}
\]
for all sufficiently large $n$, an approximation of $\chi(G_R)$ within a factor of $m^{1-\epsilon}$ provides an approximation of $\chi(G)$ within a factor of $n^{1-\epsilon'}$. Graphs without edges have chromatic number one, and graphs with a bounded number of vertices can be colored optimally in constant time. This finishes the proof.
\end{proof}

The hardness arises from the interaction between the relevance requirements of different policies, which must be satisfied by a common always-on signal. Under policy-dependent signals, these requirements decouple across policies and the minimum number of bits is computed in polynomial time once $\cP$ and the facet normals are available (Proposition~\ref{prop:bits}).

\begin{theorem}[Complexity]
\label{thm:complexity}
\begin{enumerate}[label=(\alph*),leftmargin=*]

\item Computing $\mathrm{OPT}$ is NP-hard. For every fixed $\epsilon\in(0,1)$, approximation of $\mathrm{OPT}$ within a factor of $(1-\epsilon)\ln m$ is NP-hard. These hardness results hold even when only two policies are available, all candidate signals are always on and the relevant pairs are given explicitly.

\item When $\cA$ is given explicitly, the set $\cP$, the neighbor relations and the relevance set $R$ can be computed by solving a number of linear programs that is polynomial in $|\cA|$ and $m$. For problems like sensor-activation, these quantities can be computed in polynomial time when the activation budget $K$ is fixed.

\end{enumerate}
\end{theorem}

\noindent The proof is provided in Appendix~\ref{app:D}.

\begin{remark}[Implicit action spaces]
\label{rem:implicit}
When the policy space $\cA$ is represented implicitly, its cardinality may be exponential in the size of the problem representation. Such a setting arises in sensor activation when the activation budget $K$ is part of the input. The computational complexity of determining whether a given pair is relevant and whether every policy in $\cP$ is self-determinable remains open for implicitly represented policy spaces. Related computational difficulties have been established for information sufficiency in linear programming \citep{ye2026learning}. Moreover, when the policy space has a combinatorial structure, evaluating $\max_{a\in\cA}r_a^\top p$ may itself require the solution of a combinatorial optimization problem \citep{ModaresiEtAl2020}. The algorithm developed in Section~\ref{sec:algo} avoids explicit enumeration of $\cA$ by using an optimization oracle for the underlying decision problem.
\end{remark}

\section{Exact cutting-plane algorithm}
\label{sec:algo}

An exact constraint-generation algorithm is developed for the minimum-cost information design problem. The algorithm follows the decomposition framework of \citet{Benders1962} and its logic-based extension \citep{HookerOttosson2003}. A restricted master problem and a separation problem are solved iteratively without prior enumeration of supported policies, facet normals or relevant pairs. In the mixed-integer formulation of \citet{bennouna2025data}, decision-relevant directions are recovered through individual optimal vertices. In the cutting-plane method of \citet{ye2026learning}, the facets of an optimality cone are examined over the set of consistent cost vectors. In the formulation developed here, relevant pairs that remain indistinguishable under a given information design are identified directly. The identified pairs are used to generate separation constraints for the restricted master problem. The two components of the algorithm are described below.

\begin{itemize}[leftmargin=*]

\item \textbf{Restricted master problem:}
The covering problem established in Theorem~\ref{thm:lb} is solved over the separation constraints generated in the preceding iterations. An optimal information design $Y$ satisfying these constraints is obtained.

\item \textbf{Separation problem:}
For a given design $Y$, a mixed-integer linear program is formulated to determine whether any relevant pair remains indistinguishable. A policy $S$, a pair of distinct outcomes $(u,v)$, an outcome distribution $\hat p$ and a scalar $t>0$ are selected jointly. A second outcome distribution is defined as $p=\hat p+t(e_u-e_v)$.\\
\\
A common margin $\varepsilon$ is maximized subject to the following requirements: outcomes $u$ and $v$ belong to the same consistent set of policy $S$ and remain indistinguishable under design $Y$; the expected reward of policy $S$ at $\hat p$ exceeds that of every competing policy in a restricted pool $Q$ by at least $\varepsilon$; and the expected reward of some competing policy $W$ at $p$ exceeds that of policy $S$ by at least $\varepsilon$. Both $\hat p$ and $p$ are required to belong to $\simplex$. Competing policies with reward vectors identical to $r_S$ are excluded from the strict optimality comparisons.\\
\\
Products involving binary variables and outcome probabilities are represented through exact linearization \citep{McCormick1976,Glover1975}. Constraints associated with competing policies are generated as required, following row-generation methods used in cutting-plane and branch-and-cut algorithms \citep{Kelley1960,PadbergRinaldi1991} and cutting-set methods based on pessimizing oracles \citep{MutapcicBoyd2009}.\\
\\
For a candidate solution of the separation problem, an optimization oracle is called at $\hat p$ to identify a policy with the largest expected reward among policies whose reward vectors differ from $r_S$. Optimization oracles of this form are commonly used in combinatorial bandits and partial monitoring \citep{ChenEtAl2013}. If the required margin is violated by the policy returned by the oracle, the corresponding policy is added to $Q$ and the separation problem is solved again.

\end{itemize}

\paragraph{The separation problem.}
Let $\bar\varepsilon>0$ denote a fixed upper bound on the separation margin. For a given design $Y$ and a pool of competing policies $Q\subseteq\cA$, the separation problem $\mathrm{SEP}(Y,Q)$ is formulated as
\begin{align*}
\varepsilon^*(Y,Q)=\max\quad
&\varepsilon\\
\text{s.t.}\quad
&S,W\in\cA,\quad u,v\in[m],\quad u\neq v,\\
&\hat p\in\simplex,\quad t\geq0,\quad
\varepsilon\in[0,\bar\varepsilon],\\
&\sigma_S(u)=\sigma_S(v),\quad
\sigma_{k,S}(u)=\sigma_{k,S}(v)
\quad\forall k\in Y,
&&\text{(S1)}\\
&p:=\hat p+t(e_u-e_v)\in\simplex,
&&\text{(S2)}\\
&(r_S-r_c)^\top\hat p\geq\varepsilon
\quad\forall c\in Q\text{ with }r_c\neq r_S,
&&\text{(S3)}\\
&(r_W-r_S)^\top p\geq\varepsilon.
&&\text{(S4)}
\end{align*}
The optimal value is defined as $\varepsilon^*(Y,Q)=0$ if the separation problem is infeasible. For fixed $(S,W,u,v)$, the problem reduces to a linear program in $(\hat p,t,\varepsilon)$. Since $0\leq t\leq\hat p_v\leq1$ by (S2), the feasible region is compact whenever it is nonempty. The number of possible combinations of $(S,W,u,v)$ is finite, so the maximum is attained whenever the separation problem is feasible.

\paragraph{Mixed-integer representation.}
Suppose the policy space is represented as $\cA=\{x\in\{0,1\}^n:Bx\leq\beta\}$ and the reward vector associated with policy $x$ is given by $r_x=\Gamma x+\gamma$. Distinct feasible binary vectors are assumed to have distinct reward vectors. Suppose condition (S1) can be represented through linear constraints involving the policy variables $x$, binary outcome selectors $z^u,z^v\in\{0,1\}^m$ and auxiliary binary variables. The selection of two distinct outcomes is imposed through $\mathbf{1}^\top z^u=\mathbf{1}^\top z^v=1$ and $z^u+z^v\leq\mathbf{1}$. The expected reward of policy $x$ at distribution $\hat p$ is expressed as $r_x^\top\hat p=\sum_{i,l}\Gamma_{il}x_l\hat p_i+\gamma^\top\hat p$. The distribution in (S2) is represented as $p=\hat p+\omega^u-\omega^v$, where $\omega_i^u=tz_i^u$ and $\omega_i^v=tz_i^v$ for every $i\in[m]$. The expected reward expressions in (S3) and (S4) and the representation of $p$ involve only products of binary variables and continuous variables belonging to $[0,1]$. For each competing policy $c=x^c\in Q$, the corresponding inequality in (S3) is imposed as
\[
(r_{x^S}-r_c)^\top\hat p
\geq\varepsilon-M(1-h_c),
\]
where $M\geq\bar\varepsilon$ and $h_c$ is a binary variable that equals one if and only if $x^S\neq x^c$. This condition is imposed through
\[
\begin{aligned}
h_c&\geq1-x_l^S
&&\forall l\text{ with }x_l^c=1,\\
h_c&\geq x_l^S
&&\forall l\text{ with }x_l^c=0,\\
h_c&\leq
\sum_{l:\,x_l^c=1}(1-x_l^S)
+\sum_{l:\,x_l^c=0}x_l^S.
\end{aligned}
\]
When $h_c=1$, the required margin constraint is imposed. When $h_c=0$, the reward difference is zero and the constraint reduces to $0\geq\varepsilon-M$, which is satisfied for every $\varepsilon\in[0,\bar\varepsilon]$. Thus $M=\bar\varepsilon$ is sufficient.

\begin{lemma}[McCormick exactness; \citealp{McCormick1976}]
\label{lem:mccormick}
For $x\in\{0,1\}$ and $y\in[0,1]$, the inequalities $\pi\geq0$, $\pi\geq y-(1-x)$, $\pi\leq y$ and $\pi\leq x$ are satisfied if and only if $\pi=xy$.
\end{lemma}

\begin{proof}
When $x=0$, the inequalities reduce to $0\leq\pi\leq0$. When $x=1$, the inequalities reduce to $y\leq\pi\leq y$. Thus $\pi=xy$ in both cases. Conversely, all four inequalities are satisfied by $\pi=xy$ for either value of $x$.
\end{proof}

\noindent By Lemma~\ref{lem:mccormick}, each bilinear product in the separation problem can be represented exactly through linear inequalities. The feasible region of the resulting mixed-integer linear program projected onto $(S,W,u,v,\hat p,t,\varepsilon)$ coincides with the feasible region of $\mathrm{SEP}(Y,Q)$. For the sensor-activation problem, let $Z_l$ denote the detection zone associated with sensor $l$. Outcomes $u$ and $v$ are distinguished by an active sensor $l$ if and only if exactly one of the outcomes belongs to $Z_l$, i.e., $\sum_{i\in Z_l}(z_i^u+z_i^v)=1$. Indistinguishability under the original feedback is therefore imposed through
\[
-2(1-x_l)
\leq
\sum_{i\in Z_l}(z_i^u+z_i^v)-2g_l
\leq
2(1-x_l),
\]
for every sensor location $l$, where $g_l\in\{0,1\}$. When sensor $l$ is active, both selected outcomes are required to belong to its detection zone or both are required to lie outside it. No restriction is imposed when the sensor is inactive. Analogous constraints are imposed for the additional signals selected under design $Y$ when these signals are represented by binary detection zones.

\paragraph{Algorithm.}
The restricted master problem and the separation problem are solved iteratively as follows.

\begin{enumerate}[label=\arabic*.,leftmargin=*]

\item \emph{Initialization.}
Set $\mathcal R_{\rm cert}=\emptyset$ and $Q=\emptyset$.

\item \emph{Restricted master problem.}
Solve the covering problem of Theorem~\ref{thm:lb} restricted to the constraints indexed by $\mathcal R_{\rm cert}$. If the restricted master problem is infeasible, terminate with $\mathrm{OPT}=+\infty$. Otherwise, let $Y$ denote an optimal design obtained from the restricted master problem.

\item \emph{Competitor generation.}
Solve $\mathrm{SEP}(Y,Q)$. If the problem is infeasible or its optimal value is zero, terminate and return $Y$. Otherwise, let $(S,W,u,v,\hat p,t,\varepsilon)$ denote an optimal solution with $\varepsilon>0$. Call the optimization oracle at $\hat p$ to obtain
\[
c\in\arg\max_{\substack{c'\in\cA\\r_{c'}\neq r_S}}
r_{c'}^\top\hat p.
\]
If $(r_S-r_c)^\top\hat p<\varepsilon$, add policy $c$ to $Q$ and repeat Step~3. Otherwise, proceed to Step~4.

\item \emph{Covering constraint generation.}
Add the constraint associated with $(S,\{u,v\})$ to $\mathcal R_{\rm cert}$ and return to Step~2.

\end{enumerate}

\begin{theorem}[Correctness of joint separation]
\label{thm:js}
Suppose distinct policies in $\cA$ have distinct reward vectors. The following statements hold:
\begin{enumerate}[label=(\alph*),leftmargin=*]

\item For a given information design $Y$, the full separation problem $\mathrm{SEP}(Y,\cA)$ has a strictly positive optimal value if and only if some relevant pair remains indistinguishable under $Y$. Every feasible solution of the full separation problem with $\varepsilon>0$ identifies such a pair.

\item The inner competitor-generation loop terminates after finitely many iterations with the optimal value of the full separation problem.

\item The outer constraint-generation loop terminates after at most $N_R+1$ restricted master problem solves, where $N_R$ denotes the number of distinct covering constraints in Theorem~\ref{thm:lb} after identical constraints have been identified. For always-on signals, $N_R\leq|R|\leq\binom{m}{2}$. Upon termination, either a minimum-cost information design is returned or infeasibility of the full covering problem is certified with $\mathrm{OPT}=+\infty$.

\end{enumerate}
\end{theorem}

\noindent The proof is provided in Appendix~\ref{app:D}. The correctness and termination guarantees are established under exact arithmetic and exact optimization of the restricted master and separation problems. In a numerical implementation, a positive tolerance may be introduced in place of the termination test $\varepsilon=0$. However, relevant pairs associated with sufficiently small positive separation margins may remain undetected under this modification. Exact certification therefore requires verification of the termination condition. The master problem is NP-hard by Theorem~\ref{thm:complexity} and is solved through integer programming. The bound of $N_R+1$ applies to the number of restricted master problem solves rather than the computational time required to obtain a minimum-cost design.

\begin{remark}[Block expansion]
Suppose a certificate $(S,W,u,v,\hat p,t,\varepsilon)$ with $\varepsilon>0$ satisfying the full separation problem has been obtained. Additional relevant pairs may be identified by examining the boundary of $P_S$ along the segment joining $\hat p$ and $p=\hat p+t(e_u-e_v)$.\\
\\
Let $z=\hat p+\theta^*(p-\hat p)$ denote the last point on this segment belonging to $P_S$, where $\theta^*$ is obtained from the linear program
\[
\begin{aligned}
\theta^*=\max_{\theta\in[0,1]}\quad
&\theta\\
\text{subject to}\quad
&(r_S-r_c)^\top
\big(\hat p+\theta(p-\hat p)\big)\geq0,\\
&\hspace{30mm}\forall c\in\cA.
\end{aligned}
\]
The constraints of this linear program can be generated as required using the optimization oracle. Since policy $S$ is strictly optimal at $\hat p$ and policy $W$ has a strictly larger expected reward at $p$, the exit point satisfies $0<\theta^*<1$. At least one competing policy $W'$ satisfies $(r_S-r_{W'})^\top z=0$. Suppose $z$ has strictly positive coordinates and every policy other than $S$ and $W'$ has a strictly smaller expected reward at $z$. The latter condition can be verified by calling the optimization oracle at $z$ with policies $S$ and $W'$ excluded. Under these conditions, $d=r_S-r_{W'}$ belongs to $\cD(S)$. Every pair of distinct outcomes belonging to a common consistent set of policy $S$ and satisfying $d_i\neq d_j$ is therefore relevant for policy $S$. The corresponding covering constraints can be added simultaneously to $\mathcal R_{\rm cert}$.\\
\\
The generation of multiple valid constraints within a single iteration is a standard acceleration technique in decomposition and constraint-generation methods \citep{MagnantiWong1981,BirgeLouveaux1988}. The examination of the segment joining $\hat p$ and $p$ is also related to the in-out separation procedure of \citet{BenAmeurNeto2007}.

\medskip
\noindent
\emph{Justification.}
Under the stated conditions, only policies $S$ and $W'$ are optimal at $z$. Since $\cA$ is finite and every remaining policy has a strictly smaller expected reward at $z$, there exists a neighborhood of $z$ in $\simplex$ throughout which no policy other than $S$ or $W'$ can be optimal. Within this neighborhood, the optimality regions of $S$ and $W'$ are separated by the hyperplane $\{v:(r_S-r_{W'})^\top v=0\}$. This hyperplane is proper within the affine hull of $\simplex$. Otherwise, $r_S-r_{W'}\in\operatorname{span}(\mathbf{1})$ and the equality of expected rewards at $z$ would imply $r_S=r_{W'}$, contradicting the assumption of distinct reward vectors. Since $z$ has strictly positive coordinates, both sides of the hyperplane intersect $\simplex$ within the specified neighborhood. Both policies therefore belong to $\cP$. The intersection $P_S\cap P_{W'}$ has dimension $m-2$ and is a face of $P_S$ containing $z$. This intersection is a facet of $P_S$ that meets the relative interior of $\simplex$. Thus policy $W'$ is a neighbor of policy $S$ and $d=r_S-r_{W'}\in\cD(S)$. Every pair $\{i,j\}$ belonging to a common consistent set of policy $S$ and satisfying $d_i\neq d_j$ belongs to $R_d(S)\subseteq R(S)$ by definition. All covering constraints generated from this facet normal are therefore valid constraints of the full covering problem. Without verification of the stated conditions, the reward difference $r_S-r_{W'}$ need not correspond to a facet normal of $P_S$. The resulting constraints may require separation of pairs that are not relevant. Although the bounded regret guarantee is preserved for any feasible design obtained under these additional constraints, minimum cost is no longer guaranteed. The augmented covering problem may also become infeasible even when the original covering problem is feasible.
\end{remark}

\section{Scope and extensions}\label{sec:scope}

\paragraph{Scope.} The regret characterization (Theorem~\ref{thm:char}) is established for deterministic feedback. Lemma~\ref{lem:equiv} holds for general signal matrices. The covering form of the design and joint separation require deterministic feedback with finitely many outcomes; observations themselves may be real-valued.

\paragraph{Extensions under study:} Scalability of the separation problem using equivalent network formulations and illustrative computational studies are being considered as an immediate extension. Others include:
\begin{itemize}[leftmargin=*]
\item \emph{Partial design:} a fixed information budget below $\mathrm{OPT}$, greedy with exploration targeted at uncovered pairs, and the resulting regret curve from linear to logarithmic to bounded \citep[cf.\ the regret classes of][]{BartokEtAl2014}.
\item \emph{Prior information:} requiring the guarantee only on a polytope of plausible distributions, which removes pairs and lowers the cost, as uncertainty sets do in \citet{bennouna2025data}.
\item \emph{Estimators:} extending Theorems~\ref{thm:bounded}--\ref{thm:exp} to estimators that are separable across policies and fit each policy's data as well as the truth (e.g.\ weighted least squares).
\item \emph{Noise:} independent sensor noise with invertible confusion matrices \citep{NatarajanEtAl2013} appears not to change the row spaces, hence not the design; location-dependent noise leads to a rank-constrained design problem.
\item \emph{Mobility:} with $N_S$ static signals identifying the distribution, the fixed signals needed alongside $K$ movable sensors satisfy $N_D\le N_S$; whether $K+N_D<N_S$ depends on the instance.
\item \emph{Natural estimators:} showing that greedy with EM \citep{DempsterEtAl1977,Turnbull1976} from a neutral start can also be trapped without self-determinability.
\end{itemize}

\section*{Acknowledgments}
The authors used large language models (e.g. Claude, ChatGPT) to assist with drafting prose, improving the exposition and structuring of the mathematical proofs. All mathematical derivations, theorems, and claims were independently verified and validated by the authors who take full responsibility for the content of this paper.

\IfFileExists{references.bib}{%
\bibliographystyle{plainnat}
\bibliography{references}

@article{LaiRobbins1985,
  author  = {Lai, Tze Leung and Robbins, Herbert},
  title   = {Asymptotically efficient adaptive allocation rules},
  journal = {Advances in Applied Mathematics},
  volume  = {6},
  number  = {1},
  pages   = {4--22},
  year    = {1985}
}

@article{GravesLai1997,
  author  = {Graves, Todd L. and Lai, Tze Leung},
  title   = {Asymptotically efficient adaptive choice of control laws in controlled {M}arkov chains},
  journal = {SIAM Journal on Control and Optimization},
  volume  = {35},
  number  = {3},
  pages   = {715--743},
  year    = {1997}
}

@inproceedings{BartokEtAl2011,
  author    = {Bart{\'o}k, G{\'a}bor and P{\'a}l, D{\'a}vid and Szepesv{\'a}ri, Csaba},
  title     = {Minimax regret of finite partial-monitoring games in stochastic environments},
  booktitle = {Proceedings of the 24th Annual Conference on Learning Theory (COLT)},
  year      = {2011}
}

@article{BartokEtAl2014,
  author  = {Bart{\'o}k, G{\'a}bor and Foster, Dean P. and P{\'a}l, D{\'a}vid and Rakhlin, Alexander and Szepesv{\'a}ri, Csaba},
  title   = {Partial monitoring---classification, regret bounds, and algorithms},
  journal = {Mathematics of Operations Research},
  volume  = {39},
  number  = {4},
  pages   = {967--997},
  year    = {2014}
}

@inproceedings{KomiyamaEtAl2015,
  author    = {Komiyama, Junpei and Honda, Junya and Nakagawa, Hiroshi},
  title     = {Regret lower bound and optimal algorithm in finite stochastic partial monitoring},
  booktitle = {Advances in Neural Information Processing Systems 28 (NeurIPS)},
  year      = {2015},
  note      = {arXiv:1509.09011}
}

@book{LattimoreSzepesvari2020,
  author    = {Lattimore, Tor and Szepesv{\'a}ri, Csaba},
  title     = {Bandit Algorithms},
  publisher = {Cambridge University Press},
  year      = {2020}
}

@article{EasleyKiefer1988,
  author  = {Easley, David and Kiefer, Nicholas M.},
  title   = {Controlling a stochastic process with unknown parameters},
  journal = {Econometrica},
  volume  = {56},
  number  = {5},
  pages   = {1045--1064},
  year    = {1988}
}

@article{FudenbergLevine1993,
  author  = {Fudenberg, Drew and Levine, David K.},
  title   = {Self-confirming equilibrium},
  journal = {Econometrica},
  volume  = {61},
  number  = {3},
  pages   = {523--545},
  year    = {1993}
}

@inproceedings{SlivkinsEtAl2025,
  author    = {Slivkins, Aleksandrs and Xu, Yunzong and Zuo, Shiliang},
  title     = {Greedy algorithms for structured bandits: A sharp characterization of asymptotic success / failure},
  booktitle = {Advances in Neural Information Processing Systems 38 (NeurIPS)},
  year      = {2025},
  note      = {arXiv:2503.04010}
}

@article{ModaresiEtAl2020,
  author  = {Modaresi, Sajad and Saur{\'e}, Denis and Vielma, Juan Pablo},
  title   = {Learning in combinatorial optimization: What and how to explore},
  journal = {Operations Research},
  volume  = {68},
  number  = {5},
  pages   = {1585--1604},
  year    = {2020}
}

@article{BorreroSaure2025,
  author  = {Borrero, Juan S. and Saur{\'e}, Denis},
  title   = {Maximum likelihood probability measures over sets: Existence, computation, and convergence},
  journal = {European Journal of Operational Research},
  volume  = {327},
  number  = {3},
  pages   = {922--936},
  year    = {2025},
  doi     = {10.1016/j.ejor.2025.07.054}
}

@unpublished{BorreroSaureVidalRomero2026,
  author = {Borrero, Juan S. and Saur{\'e}, Denis and Vidal-Romero, I.},
  title  = {Stochastic shortest path interdiction with path-only feedback},
  note   = {Working paper, SSRN 7349441.},
  year   = {2026}
}

@inproceedings{LinEtAl2014,
  author    = {Lin, Tian and Abrahao, Bruno and Kleinberg, Robert and Lui, John C. S. and Chen, Wei},
  title     = {Combinatorial partial monitoring game with linear feedback and its applications},
  booktitle = {Proceedings of the 31st International Conference on Machine Learning (ICML)},
  year      = {2014}
}

@inproceedings{ChaudhuriTewari2016,
  author    = {Chaudhuri, Sougata and Tewari, Ambuj},
  title     = {Phased exploration with greedy exploitation in stochastic combinatorial partial monitoring games},
  booktitle = {Advances in Neural Information Processing Systems 29 (NeurIPS)},
  year      = {2016}
}

@article{BastaniEtAl2021,
  author  = {Bastani, Hamsa and Bayati, Mohsen and Khosravi, Khashayar},
  title   = {Mostly exploration-free algorithms for contextual bandits},
  journal = {Management Science},
  volume  = {67},
  number  = {3},
  pages   = {1329--1349},
  year    = {2021}
}

@article{MersereauEtAl2009,
  author  = {Mersereau, Adam J. and Rusmevichientong, Paat and Tsitsiklis, John N.},
  title   = {A structured multiarmed bandit problem and the greedy policy},
  journal = {IEEE Transactions on Automatic Control},
  volume  = {54},
  number  = {12},
  pages   = {2787--2802},
  year    = {2009}
}

@inproceedings{LattimoreMunos2014,
  author    = {Lattimore, Tor and Munos, R{\'e}mi},
  title     = {Bounded regret for finite-armed structured bandits},
  booktitle = {Advances in Neural Information Processing Systems 27 (NeurIPS)},
  year      = {2014}
}

@inproceedings{CombesEtAl2017,
  author    = {Combes, Richard and Magureanu, Stefan and Prouti{\`e}re, Alexandre},
  title     = {Minimal exploration in structured stochastic bandits},
  booktitle = {Advances in Neural Information Processing Systems 30 (NeurIPS)},
  year      = {2017}
}

@article{CivitavecchiaPapini2025,
  author  = {Civitavecchia, Luca and Papini, Matteo},
  title   = {Exploration-free reinforcement learning with linear function approximation},
  journal = {Reinforcement Learning Journal},
  volume  = {6},
  year    = {2025},
  note    = {}
}

@article{SaravananSalla2026,
  author  = {Saravanan, Manoj and Salla, Rohit Kumar},
  title   = {When can pure exploitation succeed in linear {RL}? {D}ecoys and self-identifiability for greedy {LSVI}},
  journal = {Reinforcement Learning Journal},
  volume  = {7},
  year    = {2026}
}

@inproceedings{SaritacTekin2017,
  author    = {Sar{\i}ta{\c{c}}, A. {\"O}mer and Tekin, Cem},
  title     = {Combinatorial multi-armed bandit problem with probabilistically triggered arms: A case with bounded regret},
  booktitle = {IEEE Global Conference on Signal and Information Processing (GlobalSIP)},
  year      = {2017},
  note      = {}
}

@article{KarpovskyEtAl1998,
  author  = {Karpovsky, Mark G. and Chakrabarty, Krishnendu and Levitin, Lev B.},
  title   = {On a new class of codes for identifying vertices in graphs},
  journal = {IEEE Transactions on Information Theory},
  volume  = {44},
  number  = {2},
  pages   = {599--611},
  year    = {1998}
}

@book{GareyJohnson1979,
  author    = {Garey, Michael R. and Johnson, David S.},
  title     = {Computers and Intractability: A Guide to the Theory of {NP}-Completeness},
  publisher = {W. H. Freeman},
  year      = {1979}
}

@book{Ziegler1995,
  author    = {Ziegler, G{\"u}nter M.},
  title     = {Lectures on Polytopes},
  publisher = {Springer},
  year      = {1995}
}

@article{Hoeffding1963,
  author  = {Hoeffding, Wassily},
  title   = {Probability inequalities for sums of bounded random variables},
  journal = {Journal of the American Statistical Association},
  volume  = {58},
  number  = {301},
  pages   = {13--30},
  year    = {1963}
}

@book{Tsybakov2009,
  author    = {Tsybakov, Alexandre B.},
  title     = {Introduction to Nonparametric Estimation},
  publisher = {Springer},
  year      = {2009}
}

@book{CoverThomas2006,
  author    = {Cover, Thomas M. and Thomas, Joy A.},
  title     = {Elements of Information Theory},
  edition   = {2nd},
  publisher = {Wiley},
  year      = {2006}
}

@article{Feige1998,
  author  = {Feige, Uriel},
  title   = {A threshold of $\ln n$ for approximating set cover},
  journal = {Journal of the ACM},
  volume  = {45},
  number  = {4},
  pages   = {634--652},
  year    = {1998}
}

@article{McCormick1976,
  author  = {McCormick, Garth P.},
  title   = {Computability of global solutions to factorable nonconvex programs: Part {I}---Convex underestimating problems},
  journal = {Mathematical Programming},
  volume  = {10},
  number  = {1},
  pages   = {147--175},
  year    = {1976}
}

@article{Benders1962,
  author  = {Benders, Jacques F.},
  title   = {Partitioning procedures for solving mixed-variables programming problems},
  journal = {Numerische Mathematik},
  volume  = {4},
  number  = {1},
  pages   = {238--252},
  year    = {1962}
}

@inproceedings{bennouna2025data,
  author    = {Bennouna, Omar and Bennouna, Amine and Amin, Saurabh and Ozdaglar, Asuman},
  title     = {What Data Enables Optimal Decisions? {A}n Exact Characterization for Linear Optimization},
  booktitle = {Advances in Neural Information Processing Systems 38 (NeurIPS)},
  year      = {2025},
  note      = {arXiv:2505.21692}
}

@misc{ye2026learning,
  author = {Ye, Yuhan and Amin, Saurabh and Ozdaglar, Asuman},
  title  = {Learning Decision-Sufficient Representations for Linear Optimization},
  year   = {2026},
  note   = {arXiv:2603.18551}
}

@inproceedings{golovin2010near,
  author    = {Golovin, Daniel and Krause, Andreas and Ray, Debajyoti},
  title     = {Near-Optimal {B}ayesian Active Learning with Noisy Observations},
  booktitle = {Advances in Neural Information Processing Systems 23 (NeurIPS)},
  year      = {2010},
  note      = {arXiv:1010.3091}
}

@inproceedings{javdani2014near,
  author    = {Javdani, Shervin and Chen, Yuxin and Karbasi, Amin and Krause, Andreas
               and Bagnell, J. Andrew and Srinivasa, Siddhartha},
  title     = {Near Optimal {B}ayesian Active Learning for Decision Making},
  booktitle = {Proceedings of the Seventeenth International Conference on
               Artificial Intelligence and Statistics (AISTATS)},
  series    = {Proceedings of Machine Learning Research},
  volume    = {33},
  pages     = {430--438},
  year      = {2014}
}

@book{davey2002introduction,
  author    = {Davey, Brian A. and Priestley, Hilary A.},
  title     = {Introduction to Lattices and Order},
  edition   = {2},
  publisher = {Cambridge University Press},
  address   = {Cambridge},
  year      = {2002}
}

@inproceedings{tsuchiya2020analysis,
  author    = {Tsuchiya, Taira and Honda, Junya and Sugiyama, Masashi},
  title     = {Analysis and Design of {T}hompson Sampling for Stochastic Partial Monitoring},
  booktitle = {Advances in Neural Information Processing Systems 33 (NeurIPS)},
  year      = {2020},
  note      = {arXiv:2006.09668}
}

@article{Rustichini1999,
  author  = {Rustichini, Aldo},
  title   = {Minimizing regret: The general case},
  journal = {Games and Economic Behavior},
  volume  = {29},
  number  = {1--2},
  pages   = {224--243},
  year    = {1999}
}

@inproceedings{PiccolboniSchindelhauer2001,
  author    = {Piccolboni, Antonio and Schindelhauer, Christian},
  title     = {Discrete prediction games with arbitrary feedback and loss},
  booktitle = {Proceedings of the 14th Annual Conference on Computational Learning Theory (COLT)},
  series    = {Lecture Notes in Computer Science},
  volume    = {2111},
  pages     = {208--223},
  publisher = {Springer},
  year      = {2001}
}

@article{CesaBianchiEtAl2006,
  author  = {Cesa-Bianchi, Nicol{\`o} and Lugosi, G{\'a}bor and Stoltz, Gilles},
  title   = {Regret minimization under partial monitoring},
  journal = {Mathematics of Operations Research},
  volume  = {31},
  number  = {3},
  pages   = {562--580},
  year    = {2006}
}

@article{LugosiEtAl2008,
  author  = {Lugosi, G{\'a}bor and Mannor, Shie and Stoltz, Gilles},
  title   = {Strategies for prediction under imperfect monitoring},
  journal = {Mathematics of Operations Research},
  volume  = {33},
  number  = {3},
  pages   = {513--528},
  year    = {2008}
}

@article{AntosEtAl2013,
  author  = {Antos, Andr{\'a}s and Bart{\'o}k, G{\'a}bor and P{\'a}l, D{\'a}vid and Szepesv{\'a}ri, Csaba},
  title   = {Toward a classification of finite partial-monitoring games},
  journal = {Theoretical Computer Science},
  volume  = {473},
  pages   = {77--99},
  year    = {2013}
}

@inproceedings{BartokEtAl2012,
  author    = {Bart{\'o}k, G{\'a}bor and Zolghadr, Navid and Szepesv{\'a}ri, Csaba},
  title     = {An adaptive algorithm for finite stochastic partial monitoring},
  booktitle = {Proceedings of the 29th International Conference on Machine Learning (ICML)},
  year      = {2012}
}

@inproceedings{FosterRakhlin2012,
  author    = {Foster, Dean P. and Rakhlin, Alexander},
  title     = {No internal regret via neighborhood watch},
  booktitle = {Proceedings of the 15th International Conference on Artificial Intelligence and Statistics (AISTATS)},
  series    = {Proceedings of Machine Learning Research},
  volume    = {22},
  year      = {2012}
}

@inproceedings{LattimoreSzepesvari2019,
  author    = {Lattimore, Tor and Szepesv{\'a}ri, Csaba},
  title     = {Cleaning up the neighborhood: A full classification for adversarial partial monitoring},
  booktitle = {Proceedings of the 30th International Conference on Algorithmic Learning Theory (ALT)},
  series    = {Proceedings of Machine Learning Research},
  volume    = {98},
  year      = {2019}
}

@inproceedings{LattimoreSzepesvari2020explore,
  author    = {Lattimore, Tor and Szepesv{\'a}ri, Csaba},
  title     = {Exploration by optimisation in partial monitoring},
  booktitle = {Proceedings of the 33rd Conference on Learning Theory (COLT)},
  series    = {Proceedings of Machine Learning Research},
  volume    = {125},
  pages     = {2488--2515},
  year      = {2020}
}

@inproceedings{KirschnerEtAl2020,
  author    = {Kirschner, Johannes and Lattimore, Tor and Krause, Andreas},
  title     = {Information directed sampling for linear partial monitoring},
  booktitle = {Proceedings of the 33rd Conference on Learning Theory (COLT)},
  series    = {Proceedings of Machine Learning Research},
  volume    = {125},
  year      = {2020}
}

@article{KirschnerEtAl2023,
  author  = {Kirschner, Johannes and Lattimore, Tor and Krause, Andreas},
  title   = {Linear partial monitoring for sequential decision making: Algorithms, regret bounds and applications},
  journal = {Journal of Machine Learning Research},
  volume  = {24},
  number  = {346},
  pages   = {1--45},
  year    = {2023}
}

@article{AgrawalEtAl1989,
  author  = {Agrawal, Rajeev and Teneketzis, Demosthenis and Anantharam, Venkatachalam},
  title   = {Asymptotically efficient adaptive allocation schemes for controlled i.i.d.\ processes: Finite parameter space},
  journal = {IEEE Transactions on Automatic Control},
  volume  = {34},
  number  = {3},
  pages   = {258--267},
  year    = {1989}
}

@article{BurnetasKatehakis1996,
  author  = {Burnetas, Apostolos N. and Katehakis, Michael N.},
  title   = {Optimal adaptive policies for sequential allocation problems},
  journal = {Advances in Applied Mathematics},
  volume  = {17},
  number  = {2},
  pages   = {122--142},
  year    = {1996}
}

@inproceedings{BubeckEtAl2013,
  author    = {Bubeck, S{\'e}bastien and Perchet, Vianney and Rigollet, Philippe},
  title     = {Bounded regret in stochastic multi-armed bandits},
  booktitle = {Proceedings of the 26th Annual Conference on Learning Theory (COLT)},
  series    = {Proceedings of Machine Learning Research},
  volume    = {30},
  pages     = {122--134},
  year      = {2013}
}

@inproceedings{TirinzoniEtAl2020,
  author    = {Tirinzoni, Andrea and Lazaric, Alessandro and Restelli, Marcello},
  title     = {A novel confidence-based algorithm for structured bandits},
  booktitle = {Proceedings of the 23rd International Conference on Artificial Intelligence and Statistics (AISTATS)},
  series    = {Proceedings of Machine Learning Research},
  volume    = {108},
  year      = {2020}
}

@inproceedings{KannanEtAl2018,
  author    = {Kannan, Sampath and Morgenstern, Jamie and Roth, Aaron and Waggoner, Bo and Wu, Zhiwei Steven},
  title     = {A smoothed analysis of the greedy algorithm for the linear contextual bandit problem},
  booktitle = {Advances in Neural Information Processing Systems 31 (NeurIPS)},
  year      = {2018}
}

@inproceedings{RaghavanEtAl2018,
  author    = {Raghavan, Manish and Slivkins, Aleksandrs and Wortman Vaughan, Jennifer and Wu, Zhiwei Steven},
  title     = {The externalities of exploration and how data diversity helps exploitation},
  booktitle = {Proceedings of the 31st Conference on Learning Theory (COLT)},
  series    = {Proceedings of Machine Learning Research},
  volume    = {75},
  year      = {2018}
}

@inproceedings{BayatiEtAl2020,
  author    = {Bayati, Mohsen and Hamidi, Nima and Johari, Ramesh and Khosravi, Khashayar},
  title     = {Unreasonable effectiveness of greedy algorithms in multi-armed bandit with many arms},
  booktitle = {Advances in Neural Information Processing Systems 33 (NeurIPS)},
  year      = {2020}
}

@article{Rothschild1974,
  author  = {Rothschild, Michael},
  title   = {A two-armed bandit theory of market pricing},
  journal = {Journal of Economic Theory},
  volume  = {9},
  number  = {2},
  pages   = {185--202},
  year    = {1974}
}

@article{BrezziLai2000,
  author  = {Brezzi, Monica and Lai, Tze Leung},
  title   = {Incomplete learning from endogenous data in dynamic allocation},
  journal = {Econometrica},
  volume  = {68},
  number  = {6},
  pages   = {1511--1516},
  year    = {2000}
}

@article{HarrisonEtAl2012,
  author  = {Harrison, J. Michael and Keskin, N. Bora and Zeevi, Assaf},
  title   = {Bayesian dynamic pricing policies: Learning and earning under a binary prior distribution},
  journal = {Management Science},
  volume  = {58},
  number  = {3},
  pages   = {570--586},
  year    = {2012}
}

@article{denBoerZwart2014,
  author  = {den Boer, Arnoud V. and Zwart, Bert},
  title   = {Simultaneously learning and optimizing using controlled variance pricing},
  journal = {Management Science},
  volume  = {60},
  number  = {3},
  pages   = {770--783},
  year    = {2014}
}

@article{KeskinZeevi2018,
  author  = {Keskin, N. Bora and Zeevi, Assaf},
  title   = {On incomplete learning and certainty-equivalence control},
  journal = {Operations Research},
  volume  = {66},
  number  = {4},
  pages   = {1136--1167},
  year    = {2018}
}

@article{FudenbergKreps1995,
  author  = {Fudenberg, Drew and Kreps, David M.},
  title   = {Learning in extensive-form games {I}. {S}elf-confirming equilibria},
  journal = {Games and Economic Behavior},
  volume  = {8},
  number  = {1},
  pages   = {20--55},
  year    = {1995}
}

@article{DekelEtAl2004,
  author  = {Dekel, Eddie and Fudenberg, Drew and Levine, David K.},
  title   = {Learning to play {B}ayesian games},
  journal = {Games and Economic Behavior},
  volume  = {46},
  number  = {2},
  pages   = {282--303},
  year    = {2004}
}

@article{EspondaPouzo2016,
  author  = {Esponda, Ignacio and Pouzo, Demian},
  title   = {{B}erk--{N}ash equilibrium: A framework for modeling agents with misspecified models},
  journal = {Econometrica},
  volume  = {84},
  number  = {3},
  pages   = {1093--1130},
  year    = {2016}
}

@article{Blackwell1953,
  author  = {Blackwell, David},
  title   = {Equivalent comparisons of experiments},
  journal = {The Annals of Mathematical Statistics},
  volume  = {24},
  number  = {2},
  pages   = {265--272},
  year    = {1953}
}

@article{KamenicaGentzkow2011,
  author  = {Kamenica, Emir and Gentzkow, Matthew},
  title   = {{B}ayesian persuasion},
  journal = {American Economic Review},
  volume  = {101},
  number  = {6},
  pages   = {2590--2615},
  year    = {2011}
}

@article{BergemannMorris2019,
  author  = {Bergemann, Dirk and Morris, Stephen},
  title   = {Information design: A unified perspective},
  journal = {Journal of Economic Literature},
  volume  = {57},
  number  = {1},
  pages   = {44--95},
  year    = {2019}
}

@article{MoretShapiro1985,
  author  = {Moret, Bernard M. E. and Shapiro, Henry D.},
  title   = {On minimizing a set of tests},
  journal = {SIAM Journal on Scientific and Statistical Computing},
  volume  = {6},
  number  = {4},
  pages   = {983--1003},
  year    = {1985}
}

@article{DeBontridderEtAl2003,
  author  = {De Bontridder, Koen M. J. and Halld{\'o}rsson, Bjarni V. and Halld{\'o}rsson, Magn{\'u}s M. and Hurkens, Cor A. J. and Lenstra, Jan Karel and Ravi, R. and Stougie, Leen},
  title   = {Approximation algorithms for the test cover problem},
  journal = {Mathematical Programming},
  volume  = {98},
  pages   = {477--491},
  year    = {2003}
}

@inproceedings{DinurSteurer2014,
  author    = {Dinur, Irit and Steurer, David},
  title     = {Analytical approach to parallel repetition},
  booktitle = {Proceedings of the 46th Annual ACM Symposium on Theory of Computing (STOC)},
  year      = {2014},
  note      = {arXiv:1305.1979}
}

@article{PerelmanEtAl2016,
  author  = {Sela Perelman, Lina and Abbas, Waseem and Koutsoukos, Xenofon and Amin, Saurabh},
  title   = {Sensor placement for fault location identification in water networks: A minimum test cover approach},
  journal = {Automatica},
  volume  = {72},
  pages   = {166--176},
  year    = {2016}
}

@article{KrauseEtAl2008,
  author  = {Krause, Andreas and Singh, Ajit and Guestrin, Carlos},
  title   = {Near-optimal sensor placements in {G}aussian processes: Theory, efficient algorithms and empirical studies},
  journal = {Journal of Machine Learning Research},
  volume  = {9},
  pages   = {235--284},
  year    = {2008}
}

@article{Turnbull1976,
  author  = {Turnbull, Bruce W.},
  title   = {The empirical distribution function with arbitrarily grouped, censored and truncated data},
  journal = {Journal of the Royal Statistical Society: Series B (Methodological)},
  volume  = {38},
  number  = {3},
  pages   = {290--295},
  year    = {1976}
}

@article{DempsterEtAl1977,
  author  = {Dempster, Arthur P. and Laird, Nan M. and Rubin, Donald B.},
  title   = {Maximum likelihood from incomplete data via the {EM} algorithm},
  journal = {Journal of the Royal Statistical Society: Series B (Methodological)},
  volume  = {39},
  number  = {1},
  pages   = {1--38},
  year    = {1977}
}

@article{HuhRusmevichientong2009,
  author  = {Huh, Woonghee Tim and Rusmevichientong, Paat},
  title   = {A nonparametric asymptotic analysis of inventory planning with censored demand},
  journal = {Mathematics of Operations Research},
  volume  = {34},
  number  = {1},
  pages   = {103--123},
  year    = {2009}
}

@article{HuhEtAl2011,
  author  = {Huh, Woonghee Tim and Levi, Retsef and Rusmevichientong, Paat and Orlin, James B.},
  title   = {Adaptive data-driven inventory control with censored demand based on {K}aplan--{M}eier estimator},
  journal = {Operations Research},
  volume  = {59},
  number  = {4},
  pages   = {929--941},
  year    = {2011}
}

@article{HookerOttosson2003,
  author  = {Hooker, John N. and Ottosson, Greger},
  title   = {Logic-based {B}enders decomposition},
  journal = {Mathematical Programming},
  volume  = {96},
  number  = {1},
  pages   = {33--60},
  year    = {2003}
}

@article{Csiszar1998,
  author  = {Csisz{\'a}r, Imre},
  title   = {The method of types},
  journal = {IEEE Transactions on Information Theory},
  volume  = {44},
  number  = {6},
  pages   = {2505--2523},
  year    = {1998}
}

@article{MardiaEtAl2020,
  author  = {Mardia, Jay and Jiao, Jiantao and T{\'a}nczos, Ervin and Nowak, Robert D. and Weissman, Tsachy},
  title   = {Concentration inequalities for the empirical distribution of discrete distributions: Beyond the method of types},
  journal = {Information and Inference: A Journal of the IMA},
  volume  = {9},
  number  = {4},
  year    = {2020}
}

@misc{Agrawal2020,
  author = {Agrawal, Rohit},
  title  = {Finite-sample concentration of the multinomial in relative entropy},
  year   = {2020},
  note   = {arXiv:1904.02291}
}

@article{Kelley1960,
  author  = {Kelley, James E., Jr.},
  title   = {The cutting-plane method for solving convex programs},
  journal = {Journal of the Society for Industrial and Applied Mathematics},
  volume  = {8},
  number  = {4},
  pages   = {703--712},
  year    = {1960}
}

@incollection{Karp1972,
  author    = {Karp, Richard M.},
  title     = {Reducibility among combinatorial problems},
  booktitle = {Complexity of Computer Computations},
  editor    = {Miller, Raymond E. and Thatcher, James W.},
  publisher = {Plenum Press},
  address   = {New York},
  pages     = {85--103},
  year      = {1972}
}

@book{Schrijver1986,
  author    = {Schrijver, Alexander},
  title     = {Theory of Linear and Integer Programming},
  publisher = {Wiley},
  address   = {Chichester},
  year      = {1986}
}

@book{Rockafellar1970,
  author    = {Rockafellar, R. Tyrrell},
  title     = {Convex Analysis},
  publisher = {Princeton University Press},
  address   = {Princeton, NJ},
  year      = {1970}
}

@article{Strang1993,
  author  = {Strang, Gilbert},
  title   = {The fundamental theorem of linear algebra},
  journal = {The American Mathematical Monthly},
  volume  = {100},
  number  = {9},
  pages   = {848--855},
  year    = {1993}
}

@inproceedings{NatarajanEtAl2013,
  author    = {Natarajan, Nagarajan and Dhillon, Inderjit S. and Ravikumar, Pradeep and Tewari, Ambuj},
  title     = {Learning with noisy labels},
  booktitle = {Advances in Neural Information Processing Systems 26 (NeurIPS)},
  year      = {2013}
}

@book{Scheffe1959,
  author    = {Scheff{\'e}, Henry},
  title     = {The Analysis of Variance},
  publisher = {Wiley},
  address   = {New York},
  year      = {1959}
}

@book{Searle1971,
  author    = {Searle, Shayle R.},
  title     = {Linear Models},
  publisher = {Wiley},
  address   = {New York},
  year      = {1971}
}

@inproceedings{MannorShamir2011,
  author    = {Mannor, Shie and Shamir, Ohad},
  title     = {From bandits to experts: On the value of side-observations},
  booktitle = {Advances in Neural Information Processing Systems 24 (NeurIPS)},
  year      = {2011}
}

@inproceedings{AlonEtAl2015,
  author    = {Alon, Noga and Cesa-Bianchi, Nicol{\`o} and Dekel, Ofer and Koren, Tomer},
  title     = {Online learning with feedback graphs: Beyond bandits},
  booktitle = {Proceedings of the 28th Conference on Learning Theory (COLT)},
  series    = {Proceedings of Machine Learning Research},
  volume    = {40},
  year      = {2015}
}

@book{Manski2003,
  author    = {Manski, Charles F.},
  title     = {Partial Identification of Probability Distributions},
  series    = {Springer Series in Statistics},
  publisher = {Springer},
  address   = {New York},
  year      = {2003}
}

@book{LevinEtAl2009,
  author    = {Levin, David A. and Peres, Yuval and Wilmer, Elizabeth L.},
  title     = {Markov Chains and Mixing Times},
  publisher = {American Mathematical Society},
  address   = {Providence, RI},
  year      = {2009}
}

@article{LehmannScheffe1950,
  author  = {Lehmann, Erich L. and Scheff{\'e}, Henry},
  title   = {Completeness, similar regions, and unbiased estimation: Part {I}},
  journal = {Sankhy{\=a}: The Indian Journal of Statistics},
  volume  = {10},
  number  = {4},
  pages   = {305--340},
  year    = {1950}
}

@inproceedings{AudibertEtAl2010,
  author    = {Audibert, Jean-Yves and Bubeck, S{\'e}bastien and Munos, R{\'e}mi},
  title     = {Best arm identification in multi-armed bandits},
  booktitle = {Proceedings of the 23rd Conference on Learning Theory (COLT)},
  pages     = {41--53},
  year      = {2010}
}

@article{KaufmannEtAl2016,
  author  = {Kaufmann, Emilie and Capp{\'e}, Olivier and Garivier, Aur{\'e}lien},
  title   = {On the complexity of best-arm identification in multi-armed bandit models},
  journal = {Journal of Machine Learning Research},
  volume  = {17},
  number  = {1},
  pages   = {1--42},
  year    = {2016}
}

@article{BretagnolleHuber1979,
  author  = {Bretagnolle, Jean and Huber, Catherine},
  title   = {Estimation des densit{\'e}s: risque minimax},
  journal = {Zeitschrift f{\"u}r Wahrscheinlichkeitstheorie und verwandte Gebiete},
  volume  = {47},
  number  = {2},
  year    = {1979}
}

@article{GarivierEtAl2019,
  author  = {Garivier, Aur{\'e}lien and M{\'e}nard, Pierre and Stoltz, Gilles},
  title   = {Explore first, exploit next: The true shape of regret in bandit problems},
  journal = {Mathematics of Operations Research},
  volume  = {44},
  number  = {2},
  pages   = {377--399},
  year    = {2019}
}

@article{Chvatal1979,
  author  = {Chv{\'a}tal, Va{\v{s}}ek},
  title   = {A greedy heuristic for the set-covering problem},
  journal = {Mathematics of Operations Research},
  volume  = {4},
  number  = {3},
  pages   = {233--235},
  year    = {1979}
}

@article{BarYehudaEven1981,
  author  = {Bar-Yehuda, Reuven and Even, Shimon},
  title   = {A linear-time approximation algorithm for the weighted vertex cover problem},
  journal = {Journal of Algorithms},
  volume  = {2},
  number  = {2},
  pages   = {198--203},
  year    = {1981}
}

@article{NemhauserTrotter1975,
  author  = {Nemhauser, George L. and Trotter, Leslie E., Jr.},
  title   = {Vertex packings: Structural properties and algorithms},
  journal = {Mathematical Programming},
  volume  = {8},
  number  = {1},
  pages   = {232--248},
  year    = {1975}
}

@article{HararyEtAl1977,
  author  = {Harary, Frank and Hsu, Derbiau and Miller, Zevi},
  title   = {The biparticity of a graph},
  journal = {Journal of Graph Theory},
  volume  = {1},
  number  = {2},
  pages   = {131--133},
  year    = {1977}
}

@article{Zuckerman2007,
  author  = {Zuckerman, David},
  title   = {Linear degree extractors and the inapproximability of max clique and chromatic number},
  journal = {Theory of Computing},
  volume  = {3},
  pages   = {103--128},
  year    = {2007}
}

@article{Glover1975,
  author  = {Glover, Fred},
  title   = {Improved linear integer programming formulations of nonlinear integer problems},
  journal = {Management Science},
  volume  = {22},
  number  = {4},
  pages   = {455--460},
  year    = {1975}
}

@article{PadbergRinaldi1991,
  author  = {Padberg, Manfred and Rinaldi, Giovanni},
  title   = {A branch-and-cut algorithm for the resolution of large-scale symmetric traveling salesman problems},
  journal = {SIAM Review},
  volume  = {33},
  number  = {1},
  pages   = {60--100},
  year    = {1991}
}

@article{MutapcicBoyd2009,
  author  = {Mutapcic, Almir and Boyd, Stephen},
  title   = {Cutting-set methods for robust convex optimization with pessimizing oracles},
  journal = {Optimization Methods and Software},
  volume  = {24},
  number  = {3},
  pages   = {381--406},
  year    = {2009}
}

@inproceedings{ChenEtAl2013,
  author    = {Chen, Wei and Wang, Yajun and Yuan, Yang},
  title     = {Combinatorial multi-armed bandit: General framework and applications},
  booktitle = {Proceedings of the 30th International Conference on Machine Learning (ICML)},
  series    = {Proceedings of Machine Learning Research},
  volume    = {28},
  year      = {2013}
}

@article{MagnantiWong1981,
  author  = {Magnanti, Thomas L. and Wong, Richard T.},
  title   = {Accelerating {B}enders decomposition: Algorithmic enhancement and model selection criteria},
  journal = {Operations Research},
  volume  = {29},
  number  = {3},
  pages   = {464--484},
  year    = {1981}
}

@article{BirgeLouveaux1988,
  author  = {Birge, John R. and Louveaux, Fran{\c{c}}ois V.},
  title   = {A multicut algorithm for two-stage stochastic linear programs},
  journal = {European Journal of Operational Research},
  volume  = {34},
  number  = {3},
  pages   = {384--392},
  year    = {1988}
}

@article{BenAmeurNeto2007,
  author  = {Ben-Ameur, Walid and Neto, Jos{\'e}},
  title   = {Acceleration of cutting-plane and column generation algorithms: Applications to network design},
  journal = {Networks},
  volume  = {49},
  number  = {1},
  pages   = {3--17},
  year    = {2007}
}

@book{AhujaEtAl1993,
  author    = {Ahuja, Ravindra K. and Magnanti, Thomas L. and Orlin, James B.},
  title     = {Network Flows: Theory, Algorithms, and Applications},
  publisher = {Prentice Hall},
  address   = {Englewood Cliffs, NJ},
  year      = {1993}
}

@article{Charnes1952,
  author  = {Charnes, Abraham},
  title   = {Optimality and degeneracy in linear programming},
  journal = {Econometrica},
  volume  = {20},
  number  = {2},
  pages   = {160--170},
  year    = {1952}
}

@article{White1982,
  author  = {White, Halbert},
  title   = {Maximum likelihood estimation of misspecified models},
  journal = {Econometrica},
  volume  = {50},
  number  = {1},
  pages   = {1--25},
  year    = {1982}
}

@book{Durrett2019,
  author    = {Durrett, Rick},
  title     = {Probability: Theory and Examples},
  edition   = {5},
  publisher = {Cambridge University Press},
  address   = {Cambridge},
  year      = {2019}
}

@article{Khachiyan1979,
  author  = {Khachiyan, Leonid G.},
  title   = {A polynomial algorithm in linear programming},
  journal = {Soviet Mathematics Doklady},
  volume  = {20},
  pages   = {191--194},
  year    = {1979}
}

@article{Karmarkar1984,
  author  = {Karmarkar, Narendra},
  title   = {A new polynomial-time algorithm for linear programming},
  journal = {Combinatorica},
  volume  = {4},
  number  = {4},
  pages   = {373--395},
  year    = {1984}
}
}{%
\section*{References}
Bibliography file not supplied. Add \texttt{references.bib} before submission.
}

\appendix

\section{Auxiliary geometric results}\label{app:A}

\begin{proof}[Proof of Lemma~\ref{lem:nd}]
Since $F\not\subseteq\partial\Delta_m$, there exists $q\in F$ with strictly positive coordinates. Let $x\in\operatorname{relint}(F)$, which is nonempty by \citet[Thm.~6.2]{Rockafellar1970}. By the line segment principle \citep[Thm.~6.1]{Rockafellar1970}, $(1-\lambda)x+\lambda q\in\operatorname{relint}(F)$ for every $\lambda\in[0,1)$. For $\lambda\in(0,1)$, each coordinate satisfies $(1-\lambda)x_i+\lambda q_i\geq\lambda q_i>0$. Thus $F$ contains a relative-interior point with strictly positive coordinates.
\end{proof}

\begin{proof}[Proof of Lemma~\ref{lem:facets}]
By Lemma~\ref{lem:nd}, a point $x\in\operatorname{relint}(F)$ with strictly positive coordinates exists. Since $F$ is a proper face of $P_a$ and $x$ lies in the relative interior of $\simplex$, there exists a sequence $z_k\in\simplex\setminus P_a$ converging to $x$. The optimality regions of policies in $\cP$ cover $\simplex$. By finiteness of $\cP$, some $c\in\cP\setminus\{a\}$ satisfies $z_k\in P_c$ along an infinite subsequence. Since $P_c$ is closed, $x\in P_c$. Thus $(r_a-r_c)^\top x=0$. The set $F\cap\{p:(r_a-r_c)^\top p=0\}$ is a face of $F$ containing $x\in\operatorname{relint}(F)$ and must therefore equal $F$. Hence $c$ is optimal throughout $F$ and $F\subseteq P_a\cap P_c$. Moreover, $P_a\cap P_c=P_a\cap\{p:(r_a-r_c)^\top p=0\}$ is a proper face of $P_a$. Otherwise, the linear function $(r_a-r_c)^\top p$ would vanish on the affine hull of $\simplex$, implying $r_a=r_c$, a contradiction. Since a proper face containing a facet must coincide with that facet \citep[Ch.~2]{Ziegler1995}, $F=P_a\cap P_c$. As $F$ intersects $\operatorname{relint}(\simplex)$, policy $c$ is a neighbor of $a$.
\end{proof}

\begin{proof}[Proof of Lemma~\ref{lem:geom}]
(a) By the facet representation of $P_a$, the set $\{p\in\simplex:d^\top p>0\ \forall d\in\cD(a)\}$ is relatively open in $\simplex$ and contained in $P_a$.\\
\\
Conversely, suppose $p\in\interior P_a$ and $d^\top p=0$ for some $d=r_a-r_b\in\cD(a)$. Since the associated facet contains a point $x$ with strictly positive coordinates and $d^\top x=0$, the nonzero vector $d$ has a negative coordinate $d_l$. For every $\epsilon\in(0,1)$, the distribution $p_\epsilon=(1-\epsilon)p+\epsilon e_l$ satisfies $d^\top p_\epsilon=\epsilon d_l<0$. Thus $p_\epsilon\notin P_a$. Since $p_\epsilon\to p$, a contradiction is obtained.\\
\\
(b) Let $f=r_a-r_b$. Optimality of both policies at $p$ implies $f^\top p=0$. For any $v\in\simplex$ and sufficiently small $\epsilon>0$, the distribution $p+\epsilon(v-p)$ belongs to $P_a$ since $p\in\interior P_a$. Hence $\epsilon f^\top v=f^\top(p+\epsilon(v-p))\geq0$, implying $f^\top v\geq0$ throughout $\simplex$. Since $f^\top v\leq0$ on $P_b$, it follows that $P_b\subseteq\{v\in\simplex:f^\top v=0\}$. If $b\in\cP\setminus\{a\}$, then $P_b$ has nonempty interior relative to $\simplex$. The linear function $f^\top v$ must therefore vanish on the affine hull of $\simplex$. Evaluating at each $e_i$ gives $f=0$, contradicting $r_a\neq r_b$. If $p$ has strictly positive coordinates, then $f_i=f^\top e_i\geq0$ for every $i\in[m]$. Since $\sum_i p_if_i=0$, it follows that $f=0$. Thus no policy with a distinct reward vector can be optimal at $p$.\\
\\
(c) If $p\in\interior P_a$, uniqueness among policies in $\cP$ follows from part (b). Conversely, if $a$ is uniquely optimal among policies in $\cP$, the closed set $\bigcup_{b\in\cP\setminus\{a\}}P_b$ does not contain $p$. A neighborhood of $p$ relative to $\simplex$ is therefore disjoint from this set. Since the optimality regions of policies in $\cP$ cover $\simplex$, this neighborhood is contained in $P_a$.\\
\\
(d) Let $F=P_a\cap P_b$ and $d=r_a-r_b$. Suppose $g\in\cD(a)$ satisfies $g^\top x=0$. Since $x\in\operatorname{relint}(F)$, the point $x-\epsilon(y-x)$ belongs to $F$ for every $y\in F$ and sufficiently small $\epsilon>0$. Nonnegativity of $g^\top v$ on $F$ implies $-\epsilon g^\top y\geq0$. Since $g^\top y\geq0$, it follows that $g^\top y=0$ throughout $F$. Both $g$ and $d$ define proper hyperplanes in $\operatorname{aff}(\simplex)$ containing the $(m-2)$-dimensional affine hull of $F$. These hyperplanes must coincide. Hence $g^\top v=c_gd^\top v$ on $\operatorname{aff}(\simplex)$ for some nonzero scalar $c_g$. By part (a), both functions are strictly positive on $\interior P_a$, so $c_g>0$. By continuity and finiteness of $\cD(a)$, there exists $r_1>0$ such that every normal satisfying $g^\top x>0$ remains strictly positive at all $p\in\simplex$ with $\|p-x\|_1<r_1$. The remaining normals satisfy $g^\top p=c_gd^\top p$ with $c_g>0$. Thus $d^\top p\geq0$ implies $p\in P_a$ and $d^\top p>0$ implies $p\in\interior P_a$. Since $P_b\subseteq\{p\in\simplex:d^\top p\leq0\}$ and equality implies optimality of $a$, it follows that $F=P_b\cap\{p:d^\top p=0\}$. As $F$ has dimension $m-2$ and intersects $\operatorname{relint}(\simplex)$, it is also a facet of $P_b$. Hence $a$ is a neighbor of $b$ and $-d\in\cD(b)$.\\
\\
Applying the preceding argument to $b$ gives $r_2>0$ such that $\|p-x\|_1<r_2$ and $d^\top p\leq0$ imply $p\in P_b$, with strict inequality implying $p\in\interior P_b$. Setting $r=\min\{r_1,r_2\}$ establishes the result. If $d^\top p=0$ and $\|p-x\|_1<r$, then $p\in P_a\cap P_b=F$.
\end{proof}

\begin{lemma}[Redistribution of probability mass]\label{lem:transport}
Suppose feedback is deterministic and let $p,p'\in\simplex$ satisfy $M_ap=M_ap'$. Then $p'$ can be obtained from $p$ through at most $m-|\Sigma_a|$ redistributions of the form $p\leftarrow p+t(e_i-e_j)$ with $t>0$, where $i$ and $j$ belong to the same consistent set of policy $a$. Every intermediate distribution belongs to $U_a(p)$.\\
\\
If $t_k$, $i_k$ and $j_k$ denote the amount redistributed and the corresponding outcome indices at step $k$, then
\[
d^\top(p'-p)=\sum_k t_k(d_{i_k}-d_{j_k})
\quad\text{for every }d\in\R^m,
\]
and $\sum_k t_k=\frac12\|p'-p\|_1$.
\end{lemma}

\begin{proof}[Proof of Lemma~\ref{lem:transport}]
Let $v$ denote the current distribution, initially equal to $p$, and define $\delta=p'-v$. Since $M_av=M_ap'$, the equality $\sum_{i\in C}\delta_i=0$ holds on every consistent set $C$. For any consistent set with $\delta|_C\neq0$, select $i,j\in C$ satisfying $\delta_i>0$ and $\delta_j<0$. An amount $t=\min\{\delta_i,-\delta_j\}$ is redistributed from outcome $j$ to outcome $i$. Each modified coordinate remains between its current and target values. Non-negativity and the total probability mass of each consistent set are therefore preserved.\\
\\
Each redistribution reduces $\|\delta\|_1$ by exactly $2t$ and eliminates at least one nonzero coordinate of $\delta$. The last redistribution within a consistent set eliminates two nonzero coordinates since their sum must be zero. Thus at most $|C|-1$ redistributions are required within each consistent set and at most $\sum_C(|C|-1)=m-|\Sigma_a|$ are required overall. The total amount redistributed is $\frac12\|p'-p\|_1$. The expression for $d^\top(p'-p)$ follows by linearity. This construction corresponds to a transportation flow decomposition within each consistent set \citep{AhujaEtAl1993}.
\end{proof}

\begin{proof}[Proof of Proposition~\ref{prop:confound}]
(a) By the facet representation of $P_a$, a distribution $p'\in U_a(p)$ lies outside $P_a$ if and only if $d^\top p'<0$ for some $d\in\cD(a)$. The characterization of $\mathrm{Conf}_a(p)$ follows.\\
\\
(b) By Lemma~\ref{lem:transport}, $d^\top(p'-p)=\sum_k t_k(d_{i_k}-d_{j_k})$, where each pair of outcomes belongs to the same consistent set. Terms with $d_{i_k}=d_{j_k}$ vanish and every remaining pair belongs to $R_d(a)$. Thus
\[
\begin{aligned}
|d^\top(p'-p)|
&\leq \sum_k t_k
\max_{\{i,j\}\in R_d(a)}|d_i-d_j|\\
&=\frac12\|p'-p\|_1
\max_{\{i,j\}\in R_d(a)}|d_i-d_j|.
\end{aligned}
\]
If $R_d(a)=\emptyset$, both sides are zero under the stated convention.
(c) The equivalence between the last two conditions follows from Corollary~\ref{cor:bridge}. If $R(a)=\emptyset$, then part (b) gives $d^\top p'=d^\top p\geq0$ for every $p\in P_a$, $p'\in U_a(p)$ and $d\in\cD(a)$. Hence $\mathrm{Conf}_a(p)=\emptyset$ by part (a). Conversely, suppose $R(a)\neq\emptyset$. There exists $\{i,j\}\in R(a)$ and $d=r_a-r_b\in\cD(a)$ such that, after relabeling, $d_i>d_j$. Let $x$ and $r$ be as specified in Lemma~\ref{lem:geom}(d). For sufficiently small $\tau>0$, the distributions $p=x+\tau(e_i-e_j)$ and $p'=x-\tau(e_i-e_j)$ have strictly positive coordinates and lie within distance $r$ of $x$. Since $d^\top x=0$, the inequalities $d^\top p=\tau(d_i-d_j)>0$ and $d^\top p'=-\tau(d_i-d_j)<0$ hold. By Lemma~\ref{lem:geom}(d), $p\in\interior P_a$ and $p'\in\interior P_b$. Since $i$ and $j$ belong to the same consistent set, $M_ap=M_ap'$. Thus $p'\in U_a(p)\setminus P_a=\mathrm{Conf}_a(p)$.
\end{proof}

\begin{proof}[Proof of Proposition~\ref{prop:coarsest}]
The facet normals $\cD(a)$ remain unchanged under a refinement of the feedback since the reward vectors are unchanged. By Lemma~\ref{lem:equiv}, policy $a$ is self-determinable under a deterministic refinement $\sigma'$ if and only if every $d\in\cD(a)$ is constant on each consistent set induced by $\sigma'$.\\
\\
Thus $\sigma'(i)=\sigma'(j)$ requires both $\sigma_a(i)=\sigma_a(j)$ and $d_i=d_j$ for every $d\in\cD(a)$. These conditions are equivalent to $i\approx_a j$. The partition induced by $\approx_a$ satisfies self-determinability and every other refinement satisfying self-determinability must refine this partition. Hence it is the coarsest such refinement.
\end{proof}

\section{Auxiliary results for regret analysis}\label{app:B}

\begin{lemma}[Positive margins]\label{lem:margins}
If a suboptimal supported policy $a$ is self-refuting at $p$ then $\kappa_a(p)>0$. If the optimal policy $a^*$ is self-confirming at $p$ then $\rho^*(p)>0$.
\end{lemma}

\begin{proof}[Proof of Lemma~\ref{lem:margins}]
The minimum defining $\kappa_a(p)$ is attained by compactness of $P_a$ and continuity of $p'\mapsto\|M_ap'-q_a(p)\|_1$. Under self-refutation, $U_a(p)\cap P_a=\emptyset$, so the attained minimum is strictly positive. Under self-confirmation, $U_{a^*}(p)\cap P_b=\emptyset$ for every $b\in\cP\setminus\{a^*\}$. The same argument establishes strict positivity of the minimum over each $P_b$. Since $\cP$ is finite, $\rho^*(p)>0$. If $\cP=\{a^*\}$, the result holds under the convention $\rho^*(p)=+\infty$.
\end{proof}

\begin{lemma}[Selection among maximizing policies]\label{lem:tiebreak}
Let $w$ be drawn once from a distribution admitting a density with respect to relative Lebesgue measure on $\operatorname{relint}(\simplex)$. In each period, a policy maximizing $r_c^\top w$ among the maximizers of $r_c^\top\hat p_t$ is selected. Ties between identical reward vectors are resolved by selecting the designated representative. Then almost surely the selected policy belongs to $\cP$ in every period.
\end{lemma}

\begin{proof}[Proof of Lemma~\ref{lem:tiebreak}]
A generic perturbation argument is applied \citep{Charnes1952}. For any two distinct reward vectors $r_c$ and $r_b$, the set $\{v\in\operatorname{aff}(\simplex):(r_c-r_b)^\top v=0\}$ is either empty or a proper hyperplane. Since $w$ admits a density and $\cA$ is finite, almost surely $r_c^\top w\neq r_b^\top w$ for every pair of distinct reward vectors. On this probability-one event, let $c$ be selected at $\hat p=\hat p_t$ and define $p_\epsilon=(1-\epsilon)\hat p+\epsilon w$. If $b$ is not a maximizer at $\hat p$, then $(r_c-r_b)^\top p_\epsilon>0$ for sufficiently small $\epsilon>0$ by continuity. If $b$ is a maximizer with $r_b\neq r_c$, then the selection rule gives $(r_c-r_b)^\top p_\epsilon=\epsilon(r_c-r_b)^\top w>0$. By finiteness of $\cA$, a sufficiently small $\epsilon>0$ exists such that $c$ strictly dominates every policy with a distinct reward vector at $p_\epsilon$. These inequalities persist in a neighborhood of $p_\epsilon$ relative to $\simplex$. Hence $P_c$ has nonempty interior and the designated representative of its reward vector belongs to $\cP$. Since the probability-one event is independent of $\hat p_t$, the result holds simultaneously for every period.
\end{proof}

\begin{lemma}[Maximum likelihood as divergence minimization]
\label{lem:mle}
For every $p'\in\simplex$ with finite log-likelihood, every maximum likelihood estimate $\hat p_t$ satisfies
\[
\sum_c n_c(t)\,\mathrm{KL}(\hat q_c(t)\|M_c\hat p_t)
\leq
\sum_c n_c(t)\,\mathrm{KL}(\hat q_c(t)\|M_cp').
\]
Terms associated with policies satisfying $n_c(t)=0$ are taken to be zero.
\end{lemma}

\begin{proof}[Proof of Lemma~\ref{lem:mle}]
Suppressing the dependence on $t$, the log-likelihood is expressed as
\[
\begin{aligned}
\ell_t(p')
&=\sum_c n_c\sum_y\hat q_{c,y}\log(M_cp')_y\\
&=-\sum_c n_c\,\mathrm{KL}(\hat q_c\|M_cp')
-\sum_c n_cH(\hat q_c),
\end{aligned}
\]
where $H$ denotes entropy \citep[Ch.~2]{CoverThomas2006}. Since the entropy term is independent of $p'$, maximization of the log-likelihood is equivalent to minimization of the weighted empirical divergences \citep{White1982}.
\end{proof}

\begin{lemma}[Bound on the response vector deviation]
\label{lem:pinsker}
Let $n_c>0$ and suppose $n_c\,\mathrm{KL}(\hat q_c\|M_c\hat p_t)\leq Y$ and $n_c\,\mathrm{KL}(\hat q_c\|q_c(p))\leq Y$ for some $Y\geq0$. Then
\[
\|M_c\hat p_t-q_c(p)\|_1
\leq 2\sqrt{\frac{2Y}{n_c}}.
\]
\end{lemma}

\begin{proof}[Proof of Lemma~\ref{lem:pinsker}]
By Pinsker's inequality \citep[Lemma~2.5]{Tsybakov2009}, \citep[Lemma~11.6.1]{CoverThomas2006}, the bounds $\|\hat q_c-M_c\hat p_t\|_1\leq\sqrt{2Y/n_c}$ and $\|\hat q_c-q_c(p)\|_1\leq\sqrt{2Y/n_c}$ hold. The result follows from the triangle inequality.
\end{proof}

\begin{lemma}[Concentration of empirical divergences]
\label{lem:conc}
For $c\in\cP\cup\cA_0$, let $\bar q_{c,s}$ denote the empirical distribution of $Y_{c,1},\ldots,Y_{c,s}$ and define $W_c(s)=s\,\mathrm{KL}(\bar q_{c,s}\|q_c(p))$.

\begin{enumerate}[label=(\alph*),leftmargin=*]

\item For every $s\geq1$ and $x\geq0$,
\[
\Pr(W_c(s)\geq x)\leq2k\exp(-2x/\alpha).
\]

\item Define $G_c=\sup_{s\geq1}(W_c(s)-\alpha\log(s+1))^+$. For every $x\geq0$,
\[
\Pr(G_c\geq x)\leq2k\exp(-2x/\alpha).
\]
Moreover, $\E G_c\leq k\alpha$ and $G_c$ has finite moments of every positive order.

\end{enumerate}
\end{lemma}

\noindent Sharper distribution-free concentration bounds are available \citep{Csiszar1998,MardiaEtAl2020,Agrawal2020}. The present bound is used for its explicit constants.

\begin{proof}[Proof of Lemma~\ref{lem:conc}]
(a) Let $q=q_c(p)$ and $\bar q=\bar q_{c,s}$. Almost surely, $\operatorname{supp}(\bar q)\subseteq\operatorname{supp}(q)$. By Jensen's inequality and $\log(1+z)\leq z$,
\[
\begin{aligned}
\mathrm{KL}(\bar q\|q)
&\leq\log\E_{\bar q}(\bar q/q)\\
&=\log(1+\chi^2(\bar q\|q))\\
&\leq\chi^2(\bar q\|q),
\end{aligned}
\]
where $\chi^2$ denotes the chi-squared divergence \citep[Lemma~2.7]{Tsybakov2009}. By the definitions of $k$, $q_{\min}$ and $\alpha$,
\[
\chi^2(\bar q\|q)
=\sum_{y:q_y>0}\frac{(\bar q_y-q_y)^2}{q_y}
\leq\alpha\max_{y:q_y>0}(\bar q_y-q_y)^2.
\]
Thus $W_c(s)\geq x$ implies $|\bar q_y-q_y|\geq\sqrt{x/(\alpha s)}$ for some $y\in\operatorname{supp}(q)$. Since $\bar q_y$ is an average of $s$ independent Bernoulli random variables with mean $q_y$, Hoeffding's inequality \citep{Hoeffding1963} gives a probability bound of $2\exp(-2x/\alpha)$ for each such deviation. A union bound over at most $k$ observation values establishes part (a).\\
\\
(b) For $x>0$, part (a) gives
\[
\Pr(W_c(s)\geq x+\alpha\log(s+1))
\leq2k\exp(-2x/\alpha)(s+1)^{-2}.
\]
The event $G_c>x$ implies $W_c(s)-\alpha\log(s+1)>x$ for some $s\geq1$. Since $\sum_{s\geq1}(s+1)^{-2}<1$, a union bound gives $\Pr(G_c>x)\leq2k\exp(-2x/\alpha)$. By continuity of probability, the same bound holds for $\Pr(G_c\geq x)$ when $x>0$. The case $x=0$ is immediate.\\
\\
Integrating the tail bound gives
\[
\E G_c
=\int_0^\infty\Pr(G_c>x)\,dx
\leq\int_0^\infty2k\exp(-2x/\alpha)\,dx
=k\alpha.
\]
The exponential tail also establishes finiteness of every positive moment.
\end{proof}

\begin{lemma}[Logarithmic inequality]\label{lem:log}
Let $x,A\geq0$ and $B\geq1$. If $x\leq A+B\log(x+1)$ then $x\leq2A+2B\log(2B)+1$.
\end{lemma}

\begin{proof}[Proof of Lemma~\ref{lem:log}]
By concavity of the logarithm, $\log y\leq\log(2B)+(y-2B)/(2B)\leq\log(2B)+y/(2B)$ for every $y>0$. Substituting $y=x+1$ gives $x\leq A+B\log(2B)+(x+1)/2$. Rearrangement establishes the result.
\end{proof}

\begin{lemma}[Rescaling within consistent sets]
\label{lem:rescale}
Suppose feedback is deterministic and let $q'\in\Delta(\Sigma_a)$ satisfy $q'_y=0$ whenever $q_a(p)_y=0$. Define $\tilde p$ by
\[
\tilde p_i=
\begin{cases}
p_iq'_y/q_a(p)_y,
& i\in C_a(y),\ q_a(p)_y>0,\\
0,
& i\in C_a(y),\ q_a(p)_y=0.
\end{cases}
\]
Then $\tilde p\in\simplex$, $M_a\tilde p=q'$ and $\|\tilde p-p\|_1=\|q'-q_a(p)\|_1$. Moreover, $\|M_c\tilde p-q_c(p)\|_1\leq\|q'-q_a(p)\|_1$ for every policy $c$.
\end{lemma}

\begin{proof}[Proof of Lemma~\ref{lem:rescale}]
Within each consistent set with positive probability, the coordinates are rescaled by the common factor $q'_y/q_a(p)_y$. The resulting probability mass of the consistent set is $q'_y$. Consistent sets with zero probability remain unchanged by the support condition. Thus $\tilde p\geq0$, $M_a\tilde p=q'$ and $\mathbf{1}^\top\tilde p=\mathbf{1}^\top q'=1$, so $\tilde p\in\simplex$. Moreover,
\[
\begin{aligned}
\|\tilde p-p\|_1
&=\sum_{y:q_a(p)_y>0}
\sum_{i\in C_a(y)}
p_i\left|\frac{q'_y}{q_a(p)_y}-1\right|\\
&=\sum_{y:q_a(p)_y>0}|q'_y-q_a(p)_y|\\
&=\|q'-q_a(p)\|_1.
\end{aligned}
\]
Since the columns of $M_c$ are probability vectors, $\|M_cv\|_1\leq\sum_i|v_i|\|M_ce_i\|_1=\|v\|_1$ for every $v\in\R^m$. This is the contraction of the $\ell_1$ distance under a stochastic mapping \citep[Sec.~2.8]{CoverThomas2006}. Applying this inequality to $v=\tilde p-p$ establishes the remaining bound.
\end{proof}

\section{Proofs of regret guarantees}\label{app:C}

\begin{proof}[Proof of Theorem~\ref{thm:bounded}]
If $L=1$, regret is zero under (C2). Suppose $L\geq2$ and define $\kappa=\min_{a\in\cP\setminus\{a^*\}}\kappa_a(p)>0$, where positivity follows from Lemma~\ref{lem:margins}. Let $S_t=\sum_{a\in\cP\setminus\{a^*\}}s_a(t)$ denote the number of suboptimal selections before period $t$ and define $S_\infty=\lim_{t\to\infty}S_t$. Since $R_T\leq\Delta_{\max}S_{T+1}$, it suffices to establish $\E S_\infty<\infty$ with a bound independent of the maximum likelihood selection rule. For each $c\in\cP$, let $W_c$ and $G_c$ be defined as in Lemma~\ref{lem:conc} using the independent observation sequences associated with the decision periods under (C4). Define $\Gamma=\sum_{c\in\cP}G_c$ and adopt the convention $W_c(0)=0$.

\medskip
\noindent
\emph{Step 1: Contribution of the initial observations.}

The empirical distribution $\hat q_c(t)$ is a weighted average of the empirical distributions of the initial observations and those collected during the decision periods. By convexity of the Kullback--Leibler divergence in its first argument \citep[Thm.~2.7.2]{CoverThomas2006} and the bound $\mathrm{KL}(v\|q_c(p))\leq\log(1/q_{\min})$ whenever $\operatorname{supp}(v)\subseteq\operatorname{supp}(q_c(p))$,
\[
\begin{aligned}
n_c(t)\,\mathrm{KL}(\hat q_c(t)\|q_c(p))
&\leq n_{0,c}\log(1/q_{\min})+W_c(s_c(t))\\
&\leq\lambda_c+G_c+\alpha\log(s_c(t)+1),
\end{aligned}
\]
where $\lambda_c=n_{0,c}\log(1/q_{\min})$ and $\Lambda=\sum_c\lambda_c$. The support condition is satisfied by (C3). For policies outside $\cP$, no observations are collected during the decision periods and their contribution is bounded by $\lambda_c$.

\medskip
\noindent
\emph{Step 2: Preliminary bound on suboptimal selections.}

Define $Z_t=\sum_c n_c(t)\,\mathrm{KL}(\hat q_c(t)\|q_c(p))$. Almost surely, all observations have positive probability under $p$, so $p$ has finite log-likelihood. By Lemma~\ref{lem:mle} with $p'=p$, both $n_a(t)\mathrm{KL}(\hat q_a(t)\|M_a\hat p_t)$ and $n_a(t)\mathrm{KL}(\hat q_a(t)\|q_a(p))$ are bounded by $Z_t$. Suppose a suboptimal policy $a$ is selected at period $t$. By (C2), $\hat p_t\in P_a$. If $n_a(t)>0$, Lemma~\ref{lem:pinsker} and the definition of $\kappa$ give
\[
\kappa\leq\|M_a\hat p_t-q_a(p)\|_1
\leq2\sqrt{\frac{2Z_t}{n_a(t)}}.
\]
Thus $n_a(t)\leq8Z_t/\kappa^2$, which also holds when $n_a(t)=0$. By Step 1, $Z_t\leq\Lambda+\Gamma+L\alpha\log(t+1)$. For each suboptimal policy selected before period $t$, let $u<t$ denote its last selection period. Then $s_a(t)=s_a(u)+1\leq n_a(u)+1$. Applying the preceding bound at $u$ and summing over the $L-1$ suboptimal policies gives
\begin{equation}\label{eq:crude}
S_t\leq A_1+B_1\log(t+1),
\end{equation}
where $A_1=(L-1)(1+8(\Lambda+\Gamma)/\kappa^2)$ and $B_1=8(L-1)L\alpha/\kappa^2$.

\medskip
\noindent
\emph{Step 3: Elimination of the optimal policy's divergence contribution.}
For periods satisfying $n_{a^*}(t)>0$, define $\delta_t=\|\hat q_{a^*}(t)-q_{a^*}(p)\|_1$. Let $\tilde p_t$ be obtained by applying Lemma~\ref{lem:rescale} with $a=a^*$ and $q'=\hat q_{a^*}(t)$. The required support condition holds by (C3) and almost surely for observations collected during the decision periods. By construction, $M_{a^*}\tilde p_t=\hat q_{a^*}(t)$ and $\|M_c\tilde p_t-q_c(p)\|_1\leq\delta_t$ for every policy $c$. Suppose $\delta_t\leq q_{\min}/2$. For every observed feedback value $y$ of policy $c$, the inequalities $q_c(p)_y\geq q_{\min}$ and $(M_c\tilde p_t)_y\geq q_{\min}/2$ hold. Suppressing the dependence on $t$ and using $\log z\leq z-1$ gives
\[
\begin{aligned}
&\mathrm{KL}(\hat q_c\|M_c\tilde p_t)
-\mathrm{KL}(\hat q_c\|q_c(p))\\
&=\sum_{y:\hat q_{c,y}>0}
\hat q_{c,y}\log\frac{q_c(p)_y}{(M_c\tilde p_t)_y}\\
&\leq\frac{2}{q_{\min}}
\sum_{y:\hat q_{c,y}>0}
\hat q_{c,y}|q_c(p)_y-(M_c\tilde p_t)_y|\\
&\leq\frac{2\delta_t}{q_{\min}}.
\end{aligned}
\]
Since $\tilde p_t$ has finite log-likelihood and matches the empirical response vector of the optimal policy, Lemma~\ref{lem:mle} gives
\[
\sum_c n_c\,\mathrm{KL}(\hat q_c\|M_c\hat p_t)
\leq Y_t,
\]
where
\[
Y_t=
\sum_{c\neq a^*}n_c\,\mathrm{KL}(\hat q_c\|q_c(p))
+\frac{2\delta_t}{q_{\min}}\sum_{c\neq a^*}n_c.
\]
Both weighted divergences in Lemma~\ref{lem:pinsker} are bounded by $Y_t$ for every suboptimal policy. Hence selection of a suboptimal policy $a$ at period $t$ implies $n_a(t)\leq8Y_t/\kappa^2$. By Step 1, $s_c(t)\leq S_t$ for every suboptimal supported policy and $\sum_{c\neq a^*}n_c(t)\leq n_0+S_t$. Therefore,
\begin{equation}\label{eq:Y}
\begin{aligned}
Y_t\leq{}&
\Lambda+\Gamma+(L-1)\alpha\log(S_t+1)\\
&+\frac{2\delta_t}{q_{\min}}(n_0+S_t).
\end{aligned}
\end{equation}
The divergence contribution of the optimal policy has thus been eliminated from the bound.

\medskip
\noindent
\emph{Step 4: Control of the optimal policy's empirical distribution.}

Define $\bar\delta=\min\{q_{\min}/2,\kappa^2q_{\min}/(32L)\}$. For $s=s_{a^*}(t)\geq1$, the empirical distribution $\hat q_{a^*}(t)$ is a weighted average of the initial empirical distribution and $\bar q_{a^*,s}$. Since the $\ell_1$ distance between probability distributions is at most $2$, Pinsker's inequality and Lemma~\ref{lem:conc} give
\[
\begin{aligned}
\delta_t
&\leq\frac{2n_0}{s}
+\|\bar q_{a^*,s}-q_{a^*}(p)\|_1\\
&\leq\frac{2n_0}{s}
+\sqrt{\frac{2(G_{a^*}+\alpha\log(s+1))}{s}}.
\end{aligned}
\]

Let $N^*$ be the least positive integer such that the right-hand side is at most $\bar\delta$ for every $s\geq N^*$. Such an integer exists almost surely since $G_{a^*}<\infty$. There exists a deterministic constant $s_1$ depending only on $\alpha$ and $\bar\delta$ such that $\alpha\log(s+1)\leq s\bar\delta^2/32$ for every $s\geq s_1$. If additionally $s\geq32G_{a^*}/\bar\delta^2$ and $s\geq4n_0/\bar\delta$, then the preceding bound is at most $\bar\delta/2+\sqrt{\bar\delta^2/8}\leq\bar\delta$. Thus
\[
N^*\leq c_1+\frac{32G_{a^*}}{\bar\delta^2},
\]
where $c_1$ depends only on $(n_0,\alpha,\bar\delta)$. \\
\\
Let $T_0$ denote the first period satisfying $s_{a^*}(T_0)\geq N^*$. By \eqref{eq:crude}, $s_{a^*}(t)=t-1-S_t\geq t-1-A_1-B_1\log(t+1)$. Since the right-hand side tends to infinity, $T_0$ is almost surely finite. For every $t\geq T_0$, $\delta_t\leq\bar\delta$.\\
\\
For $t<T_0$, the inequality $s_{a^*}(t)<N^*$ gives $t\leq N^*+1+A_1+\bar B\log(t+1)$, where $\bar B=\max\{B_1,1\}$. Applying Lemma~\ref{lem:log} at $t=T_0-1$ gives
\[
T_0\leq2(N^*+1+A_1)+2\bar B\log(2\bar B)+2.
\]
The bound also holds trivially if $T_0=1$.

\medskip
\noindent
\emph{Step 5: Uniform bound on suboptimal selections.}
Fix $t\geq T_0$. If a suboptimal policy $a$ is selected at some period $u\in[T_0,t)$, then $\delta_u\leq\bar\delta$ and $S_u\leq S_t$. By \eqref{eq:Y},
\[
\begin{aligned}
n_a(u)\leq{}&
\frac{8}{\kappa^2}
\big(\Lambda+\Gamma+(L-1)\alpha\log(S_t+1)\big)\\
&+\frac{n_0+S_t}{2(L-1)},
\end{aligned}
\]
where the last term follows from $16\bar\delta/(\kappa^2q_{\min})\leq1/(2L)\leq1/(2(L-1))$.\\
\\
If policy $a$ is selected during $[T_0,t)$, let $u_{\rm last}$ denote its last selection period in this interval. Then $s_a(t)\leq s_a(T_0)+1+n_a(u_{\rm last})$. Otherwise, $s_a(t)=s_a(T_0)$. Summing over the $L-1$ suboptimal policies gives
\[
\begin{aligned}
S_t\leq{}&
S_{T_0}+A_1
+\frac{8(L-1)^2\alpha}{\kappa^2}\log(S_t+1)
+\frac{n_0+S_t}{2}.
\end{aligned}
\]
Rearranging gives $S_t\leq A_2+B_2\log(S_t+1)$, where $A_2=2S_{T_0}+n_0+2A_1$ and $B_2=\max\{1,16(L-1)^2\alpha/\kappa^2\}$. By Lemma~\ref{lem:log}, $S_t\leq2A_2+2B_2\log(2B_2)+1$ for every $t\geq T_0$. Taking the limit as $t\to\infty$ and applying \eqref{eq:crude} at $T_0$ gives
\[
\begin{aligned}
S_\infty
&\leq c_2+4S_{T_0}+4A_1\\
&\leq c_3+c_4\Gamma+c_5\log(T_0+1),
\end{aligned}
\]
where the constants depend only on $(p,n_0,L,k,q_{\min},\kappa)$. By Step 4, $T_0\leq c_6+c_7(G_{a^*}+\Gamma)$ for deterministic constants $c_6$ and $c_7$. Lemma~\ref{lem:conc}(b) gives $\E\Gamma<\infty$ and $\E T_0<\infty$. By Jensen's inequality, $\E\log(T_0+1)\leq\log(\E T_0+1)<\infty$. Thus $\E S_\infty<\infty$ with a bound independent of the horizon, the maximum likelihood selection rule and the initial observations beyond their total number $n_0$. Since $R_T\leq\Delta_{\max}S_{T+1}\leq\Delta_{\max}S_\infty$, there exists a finite constant $C(p,n_0)$ such that $\E R_T\leq C(p,n_0)$ for every $T$. Moreover, $\E S_\infty<\infty$ implies $S_\infty<\infty$ almost surely.
\end{proof}

\begin{proof}[Proof of Theorem~\ref{thm:exp}]
Under the additional assumption in (C3), the initial observations are generated according to the model by policies in $\cP$. Thus $\hat q_c(t)=\bar q_{c,n_c(t)}$ whenever $n_c(t)>0$. Define $Z_t=\sum_{c\in\cP}W_c(n_c(t))$, where $W_c$ is defined as in Lemma~\ref{lem:conc} using the entire observation sequence and $W_c(0)=0$.\\
\\
Let
\[
\bar Z_t=\sum_{c\in\cP}
\max_{1\leq s\leq n_0+t}W_c(s).
\]
Since $n_c(u)\leq n_0+t$ for every $u\leq t$, it follows that $Z_u\leq\bar Z_t$. Suppose a suboptimal policy $b$ is selected at period $t$. By (C2), $\hat p_t\in P_b$. Self-confirmation of $a^*$ implies $\|M_{a^*}\hat p_t-q_{a^*}(p)\|_1\geq\rho^*$. By Lemmas~\ref{lem:mle} and~\ref{lem:pinsker}, $n_{a^*}(t)\leq8Z_t/(\rho^*)^2\leq8\bar Z_t/(\rho^*)^2$ whenever $n_{a^*}(t)>0$. The bound also holds when $n_{a^*}(t)=0$.\\
\\
For each suboptimal policy $c$ selected before period $t$, let $u<t$ denote its last selection period. By the argument in Step 2 of the proof of Theorem~\ref{thm:bounded}, $s_c(t)\leq n_c(u)+1\leq1+8\bar Z_t/\kappa_{\min}^2$. This bound also holds for policies not selected before period $t$.\\
\\
Since $\sum_{c\in\cP}s_c(t)=t-1$ and $s_{a^*}(t)\leq n_{a^*}(t)$,
\[
t-1\leq
\frac{8\bar Z_t}{(\rho^*)^2}
+(L-1)\left(1+\frac{8\bar Z_t}{\kappa_{\min}^2}\right).
\]
Rearrangement gives
\[
\bar Z_t\geq
\frac{t-L}{8/(\rho^*)^2+8(L-1)/\kappa_{\min}^2}.
\]

For $t\geq4L$, $t-L\geq t/2$. Moreover, the denominator is at most $16\max\{1/(\rho^*)^2,(L-1)/\kappa_{\min}^2\}$. By the definition of $c_0$, selection of a suboptimal policy at period $t$ implies $\bar Z_t\geq c_0t$. Since $\bar Z_t$ is a sum of $L$ terms, this event requires $W_c(s)\geq c_0t/L$ for some $c\in\cP$ and $1\leq s\leq n_0+t$. By Lemma~\ref{lem:conc}(a) and a union bound,
\[
\begin{aligned}
\Pr(a_t\neq a^*)
&\leq\Pr(\bar Z_t\geq c_0t)\\
&\leq2Lk(t+n_0)
\exp\left(-\frac{2q_{\min}c_0t}{kL}\right)\\
&=2Lk(t+n_0)e^{-ct}.
\end{aligned}
\]
\end{proof}

\begin{proof}[Proof of Theorem~\ref{thm:trap}]
Fix $\hat p\in U_a(p)\cap\interior P_a$ and let $q=q_a(p)=q_a(\hat p)$. Since $\hat p\in\interior P_a$, there exists $r>0$ such that every $p''\in\simplex$ satisfying $\|p''-\hat p\|_1<r$ belongs to $\interior P_a$.

\medskip
\noindent
\emph{Construction of the maximum likelihood selection rule.}

Suppose all available observations are associated with policy $a$ and $n_a(t)>0$. The log-likelihood depends on $p'$ only through $M_ap'$ and is given by $\ell_t(p')=n_a(t)\sum_y\hat q_{a,y}(t)\log(M_ap')_y$. By Gibbs' inequality \citep[Thm.~2.6.3]{CoverThomas2006}, the expression $\sum_y\hat q_{a,y}(t)\log v_y$ is uniquely maximized over $v\in\Delta(\Sigma_a)$ at $v=\hat q_a(t)$. Whenever $\operatorname{supp}(\hat q_a(t))\subseteq\operatorname{supp}(q)$, this response vector is attainable by Lemma~\ref{lem:rescale}.\\
\\
Let $\Phi(\hat q_a(t))$ denote the distribution obtained by applying Lemma~\ref{lem:rescale} with $\hat p$ in place of $p$ and $\hat q_a(t)$ in place of $q'$. Then $M_a\Phi(\hat q_a(t))=\hat q_a(t)$ and
\[
\|\Phi(\hat q_a(t))-\hat p\|_1
=\|\hat q_a(t)-q\|_1.
\]

The maximum likelihood selection rule is defined to select $\Phi(\hat q_a(t))$ whenever all observations are associated with policy $a$, $n_a(t)>0$ and the support condition is satisfied. Otherwise, an arbitrary maximum likelihood estimate is selected.

\medskip
\noindent
\emph{Construction of the initial observations.}

Let $\bar q_{a,s}$ denote the empirical distribution of the first $s$ observations associated with policy $a$ during the decision periods. By the strong law of large numbers \citep[Thm.~2.4.1]{Durrett2019}, $\sup_{s\geq N}\|\bar q_{a,s}-q\|_1\to0$ almost surely as $N\to\infty$. Hence there exists $N\geq1$ such that the event
\[
E=\left\{
\sup_{s\geq N}\|\bar q_{a,s}-q\|_1<\frac r2
\right\}
\]
satisfies $\Pr(E)\geq1-\eta$. Choose an integer $n_0\geq4N/r$ sufficiently large that nonnegative integer counts $(N_y^0)_{y\in\Sigma_a}$ exist satisfying $\sum_yN_y^0=n_0$, $N_y^0=0$ whenever $q_y=0$ and $\|N^0/n_0-q\|_1<r/2$. Such counts can be obtained by rounding. The initial observations are chosen according to these counts and satisfy (C3). After $s\geq1$ additional observations of policy $a$, the empirical distribution is $\hat q_a=(N^0+s\bar q_{a,s})/(n_0+s)$. Hence
\[
\begin{aligned}
\|\hat q_a-q\|_1
&\leq\frac{n_0}{n_0+s}
\left\|\frac{N^0}{n_0}-q\right\|_1\\
&\quad+\frac{s}{n_0+s}\|\bar q_{a,s}-q\|_1.
\end{aligned}
\]

For $1\leq s<N$, the second term is bounded by $2N/n_0\leq r/2$ and the first term is strictly less than $r/2$. For $s\geq N$, both empirical deviations are strictly less than $r/2$ on $E$. Thus $\|\hat q_a-q\|_1<r$ for every $s\geq1$ on $E$. The same inequality holds for $s=0$ by construction.

\medskip
\noindent
\emph{Persistence of suboptimal policy selection.}

Almost surely, every observation of policy $a$ belongs to the support of $q$. Restrict attention to this probability-one event. At the first decision period, all available observations are associated with policy $a$. On $E$, the specified maximum likelihood selection rule gives $\|\hat p_1-\hat p\|_1=\|\hat q_a(1)-q\|_1<r$. Thus $\hat p_1\in\interior P_a$. By Lemma~\ref{lem:geom}(b) and (C2), policy $a$ is selected.\\
\\
Suppose policy $a$ has been selected in every period preceding period $t$. All available observations remain associated with $a$, so $\hat p_t=\Phi(\hat q_a(t))$. On $E$, $\|\hat p_t-\hat p\|_1=\|\hat q_a(t)-q\|_1<r$. Hence $\hat p_t\in\interior P_a$ and policy $a$ is again selected.\\
\\
By induction, policy $a$ is selected in every decision period on $E$. Since each selection incurs regret $\Delta_a(p)>0$,
\[
\E R_T\geq\Pr(E)\Delta_a(p)T
\geq(1-\eta)\Delta_a(p)T.
\]
\end{proof}

\section{Computational and algorithmic proofs}\label{app:D}

\begin{proof}[Proof of Theorem~\ref{thm:complexity}]
\emph{Part (a).}
A reduction from weighted set cover is constructed. Let $[n]$ denote the ground set and let $S_1,\ldots,S_\kappa$ be sets covering $[n]$ with associated costs $c_1,\ldots,c_\kappa>0$. Consider $m=2n$ outcomes denoted by $e^+$ and $e^-$ for $e\in[n]$ and two policies $a$ and $b$ with reward vectors $r_a=d$ and $r_b=0$, where $d_{e^+}=1$ and $d_{e^-}=-1$. Both policies receive feedback $\sigma_a(e^\pm)=\sigma_b(e^\pm)=e$, so their consistent sets are $\{e^+,e^-\}$ for $e\in[n]$. Since $d$ has positive and negative coordinates, both optimality regions $P_a=\{p\in\simplex:d^\top p\geq0\}$ and $P_b=\{p\in\simplex:d^\top p\leq0\}$ have nonempty interior. Their intersection is a facet containing the uniform distribution. Thus $\cP=\{a,b\}$, $\cD(a)=\{d\}$ and $\cD(b)=\{-d\}$. Since $d_{e^+}\neq d_{e^-}$, the relevant pairs are given by $R(a)=R(b)=\{\{e^+,e^-\}:e\in[n]\}$. For each $k\in[\kappa]$, an always-on signal $\sigma_k$ with cost $c_k$ is defined to take value $1$ at $e^+$ whenever $e\in S_k$ and value $0$ at all other outcomes. Thus $\sigma_k$ separates $\{e^+,e^-\}$ if and only if $e\in S_k$. The covering problem of Theorem~\ref{thm:lb} therefore coincides with the given set-cover instance in both feasibility and cost. The construction is polynomial and the relevant pairs are explicitly specified. NP-hardness follows from that of weighted set cover \citep{Karp1972,GareyJohnson1979}. For every fixed $\epsilon'\in(0,1)$, approximation of set cover on $n$ elements within $(1-\epsilon')\ln n$ is NP-hard \citep{DinurSteurer2014}, building on \citet{Feige1998}. Given $\epsilon\in(0,1)$, set $\epsilon'=\epsilon/2$. Since $m=2n$,
\[
(1-\epsilon)\ln m
\leq(1-\epsilon/2)\ln n
\]
whenever $\ln n\geq2(1-\epsilon)\ln2/\epsilon$. Thus a $(1-\epsilon)\ln m$-approximation for $\mathrm{OPT}$ would provide a $(1-\epsilon')\ln n$-approximation for set cover on all sufficiently large instances. The remaining instances with bounded ground-set cardinality can be solved exactly in polynomial time. This establishes the approximation hardness result.

\medskip
\noindent
\emph{Part (b).}
The supported policies, their neighbors and the relevant pairs can be identified using polynomially many linear programs in $|\cA|$ and $m$. Under rational input data, each linear program is solvable in polynomial time in its encoding length \citep{Khachiyan1979,Karmarkar1984}.

\emph{Supported policies.}
A reward vector $r_a$ has a supported representative if and only if the linear program
\[
\begin{aligned}
\max_{p,\varepsilon}\quad &\varepsilon\\
\text{s.t.}\quad
&(r_a-r_b)^\top p\geq\varepsilon
&&\forall b:r_b\neq r_a,\\
&p\in\simplex,\quad 0\leq\varepsilon\leq1
\end{aligned}
\]
has positive optimal value. An infeasible program is interpreted as having no positive feasible margin. If $P_a$ has nonempty interior, it contains an interior point with strictly positive coordinates. By Lemma~\ref{lem:geom}(b), every policy with a distinct reward vector is strictly suboptimal at this point. Conversely, strict optimality persists in a neighborhood relative to $\simplex$, so $P_a$ has nonempty interior.

\emph{Neighbors.}
For distinct $a,b\in\cP$, policy $b$ is a neighbor of $a$ if and only if the linear program
\[
\begin{aligned}
\max_{p,\varepsilon}\quad &\varepsilon\\
\text{s.t.}\quad
&(r_a-r_b)^\top p=0,\\
&(r_a-r_c)^\top p\geq\varepsilon
&&\forall c\in\cP\setminus\{a,b\},\\
&p\geq\varepsilon\mathbf{1},\\
&p\in\simplex,\quad\varepsilon\geq0
\end{aligned}
\]
has positive optimal value.\\
\\
A positive feasible margin implies that $a$ and $b$ are the only optimal supported policies at a distribution with strictly positive coordinates. By continuity, nearby points on the hyperplane $(r_a-r_b)^\top p=0$ remain in $P_a\cap P_b$. Thus this intersection has dimension $m-2$ and meets $\operatorname{relint}(\simplex)$. Since $P_a\cap P_b$ is a face of $P_a$, it is a facet. \\
\\
Conversely, suppose $b$ is a neighbor of $a$ and let $x$ be as specified in Lemma~\ref{lem:geom}(d). If another supported policy $c$ were optimal at $x$, select $z\in\interior P_c$ outside the hyperplane $(r_a-r_b)^\top p=0$. By convexity of $P_c$, points on the segment from $x$ to $z$ belong to $P_c$. Points sufficiently close to $x$ also belong to $\interior P_a$ or $\interior P_b$ by Lemma~\ref{lem:geom}(d), contradicting Lemma~\ref{lem:geom}(b). Hence every other supported policy is strictly suboptimal at $x$. Since $x$ has strictly positive coordinates, a positive feasible margin exists.

\emph{Relevant pairs.}
Once $\cD(a)$ is known, $R(a)$ is identified by comparing $d_i$ and $d_j$ for each $d\in\cD(a)$ and each pair of outcomes in the same consistent set. The number of linear programs and pairwise comparisons is polynomial in $|\cA|$ and $m$. For sensor activation with a fixed budget $K$, the number of feasible deployments is polynomial in the number of candidate sites. The stated complexity result follows.
\end{proof}

\begin{proof}[Proof of Theorem~\ref{thm:js}]
(a) Let $(S,W,u,v,\hat p,t,\varepsilon)$ be feasible for $\mathrm{SEP}(Y,\cA)$ with $\varepsilon>0$. By (S3), policy $S$ strictly dominates every policy with a distinct reward vector at $\hat p$. Strict optimality persists in a neighborhood relative to $\simplex$, so $S\in\cP$ and $\hat p\in\interior P_S$.\\
\\
By (S4), $p\notin P_S$. Suppose $d_u=d_v$ for every $d\in\cD(S)$. Since $p=\hat p+t(e_u-e_v)$, it follows that $d^\top p=d^\top\hat p\geq0$ for every $d\in\cD(S)$. The facet representation of $P_S$ then implies $p\in P_S$, a contradiction. Hence $d_u\neq d_v$ for some $d\in\cD(S)$. By (S1), $\{u,v\}\in R(S)$ and the pair is not separated by $Y$.\\
\\
Conversely, suppose $S\in\cP$ and $\{u,v\}\in R(S)$ is not separated by $Y$. There exists $d=r_S-r_W\in\cD(S)$ such that, after relabeling, $d_u<d_v$. Let $x$ and $r$ be as specified in Lemma~\ref{lem:geom}(d).\\
\\
For sufficiently small $\tau>0$, define $\hat p=x-\tau(e_u-e_v)$ and $p=x+\tau(e_u-e_v)$ such that both distributions have strictly positive coordinates and lie within distance $r$ of $x$. Setting $t=2\tau$ satisfies (S2).\\
\\
Since $d^\top\hat p=\tau(d_v-d_u)>0$, Lemma~\ref{lem:geom}(d) gives $\hat p\in\interior P_S$. By Lemma~\ref{lem:geom}(b) and positivity of the coordinates of $\hat p$, the margin $\varepsilon_1=\min_{c:r_c\neq r_S}(r_S-r_c)^\top\hat p$ is strictly positive. Moreover, $(r_W-r_S)^\top p=\tau(d_v-d_u)>0$.\\
\\
Thus (S1)--(S4) are satisfied with $\varepsilon=\min\{\varepsilon_1,\tau(d_v-d_u),\bar\varepsilon\}>0$. Hence $\varepsilon^*(Y,\cA)>0$.\\
\\
(b) Since $\mathrm{SEP}(Y,Q)$ is a relaxation of $\mathrm{SEP}(Y,\cA)$, its optimal value satisfies $\varepsilon^*(Y,Q)\geq\varepsilon^*(Y,\cA)$. If the restricted separation problem is infeasible or has optimal value zero, then $\varepsilon^*(Y,\cA)=0$ under the stated convention. Otherwise, let $(S,W,u,v,\hat p,t,\varepsilon)$ be an optimal restricted solution with $\varepsilon>0$. If the best competitor $c$ returned by the oracle satisfies $(r_S-r_c)^\top\hat p\geq\varepsilon$, then (S3) holds for every policy in $\cA$. The restricted solution is therefore feasible for the full separation problem and attains its optimal value.\\
\\
If the oracle returns a violating policy $c$, then $c\notin Q$ since (S3) is satisfied for every member of $Q$. Each nonterminating iteration therefore adds a previously absent policy to $Q$. At most $|\cA|$ such additions are possible, after which the full separation problem is obtained.\\
\\
(c) By parts (a) and (b), a positive optimal separation value identifies $S\in\cP$ and $\{u,v\}\in R(S)$ not separated by the current design $Y$. Since $Y$ satisfies every constraint in $\mathcal R_{\rm cert}$, the corresponding covering constraint has not previously been imposed. There are $N_R$ distinct covering constraints. Hence at most $N_R$ constraint additions and $N_R+1$ master solves are required. If the algorithm terminates with $\varepsilon^*(Y,\cA)=0$, then every relevant pair is separated by $Y$ by part (a). Thus $Y$ is feasible for $\mathrm{OPT}$. Since $Y$ is optimal for a relaxation of $\mathrm{OPT}$, its cost is at most $\mathrm{OPT}$. Feasibility implies the reverse inequality, establishing global optimality. If the restricted master problem becomes infeasible, then no design satisfies its certified covering constraints. Since these constraints are necessary for feasibility of the full covering problem, $\mathrm{OPT}=+\infty$.
\end{proof}
\end{document}